\documentclass[11pt]{article}

\PassOptionsToPackage{table,x11names}{xcolor}

\usepackage[preprint]{acl}

\usepackage{times}
\usepackage{latexsym}
\usepackage[T1]{fontenc}
\usepackage[utf8]{inputenc}
\usepackage{microtype}
\usepackage{inconsolata}

\usepackage{amsmath}
\usepackage{amssymb}
\usepackage{amsthm}
\usepackage{mathtools}
\usepackage{bm}
\usepackage{xspace}
\usepackage{graphicx}
\usepackage{booktabs}
\usepackage{multirow}
\usepackage{array}
\usepackage{tabularx}
\usepackage{colortbl}
\usepackage{pifont}
\usepackage{caption}
\usepackage{subcaption}
\usepackage{enumitem}
\usepackage{url}
\usepackage{titlesec}
\usepackage{titletoc}
\usepackage{tcolorbox}
\usetikzlibrary{arrows.meta}

\usepackage{thmtools}
\usepackage{thm-restate}

\declaretheorem[name=Corollary,style=plain]{corollary}
\declaretheorem[name=Definition,style=definition]{definition}

\usepackage{cleveref}

\crefname{section}{\S}{\S\S}
\Crefname{section}{\S}{\S\S}
\crefname{subsection}{\S}{\S\S}
\Crefname{subsection}{\S}{\S\S}
\crefname{subsubsection}{\S}{\S\S}
\Crefname{subsubsection}{\S}{\S\S}
\crefformat{section}{\S#2#1#3}
\Crefformat{section}{\S#2#1#3}
\crefformat{subsection}{\S#2#1#3}
\Crefformat{subsection}{\S#2#1#3}
\crefformat{subsubsection}{\S#2#1#3}
\Crefformat{subsubsection}{\S#2#1#3}

\crefname{table}{Tab.}{Tabs.}
\Crefname{table}{Tab.}{Tabs.}
\crefname{figure}{Fig.}{Figs.}
\Crefname{figure}{Fig.}{Figs.}
\crefname{equation}{Eq.}{Eqs.}
\Crefname{equation}{Eq.}{Eqs.}
\crefname{appendix}{Appendix}{Appendices}
\Crefname{appendix}{Appendix}{Appendices}
\crefname{subappendix}{Appendix}{Appendices}
\Crefname{subappendix}{Appendix}{Appendices}
\crefname{subsubappendix}{Appendix}{Appendices}
\Crefname{subsubappendix}{Appendix}{Appendices}

\crefname{theorem}{Theorem}{Theorems}
\Crefname{theorem}{Theorem}{Theorems}
\crefname{proposition}{Proposition}{Propositions}
\Crefname{proposition}{Proposition}{Propositions}
\crefname{lemma}{Lemma}{Lemmas}
\Crefname{lemma}{Lemma}{Lemmas}
\crefname{corollary}{Corollary}{Corollaries}
\Crefname{corollary}{Corollary}{Corollaries}
\crefname{definition}{Definition}{Definitions}
\Crefname{definition}{Definition}{Definitions}
\crefname{remark}{Remark}{Remarks}
\Crefname{remark}{Remark}{Remarks}
\crefname{tcb@cnt@taskexample}{Example}{Examples}
\Crefname{tcb@cnt@taskexample}{Example}{Examples}

\newif\ifsemanticcolors
\semanticcolorstrue

\definecolor{aclBlue}{HTML}{005A9C}      % Model families
\definecolor{aclRust}{HTML}{B8431B}      % Benchmark tasks & complexity classes
\definecolor{aclTeal}{HTML}{007A5E}      % Domain operators & sets
\definecolor{aclBronze}{HTML}{6B4411}    % Hidden-state & parameter vectors/matrices
\definecolor{aclSlate}{HTML}{4A5568}     % Neutral dark slate

\colorlet{ModelColor}{aclBlue}
\colorlet{TaskColor}{aclRust}
\colorlet{OperatorColor}{aclTeal}
\colorlet{StateColor}{aclBronze}

\tikzset{
  state diagram/.style={x=1.15cm, y=1.15cm, font=\footnotesize},
  state cell/.style={minimum width=1.15cm, minimum height=0.48cm, inner sep=0pt}
}

\definecolor{rowTint}{HTML}{F3F6FA}
\definecolor{highlightTint}{HTML}{EAF3F0}

\DeclareRobustCommand{\modelcolor}[1]{\ifsemanticcolors{\color{ModelColor}#1}\else{#1}\fi}
\DeclareRobustCommand{\taskcolor}[1]{\ifsemanticcolors{\color{TaskColor}#1}\else{#1}\fi}
\DeclareRobustCommand{\opcolor}[1]{\ifsemanticcolors{\color{OperatorColor}#1}\else{#1}\fi}
\DeclareRobustCommand{\statecolor}[1]{\ifsemanticcolors{\color{StateColor}#1}\else{#1}\fi}

\newcommand{\smalldisplayfont}{%
  \edef\savedtextleading{\the\baselineskip}%
  \small
  \baselineskip=\savedtextleading\relax
}
\newcommand{\mathterm}[1]{\textbf{#1}}
\newcommand{\mnemonic}[1]{\underline{#1}}
\newcommand{\defeq}{\mathrel{\mathop:}=}

\newcommand{\eg}{\emph{e.g.,}\xspace}
\newcommand{\ie}{\emph{i.e.,}\xspace}

\newcommand{\cf}{\emph{cf.}\xspace}

\newcommand{\ind}[1]{\ensuremath{\mathbf{1}\!\left[#1\right]}}
\newcommand{\floor}[1]{\ensuremath{\lfloor #1 \rfloor}}
\newcommand{\ceil}[1]{\ensuremath{\lceil #1 \rceil}}
\newcommand{\norm}[1]{\ensuremath{\left\lVert #1 \right\rVert}}
\newcommand{\abs}[1]{\ensuremath{\left\lvert #1 \right\rvert}}
\newcommand{\ip}[2]{\ensuremath{\left\langle #1, #2 \right\rangle}}

\DeclareRobustCommand{\TF}{\ensuremath{\modelcolor{\textup{\textbf{TF}}}}}
\DeclareRobustCommand{\LT}{\ensuremath{\modelcolor{\textup{\textbf{LT}}}}}
\DeclareRobustCommand{\FLT}{\ensuremath{\modelcolor{\textup{\textbf{FLT}}}}}

\DeclareRobustCommand{\PARITY}{\ensuremath{\taskcolor{\textup{\textsc{Parity}}}}}
\DeclareRobustCommand{\ORDERED}{\ensuremath{\taskcolor{\textup{\textsc{Ordered}}}}}
\DeclareRobustCommand{\PC}{\ensuremath{\taskcolor{\textup{\textsc{PC}}}}}
\DeclareRobustCommand{\DISJ}{\ensuremath{\taskcolor{\textup{\textsc{Disj}}}}}

\DeclareRobustCommand{\ACzero}{\ensuremath{\taskcolor{\textup{\textsf{AC}}^{0}}}}
\DeclareRobustCommand{\TCzero}{\ensuremath{\taskcolor{\textup{\textsf{TC}}^{0}}}}
\DeclareRobustCommand{\NCone}{\ensuremath{\taskcolor{\textup{\textsf{NC}}^{1}}}}

\newcommand{\R}{\ensuremath{\mathbb{R}}}
\newcommand{\N}{\ensuremath{\mathbb{N}}}
\newcommand{\Z}{\ensuremath{\mathbb{Z}}}

\renewcommand{\Pr}{\ensuremath{\operatorname*{\mathbb{P}}}}

\DeclareRobustCommand{\Vocab}{\ensuremath{\opcolor{\mathcal{V}}}}
\DeclareRobustCommand{\LayerOp}[1][\theta]{\ensuremath{\opcolor{L_{#1}}}}

\DeclareRobustCommand{\argmax}{\ensuremath{\operatorname*{\opcolor{arg\,max}}}}

\DeclareRobustCommand{\ReLU}{\ensuremath{\operatorname{\opcolor{ReLU}}}}
\DeclareRobustCommand{\as}{\ensuremath{\operatorname{\opcolor{as}}}}
\DeclareRobustCommand{\Inf}{\ensuremath{\operatorname{\opcolor{Inf}}}}

\DeclareRobustCommand{\SplitVC}{\ensuremath{\operatorname{\opcolor{SplitVC}}}}

\DeclareRobustCommand{\vid}{\ensuremath{\operatorname{\opcolor{vid}}}}

\DeclareRobustCommand{\Pad}{\ensuremath{\operatorname{\opcolor{Pad}}}}
\DeclareRobustCommand{\score}{\ensuremath{\operatorname{\opcolor{score}}}}

\DeclareRobustCommand{\va}{\ensuremath{\statecolor{\mathbf{a}}}}
\DeclareRobustCommand{\vb}{\ensuremath{\statecolor{\mathbf{b}}}}
\DeclareRobustCommand{\vc}{\ensuremath{\statecolor{\mathbf{c}}}}

\DeclareRobustCommand{\ve}{\ensuremath{\statecolor{\mathbf{e}}}}

\DeclareRobustCommand{\vh}{\ensuremath{\statecolor{\mathbf{h}}}}

\DeclareRobustCommand{\vk}{\ensuremath{\statecolor{\mathbf{k}}}}

\DeclareRobustCommand{\vq}{\ensuremath{\statecolor{\mathbf{q}}}}
\DeclareRobustCommand{\vr}{\ensuremath{\statecolor{\mathbf{r}}}}

\DeclareRobustCommand{\vu}{\ensuremath{\statecolor{\mathbf{u}}}}
\DeclareRobustCommand{\vv}{\ensuremath{\statecolor{\mathbf{v}}}}

\DeclareRobustCommand{\vx}{\ensuremath{\statecolor{\mathbf{x}}}}
\DeclareRobustCommand{\vy}{\ensuremath{\statecolor{\mathbf{y}}}}
\DeclareRobustCommand{\vz}{\ensuremath{\statecolor{\mathbf{z}}}}
\DeclareRobustCommand{\vzero}{\ensuremath{\statecolor{\mathbf{0}}}}

\DeclareRobustCommand{\valpha}{\ensuremath{\statecolor{\boldsymbol{\alpha}}}}
\DeclareRobustCommand{\vbeta}{\ensuremath{\statecolor{\boldsymbol{\beta}}}}

\DeclareRobustCommand{\mC}{\ensuremath{\statecolor{\mathbf{C}}}}

\DeclareRobustCommand{\mE}{\ensuremath{\statecolor{\mathbf{E}}}}

\DeclareRobustCommand{\mI}{\ensuremath{\statecolor{\mathbf{I}}}}

\DeclareRobustCommand{\mK}{\ensuremath{\statecolor{\mathbf{K}}}}

\DeclareRobustCommand{\mM}{\ensuremath{\statecolor{\mathbf{M}}}}

\DeclareRobustCommand{\mP}{\ensuremath{\statecolor{\mathbf{P}}}}
\DeclareRobustCommand{\mQ}{\ensuremath{\statecolor{\mathbf{Q}}}}

\DeclareRobustCommand{\mV}{\ensuremath{\statecolor{\mathbf{V}}}}
\DeclareRobustCommand{\mW}{\ensuremath{\statecolor{\mathbf{W}}}}


\setlist{nosep}
\titlespacing*{\paragraph}{0pt}{1ex plus .2ex minus .2ex}{0.8em}

\title{Expressivity Gains and Frozen-KV Bottlenecks in Looped Transformers}

\author{%
  Qizhuo Xie$^{1}$,
  Fang Niu$^{2}$,
  Jiaxuan He$^{3}$,
  Hui Qiu$^{3}$, \\
  \bfseries Qi Zheng$^{3}$,
  Xiangyu Wu$^{3}$,
  Bin Chong$^{4}$,
  Tieke He$^{1}$\thanks{Corresponding author.} \\[3pt]
  \mdseries\footnotesize $^{1}$State Key Laboratory for Novel Software Technology, Nanjing University \\
  \mdseries\footnotesize $^{2}$Tsinghua University \quad $^{3}$Kuaishou Technology \\
  \mdseries\footnotesize $^{4}$National Engineering Laboratory for Big Data Analysis and Applications, Peking University \\[2pt]
  \mdseries\footnotesize\texttt{\{mikumifa, hetieke\}@gmail.com}%
}

\begin{document}
\maketitle

\begin{abstract}
% 循环 Transformer 通过复用一个权重共享模块扩展测试时计算，但每轮刷新全部上下文键和值需要 O(Tn²) 注意力计算量，并使自回归 KV 缓存扩大 T 倍。
Looped Transformers scale test-time compute by reusing a weight-shared block, yet refreshing all context keys and values every loop costs $O(Tn^2)$ attention operations and scales autoregressive KV memory by~$T$.
% 仅缓存一次键和值可将注意力保持在序列长度 n 的线性级别且只保留单一缓存，却常会削弱推理准确率。
Caching keys and values once keeps attention linear in~$n$ with a single cache, but often degrades reasoning accuracy.
% 通过对比标准循环 Transformer（LT）与冻结 KV 循环 Transformer（FLT），我们表明两者的表达力边界取决于上下文词元能否跨循环并行更新。
Comparing standard looped Transformers (LT) against frozen-KV looped Transformers (FLT), we show that their expressivity boundary depends on parallel cross-loop context updates.
% 借助并行更新，LT 无需额外注意力头即可匹配同深度非共享 Transformer，将单层任意多头折叠进两轮单头循环，并在对数位置编码下两轮求解奇偶校验。
Through parallel updates, LT matches any unshared Transformer of the same depth without extra heads, folds arbitrarily many one-layer heads into two single-head loops, and solves parity in two loops with logarithmic positional encodings.
% 当面向原始上下文的少量自适应查询即够时（如有序性与长度相关奇偶校验），两轮 FLT 仍可追平 LT。
Two-loop FLT still matches LT when a few adaptive queries over the raw context suffice, as on orderedness and length-dependent parity.
% 然而在有限精度分块 softmax 下，冻结未经上下文交互的输入 KV 缓存会将任意 T 轮 FLT 归约到跨任意输入划分的 T 轮双方通信协议，从而在 k 跳分层指针追踪上迫使 FLT 至少需要 k 轮而 LT 仅需 ⌈log₂(k+1)⌉ 轮，在集合不相交上迫使 FLT 需要线性轮数而 LT 仅需两轮。
Under finite-precision tiled softmax, however, freezing an uncontextualized input KV cache reduces any $T$-loop FLT to a $T$-round two-party communication protocol across any input partition. This forces at least $k$ loops on $k$-hop layered pointer chasing versus $\ceil{\log_2(k{+}1)}$ for LT, and linearly many loops on set disjointness versus two for LT.
% 相应地，在冻结前先用初始 LT 循环对缓存完成上下文交互，每轮即可将剩余顺序 FLT 轮数减半并使后续每轮保持对 n 的线性开销；受控实验与解析构造的精确验证支持了上述理论。
Contextualizing the cache with initial LT loops before freezing halves the remaining sequential FLT loops per initial loop while keeping later loops linear in~$n$. Controlled experiments and exact analytical verification confirm our theory.
\end{abstract}

% 引言。
\section{Introduction}
\label{sec:intro}

% 增加测试时的计算量，已成为无需增加参数就能提升语言模型推理能力的主要途径。
Scaling test-time compute has become a central way to improve language model reasoning without increasing parameter counts~\citep{snell2025scaling,muennighoff2025s1}.
% 循环 Transformer 将额外计算放在隐状态中：解码前反复应用一个权重共享的 Transformer 模块，省去了生成长篇显式思维链的过程。
Rather than generating long explicit chains of thought~\citep{guo2025deepseek,team2025kimi}, \textbf{Looped Transformers} allocate extra latent computation by repeatedly applying a weight-shared Transformer block before decoding~\citep{dehghani2019universal,giannou2023looped,yang2024looped,saunshi2025reasoning}.

% 权重共享将参数量与计算深度解耦，但并未消除推理开销。
Weight sharing decouples parameter count from computational depth, yet it does not eliminate inference overhead.
% 在标准循环中，每轮同步更新所有词元会在每轮刷新全部上下文的键和值，带来 O(Tn²) 注意力计算量，并使自回归 KV 缓存显存扩大 T 倍。
In standard looping~\citep{saunshi2025reasoning,zhu2025ouro}, updating every token across $T$ loops refreshes all context keys and values in each loop, incurring $O(Tn^2)$ attention operations and scaling autoregressive KV cache memory by~$T$.
% 为控制这一开销，近期架构选择在循环间共享单一 KV 缓存，或在只读上下文之上迭代压缩状态。
To reduce this cost, recent designs share a single KV cache across loops~\citep{geiping2025scaling,bae2025mixture,wu2025parallel} or iterate compressed states over a read-only context~\citep{zhang2026chain}.
% 仅缓存一次键和值可将注意力保持在线性级别（每轮 O(n)、总计 O(Tn)），并只需维护单一共享缓存。
Caching keys and values once keeps attention linear ($O(n)$ per loop, $O(Tn)$ total) with a single shared cache.
% 然而，在后续循环中直接复用首轮的键和值会导致下游准确率下降，落后于逐轮重新计算。
However, directly reusing first-loop keys and values across later loops drops downstream accuracy relative to per-loop updates~\citep{bae2025mixture,wu2025parallel}.
% 这一权衡引出一个核心问题：循环究竟何时能拓展表达能力，冻结 KV 缓存又会在何时成为瓶颈？
This trade-off raises a central question: \textbf{when does looping expand expressivity, and when does a frozen KV cache become a bottleneck?}

% 为回答这一问题，我们在两种典型架构下分析 Transformer（见第 3 节和第 4 节）：
To answer this question, we analyze Transformers under two canonical architectures (\cref{sec:act1} and \cref{sec:act3}):
% （1）标准循环 Transformer（LT），每轮同步更新所有词元的隐状态，并刷新上下文的键和值；
(1)~a standard \mathterm{\mnemonic{l}ooped \mnemonic{T}ransformer} (LT), where every token updates its hidden state synchronously and refreshes context keys and values in each loop~\citep{dehghani2019universal,giannou2023looped,saunshi2025reasoning,zhu2025ouro}, and
% （2）冻结 KV 循环 Transformer（FLT），直接从未经上下文交互的输入嵌入缓存一次键和值，随后只迭代查询词元。
(2)~a \mathterm{\mnemonic{f}rozen-KV \mnemonic{l}ooped \mnemonic{T}ransformer} (FLT), which caches keys and values once directly from the uncontextualized input embeddings and iterates only the query token~\citep{geiping2025scaling,bae2025mixture,wu2025parallel,monea2026surprising,zhu2026mixtureofloopstransformer,zhang2026chain}.

% 我们的分析表明，LT 与 FLT 的核心差异不仅是推理开销，更在于上下文词元能否跨循环互相通信并并行更新各自的中间状态。
Our analysis shows that the core difference between LT and FLT is not merely inference cost, but \textbf{whether context tokens can communicate across loops and update their intermediate states in parallel}.
% 在 LT 中，刷新键和值使每个词元都能读取其他位置的最新表示，并将中间结果传递给下一轮循环。
In LT, refreshing keys and values lets every token read updated representations from other positions and pass intermediate results to the next loop.
% 在 FLT 中，所有上下文词元始终只读，跨位置信息只能通过单个查询词元逐步串行取回。
In FLT, all context tokens remain read-only, so cross-position information must be retrieved sequentially through the single query token.

% 从 LT 出发，我们刻画其相对于非共享 Transformer（TF）的表达能力（见第 3 节）。
Starting with LT, we characterize its expressive power relative to unshared \mathterm{\mnemonic{T}rans\mnemonic{f}ormers} (TF) (\cref{sec:act1}).
% （1）LT 无需额外注意力头，即可精确模拟同深度的任意多层 TF。
(1)~LT exactly simulates any multi-layer TF of the same depth without extra heads.
% （2）LT 仅用单个共享注意力头循环两轮，即可模拟具有任意多个头的单层 TF。
(2)~LT simulates any one-layer TF with arbitrarily many heads using one shared head looped twice.
% （3）在长度无关且增长为 O(log i) 的位置编码下，LT 用两轮单头循环求解奇偶性。
(3)~LT computes parity in two single-head loops with length-independent $O(\log i)$ positional encodings.

% 相比之下，FLT 中冻结 KV 缓存并未消除循环的全部增益，而是在有限精度下施加了一条不依赖具体任务的普适通信瓶颈（见第 4 节）。
In contrast, freezing the KV cache in FLT does not eliminate all benefits of looping, but imposes a task-independent \textbf{communication bottleneck} under finite precision (\cref{sec:act3}).
% 当任务能够通过面向原始上下文的少量低带宽自适应查询完成时，这一瓶颈不会触发；具体而言，两轮 FLT 可同时求解有序性与长度相关奇偶性。
When a task can be solved by a few low-bandwidth adaptive queries over the raw context, this bottleneck does not apply. As concrete instances, two-loop FLT solves both orderedness and length-dependent parity.
% 具体而言，第一轮循环中，查询词元从缓存上下文中取回中间统计量并写入自身状态。
Specifically, in the first loop, the query token retrieves an intermediate statistic from the cached context into its own state.
% 第二轮循环中，查询词元利用更新后的状态发起自适应查询，检索出最终目标。
In the second loop, it uses that updated state to issue an adaptive query for the final target.
% 然而，这类只需少量查询的任务掩盖了冻结 KV 缓存的真正局限。
Such few-query tasks, however, hide the true limitation of a frozen KV cache.
% 由于缓存的上下文在各轮间不再更新，有限精度下的任意 T 轮 FLT 在任意输入划分间都等价于一个 T 轮、带宽受限的通信通道，从而暴露出两种正交瓶颈。
Because the cached context never updates across loops, any $T$-loop FLT at finite precision acts as a $T$-round, bounded-bandwidth communication channel across any split of the input, exposing two orthogonal bottlenecks.
% （1）轮次瓶颈：在 k 跳分层指针追踪上，FLT 严格需要至少 k 轮循环，而 LT 借助并行指针倍增仅需 ⌈log₂(k+1)⌉ 轮，且同一组共享参数即可同时达到两者的紧致界。
(1)~\textbf{Round complexity:} on $k$-hop layered pointer chasing, FLT requires at least $k$ loops, whereas LT solves the task in $\ceil{\log_2(k{+}1)}$ loops via parallel pointer doubling~\citep{sanford2024transformers,saunshi2025reasoning}, with a single shared parameter set achieving both tight bounds.
% （2）总带宽瓶颈：在跨上下文集合不相交问题上，FLT 需要随输入规模线性增长的循环轮数，而 LT 仅需两轮即可求解。
(2)~\textbf{Total bandwidth:} on cross-context set disjointness, FLT requires linearly many loops in the input size, whereas LT solves the task in two loops.
% 缺少并行的上下文更新后，词元既无法合并边，也无法跨半区配对，只能将每一条跨位置依赖逐轮传入容量有限的查询状态。
Without parallel context updates, tokens can neither merge edges nor pair across halves, forcing every cross-position dependency through the bounded query state loop by loop.

% 正因这一瓶颈源于跨词元交互之前就冻结键和值，我们进一步分析了混合调度策略，即先用少量 LT 循环对缓存完成上下文交互再切换为 FLT，证明每增加一轮前置 LT 即可将多跳推理所需的剩余顺序 FLT 轮数减半，同时将后续每轮保持在 O(n) 注意力开销（见第 4 节）。
Because this bottleneck arises from freezing keys and values before cross-token mixing, we next analyze a hybrid schedule that \textbf{contextualizes the cache with a few LT loops before switching to FLT}, proving that each initial LT loop halves the remaining sequential FLT loops for multi-hop reasoning while keeping later loops at $O(n)$ attention cost (\cref{sec:act3}).
% 对奇偶校验、有序性判断和分层指针追踪的受控实验，结合对解析构造的精确验证，支持了上述理论预测（见第 5 节）。
Controlled experiments on parity, orderedness, and layered pointer chasing, alongside exact verification of our analytical constructions, support these predictions (\cref{sec:experiments}).
% 在训练实验中，加入第二轮可在有序性与短奇偶校验上大幅提升 LT 和 FLT，而增加更多轮数会在更长奇偶校验上进一步提升 LT，FLT 则仍停留在随机水平附近。
In training, adding a second loop improves both LT and FLT on orderedness and short parity, while extra loops further scale LT on longer parity where FLT stays near chance.
% 在分层指针追踪上，FLT 一旦超过循环预算（k > T）即降至随机水平附近，而 LT 在完整的 k≤2^T−1 范围内均达 100% 最优准确率并在 k=2^T 处骤降；无需训练，全部显式构造均以 100% 精确准确率通过验证。
On layered pointer chasing, FLT drops to near chance once $k > T$, whereas LT reaches $100\%$ best accuracy across $k \le 2^T{-}1$ before dropping at $k{=}2^T$. Without training, every explicit construction verifies at $100\%$ exact accuracy.
% 预备知识。
\section{Preliminaries}
\label{sec:prelim}

% 本节定义 Transformer 层、非共享与循环模型族以及评估任务。
We formally define the Transformer layer, unshared and looped architectures, and our evaluation tasks.

% Transformer 层。
\subsection{Transformer Layer}
\label{sec:base_layer}

% 设 V 为有限词表，x=(x₁,…,xₙ)∈Vⁿ 为长度 n≥1 的输入序列。
Let $\Vocab$ be a finite \mathterm{\mnemonic{v}ocabulary}, and let $\vx = (x_1, \dots, x_n) \in \Vocab^n$ be an input sequence of length $n \ge 1$.
% 输入嵌入 E 将位置 i 上的词元映射到 d 维初始向量 αᵢ⁽⁰⁾。
An \mathterm{input \mnemonic{e}mbedding} $\mE : \Vocab \times \N^2 \to \R^d$ maps each token $x_i$ at position $i \in [n]$ to an initial vector $\valpha_i^{(0)} = \mE(x_i, i, n) \in \R^d$.
% 依照既有关于 Transformer 表达力的理论工作，基础形式化采用无层归一化的精确实数运算，以单独考察 softmax 注意力与 ReLU 感知机的表达力。
Following prior analyses~\citep{chiang2022overcoming,kozachinskiy2026parity}, our base formulation uses exact real arithmetic without LayerNorm to isolate the expressivity of softmax attention and $\ReLU$ MLPs.
% 一个 H 头、d 维的双向 softmax Transformer 层 L_θ(q; C) 将查询状态 q（在关注上下文序列 C=(c₁,…,cₙ) 后）映射为更新后的向量 β。
A single $H$-head, $d$-dimensional bidirectional softmax Transformer \mathterm{\mnemonic{l}ayer} $\LayerOp$ updates a query state $\vq \in \R^d$ attending over a context sequence $\mC = (\vc_1, \dots, \vc_n) \in (\R^d)^n$ to $\vbeta = \LayerOp(\vq;\, \mC) \in \R^d$.
% 对每个注意力头 h∈[H]，该层按下列公式计算。
For each head $h \in [H]$, it computes
\par\nobreak
\begingroup\smalldisplayfont\medmuskip=2mu\thickmuskip=3mu
\begin{subequations}\label{eq:tf_layer}
\begin{align}
  L_i^{(h)} &\defeq \frac{\ip{\mK_h \vc_i}{\mQ_h \vq}}{\sqrt{d}}, \label{eq:attn_logit}\\
  \vh^{(h)} &\defeq \sum_{i=1}^{n} \frac{\exp(L_i^{(h)})}{\sum_{r=1}^{n} \exp(L_r^{(h)})}\, \mV_h \vc_i, \label{eq:attn_head}\\
  \vh &\defeq \mW_O \big[\vh^{(1)} \,\Vert\, \cdots \,\Vert\, \vh^{(H)}\big], \label{eq:attn_combine}\\
  \vbeta &\defeq \mW_2\ReLU\!\big(\mW_1(\vh + \vq) + \vb_1\big) + \vb_2. \label{eq:mlp}
\end{align}
\end{subequations}\endgroup
% 这里 Q、K、V 是各头的 d×d 查询、键和值投影矩阵，W_O 将 H 个拼接的头输出合并为一个 d 维向量。
Here $\mQ_h, \mK_h, \mV_h \in \R^{d \times d}$ are \mathterm{\mnemonic{q}uery}, \mathterm{\mnemonic{k}ey}, and \mathterm{\mnemonic{v}alue} projections, and $\mW_O \in \R^{d \times Hd}$ combines the $H$ concatenated heads.
% W₁、W₂ 及偏置定义两层逐位置 ReLU 感知机（默认隐藏宽度 d_mlp=d，逐坐标取 ReLU(z)=max(0,z)）。
Parameters $\mW_1 \in \R^{d_{\mathrm{mlp}} \times d}$, $\mW_2 \in \R^{d \times d_{\mathrm{mlp}}}$, $\vb_1 \in \R^{d_{\mathrm{mlp}}}$, and $\vb_2 \in \R^d$ define a two-layer position-wise $\ReLU$ MLP (default width $d_{\mathrm{mlp}}{=}d$, entrywise $\ReLU(z) = \max(0, z)$).

% 位置编码。
\paragraph{\mnemonic{P}ositional \mnemonic{e}ncodings (PE).}
% 本文考虑从强到弱三种位置编码设定：纯加性且长度无关、纯加性且长度相关，以及不要求加性分解的一般逐词元嵌入。
In this paper, we consider three PE regimes for $\mE(x_i, i, n)$, from most to least restrictive:
(1)~purely additive, length-independent ($\ve_{\mathrm{tok}}(x_i) + \ve_{\mathrm{pos}}(i)$),
(2)~purely additive, length-dependent ($\ve_{\mathrm{tok}}(x_i) + \ve_{\mathrm{pos}}(i, n)$), and
(3)~general per-token embeddings ($\mE(x_i, i, n)$), which need not decompose additively.

% 布尔语言。
\paragraph{Boolean languages.}
% 本文在布尔语言族 {f_n : {0,1}^n -> {0,1}}_{n>=1} 上刻画表达力：
In this paper, we evaluate expressivity on Boolean language families $\{f_n : \{0,1\}^n \to \{0,1\}\}_{n \ge 1}$:
\begin{itemize}[itemsep=2pt, topsep=3pt, parsep=0pt, leftmargin=1em, labelsep=0.4em]
  % 词表与解码：令 {0,1} ⊆ V，由读出矩阵 W 对末位置最终状态 z 做严格最大值解码；若对所有 n≥1 和二进制输入都输出 fₙ(x)，则称模型计算该语言族。
  \item \textbf{Vocabulary and decoding.} We take $\{0,1\} \subseteq \Vocab$ and decode from the final last-token state $\vz \in \R^d$ with readout $\mW \in \R^{|\Vocab| \times d}$: strict argmax outputs $y \in \Vocab$ iff $(\mW \vz)_y > (\mW \vz)_{y'}$ for all $y' \in \Vocab \setminus \{y\}$. A model computes $\{f_n\}_{n \ge 1}$ if it outputs $f_n(\vx)$ for every $n \ge 1$ and $\vx \in \{0,1\}^n$.
  % 判别间隔：由于精确实数构造的得分差可能随长度 n 衰减，我们用最坏情况得分差度量数值分离度（如 Ω(1) 间隔与随长度衰减的间隔）。
  \item \textbf{Decision margin.} Because exact-real logit gaps can decay with length~$n$, we track the worst-case separation $\min_{\vx \in \{0,1\}^n} \abs{(\mW \vz)_1 - (\mW \vz)_0}$ to quantify numerical robustness (\eg $\Omega(1)$ vs.\ decaying with~$n$).
\end{itemize}

% 循环架构。
\subsection{Looped Architectures}
\label{sec:loop_models}

% 借助式 (1) 定义的单层更新算子 L_θ(q; C)，下面统一刻画非共享 Transformer 与两类典型的权重共享循环架构；三类架构均从末位置读出最终状态。
Using $\LayerOp(\vq;\, \mC)$ from \cref{eq:tf_layer}, we uniformly define unshared Transformers and two canonical weight-shared looped architectures. All three decode the final state at position~$n$.

% 定义：非共享 Transformer。
\begin{definition}[Unshared Transformer]
\label{def:tf}
% 从初始嵌入 α⁽⁰⁾ 出发，L 层、H 头、d 维的非共享 Transformer 属于 TF(L,H,d)，其使用 L 组互异参数 θ₁,…,θ_L 对全部位置 j∈[n] 同步更新，并以末位置 αₙ⁽ᴸ⁾ 读出。
Starting from $\valpha^{(0)} \in (\R^d)^n$, an unshared $L$-layer, $H$-head, $d$-dimensional \mathterm{\mnemonic{T}rans\mnemonic{f}ormer} in $\TF(L, H, d)$ applies $L$ distinct parameter sets $\theta_1, \dots, \theta_L$ synchronously across all $j \in [n]$ for $\ell = 1, \dots, L$:
\begin{equation}
  \valpha_j^{(\ell)} \defeq L_{\theta_\ell}\!\big(\valpha_j^{(\ell-1)};\, \valpha^{(\ell-1)}\big),
  \label{eq:def_tf}
\end{equation}
reading out $\vz = \valpha_n^{(L)}$.
\end{definition}

% 定义：标准循环。
\begin{definition}[Standard Looping]
\label{def:fslt}
% 从初始嵌入 α⁽⁰⁾ 出发，标准循环 Transformer 属于 LT(T,H,d)，在全部位置 j∈[n] 上以共享参数 θ 同步迭代 T 轮，并以 αₙ⁽ᵀ⁾ 读出。
Starting from $\valpha^{(0)} \in (\R^d)^n$, a standard \mathterm{\mnemonic{l}ooped \mnemonic{T}ransformer} in $\LT(T, H, d)$ applies the shared layer $\LayerOp$ synchronously across all $j \in [n]$ for $t = 1, \dots, T$:
\begin{equation}
  \valpha_j^{(t)} \defeq \LayerOp\!\big(\valpha_j^{(t-1)};\, \valpha^{(t-1)}\big),
  \label{eq:def_lt}
\end{equation}
reading out $\vz = \valpha_n^{(T)}$.
% 由于全部 n 个上下文状态 α⁽ᵗ⁻¹⁾ 每轮刷新，每轮都需重算所有上下文键与值，产生每轮 O(n²)（总计 O(Tn²)）的注意力计算量。在单次双向求值中仅需保留上一轮状态，而在自回归解码中为后续 token 保留各轮缓存会将 KV 显存扩大 T 倍。
Because all $n$ context states $\valpha^{(t-1)}$ refresh in every loop, each loop recomputes all context keys $\mK_h \valpha_i^{(t-1)}$ and values $\mV_h \valpha_i^{(t-1)}$, incurring $O(n^2)$ attention operations per loop ($O(T n^2)$ total). In single-pass bidirectional evaluation only the previous loop's states need to be retained, whereas under autoregressive decoding storing per-loop caches for future tokens multiplies KV cache memory by $T$.
\end{definition}

% 定义：冻结 KV 循环。
\begin{definition}[Frozen-KV Looping]
\label{def:qlt}
% 从初始查询状态 q⁽⁰⁾=αₙ⁽⁰⁾ 出发，冻结 KV 循环 Transformer 属于 FLT(T,H,d)，将上下文实参固定为初始嵌入 α⁽⁰⁾ 并仅迭代查询状态 T 轮，最后以 q⁽ᵀ⁾ 读出。
Starting from $\vq^{(0)} \defeq \valpha_n^{(0)}$, a \mathterm{\mnemonic{f}rozen-KV \mnemonic{l}ooped \mnemonic{T}ransformer} in $\FLT(T, H, d)$ fixes the context argument to the initial embeddings $\valpha^{(0)}$ and iterates only the query state for $t = 1, \dots, T$:
\begin{equation}
  \vq^{(t)} \defeq \LayerOp\!\big(\vq^{(t-1)};\, \valpha^{(0)}\big),
  \label{eq:def_flt}
\end{equation}
reading out $\vz = \vq^{(T)}$.
% 由于上下文键 kᵢ⁽ʰ⁾=K_h αᵢ⁽⁰⁾ 和值 vᵢ⁽ʰ⁾=V_h αᵢ⁽⁰⁾ 仅从 α⁽⁰⁾ 计算并缓存一次，注意力每轮只需 O(n) 计算量（总计 O(Tn)），且全部 T 轮共用单一 KV 缓存。
Because context keys $\vk_i^{(h)} \defeq \mK_h \valpha_i^{(0)}$ and values $\vv_i^{(h)} \defeq \mV_h \valpha_i^{(0)}$ are computed and cached once from $\valpha^{(0)}$, attention takes $O(n)$ operations per loop ($O(T n)$ total) using a single KV cache across all $T$ loops.
\end{definition}

% 模型类记号。
\paragraph{Model-class notation.}
% 我们用以下记号比较各架构族（完整符号汇总见记号附录）：
We compare families using these conventions (summarized in \cref{app:notation}):
\begin{itemize}[itemsep=2pt, topsep=3pt, parsep=0pt, leftmargin=1em, labelsep=0.4em]
  % 参数签名：C ∈ {TF, LT, FLT} 统一按 (深度或轮数, 头数 H, 维度 d) 索引；省略尾部参数表示在常数宽度或头数上取并集。
  \item \textbf{Class signatures.} Each family $\mathcal{C} \in \{\TF, \LT, \FLT\}$ is indexed by depth/loops, heads~$H$, and width~$d$: $\mathcal{C}(T, H, d)$. Omitting trailing arguments takes the union over constants: $\mathcal{C}(T, H) \defeq \bigcup_{d \ge 1} \mathcal{C}(T, H, d)$ and $\mathcal{C}(T) \defeq \bigcup_{H, d \ge 1} \mathcal{C}(T, H, d)$.
  % 包含与等价：C₁ ⊆ C₂ 表示 C₂ 可计算 C₁ 的全部语言族；真包含记为 ⊊，相互包含（表达力等价）记为 =，例如 T=1 时三类架构等价。
  \item \textbf{Inclusions and equivalence.} We write $\mathcal{C}_1 \subseteq \mathcal{C}_2$ if $\mathcal{C}_2$ computes every language family computed by $\mathcal{C}_1$, $\mathcal{C}_1 \subsetneq \mathcal{C}_2$ when the inclusion is strict, and $\mathcal{C}_1 = \mathcal{C}_2$ when both inclusions hold (\eg $\LT(1, H, d) = \FLT(1, H, d) = \TF(1, H, d)$).
\end{itemize}

% 任务定义。
\subsection{Tasks}
\label{sec:tasks}

% 我们研究以下四项形式任务：
We study four formal tasks:
\begin{itemize}[itemsep=2pt, topsep=3pt, parsep=0pt, leftmargin=1em, labelsep=0.4em]
  % 奇偶性：给定二进制串 x，输出 1 的个数模 2。
  \item \textbf{Parity ($\PARITY_n$)}~\citep{kozachinskiy2026parity}. Given $\vx \in \{0,1\}^n$, output $(\sum_{i=1}^n x_i) \bmod 2$.
  % 有序性：给定二进制串 x，输出其是否属于 0*1*。
  \item \textbf{Ordered ($\ORDERED_n$)}. Given $\vx \in \{0,1\}^n$, output $\ind{\vx \in 0^*1^*}$ (\ie $x_1 \le \dots \le x_n$).
  % 分层指针追踪：给定 k 个映射和起点 u₀，输出终点 u_k 的奇偶位或编号；输入含 (k+1)m+1 个词元，Alice 持偶数层、终点与查询，Bob 持奇数层。
  \item \textbf{Layered \mnemonic{P}ointer \mnemonic{C}hasing ($\PC_{k,m}$)}~\citep{nisan1993rounds}. Given $f_1, \dots, f_k : \{0,\dots,m{-}1\} \to \{0,\dots,m{-}1\}$ and $u_0 \in \{0,\dots,m{-}1\}$, output the parity (or identity) of $u_k = f_k(\cdots f_1(u_0)\cdots)$. Inputs use $n = (k{+}1)m + 1$ tokens: $km$ edges $(\ell{-}1, u) \mapsto (\ell, f_\ell(u))$, $m$ layer-$k$ sinks, and query $(0, u_0)$ at position~$n$. Alice holds even layers, sinks, and the query, while Bob holds odd layers.
  % 集合不相交：给定两个 m 位二进制向量 x 与 y，输出两者是否无公共 1 位；输入含 m 个 Alice、m 个 Bob 与 1 个查询词元。
  \item \textbf{Set \mnemonic{Disj}ointness ($\DISJ_m$)}~\citep{kalyanasundaram1992probabilistic}. Given $\vx, \vy \in \{0,1\}^m$, output $\ind{\forall u \in [m],\; x_u y_u = 0}$ using $m$ Alice ($\vx$), $m$ Bob ($\vy$), and one query token.
\end{itemize}
% 在 PC 和 DISJ 中，m≥1 表示定义域大小；具体实例与各任务既有研究分别见两处附录。
Here $m \ge 1$ denotes domain size in $\PC_{k,m}$ and $\DISJ_m$. Concrete examples appear in \cref{app:task_examples}, and \cref{app:task_prior_work} surveys prior work on these tasks.

% 标准循环。
\section{Standard Looping}
\label{sec:act1}

% 本节刻画 LT 相对于 TF 的表达能力：（1）在不增加注意力头的前提下精确模拟同深度的任意多层 TF（第 3.1 节）；（2）用循环替代并行头，并在两轮单头内模拟单层 TF 的任意多个头（第 3.2 节）。
We characterize $\LT$'s expressive power relative to $\TF$:
(1)~$\LT$ simulates any multi-layer $\TF$ of the same depth without extra heads (\cref{sec:thm1}), and
(2)~$\LT$ trades loops for parallel heads and simulates arbitrarily many heads of a one-layer $\TF$ in two single-head loops (\cref{sec:head_folding}).
% 最后，第 3.3 节表明两轮单头 LT 在 O(log i) 位置编码下可求解 PARITY，从而使单层包含关系成为真包含。
Finally, \cref{sec:thm2} shows that $\LT(2, 1)$ solves $\PARITY$ under $O(\log i)$ PEs, making the one-layer inclusion strict.

% 模拟多层深度。
\subsection{Simulating Depth}
\label{sec:thm1}

% 与为各层分配独立头的循环模拟不同，单层共享权重层通过拓宽隐状态保留头数。我们在第 3.2 节复用这种按时钟路由的状态布局来折叠并行头。
Whereas \citet{saunshi2025reasoning} assign separate heads to each layer, one shared layer widens the hidden state to keep the head count fixed. We reuse this clock-routed layout in \cref{sec:head_folding} to fold parallel heads.

% 图示深度模拟过程（Theorem 1，T=2）。
\begin{figure}[t]
  \centering
  \begin{tikzpicture}[state diagram, execute at begin picture={\semanticcolorsfalse},
    slot/.style={state cell, draw=black!28, fill=white, text=black!40},
    aslot/.style={state cell, draw=black!65, fill=black!7, line width=0.65pt,
                  font=\footnotesize\bfseries, text=black!90},
    clk/.style={state cell, draw=black!28, fill=white, text=black!40},
    aclk/.style={state cell, draw=black!65, fill=black!7, line width=0.65pt,
                 font=\footnotesize\bfseries, text=black!90},
    darr/.style={-{Stealth[length=3.8pt, width=2.6pt]}, draw=black!82, line width=0.85pt},
    carr/.style={-{Stealth[length=3.4pt, width=2.3pt]}, draw=black!55, line width=0.7pt, densely dashed},
    bias/.style={midway, fill=white, inner sep=0.8pt, text=black!65},
    lbl/.style={text=black!75}
  ]
    % Column headers
    \node[lbl] at (0.50, 2.52) {$B_0$};
    \node[lbl] at (1.50, 2.52) {$B_1$};
    \node[lbl] at (2.50, 2.52) {$B_2$};
    \node[lbl] at (3.90, 2.52) {$s_0$};
    \node[lbl] at (4.90, 2.52) {$s_1$};

    % Row 0 (t = 0)
    \node[lbl, anchor=east] at (-0.12, 2.12) {$\tilde{\valpha}^{(0)}$};
    \node[aslot] (r0b0) at (0.50, 2.12) {$\valpha^{(0)}$};
    \node[slot]  (r0b1) at (1.50, 2.12) {$0$};
    \node[slot]  (r0b2) at (2.50, 2.12) {$0$};
    \node[aclk]  (r0s0) at (3.90, 2.12) {$1$};
    \node[clk]   (r0s1) at (4.90, 2.12) {$0$};

    % Row 1 (t = 1)
    \node[lbl, anchor=east] at (-0.12, 1.06) {$\tilde{\valpha}^{(1)}$};
    \node[slot]  (r1b0) at (0.50, 1.06) {$0$};
    \node[aslot] (r1b1) at (1.50, 1.06) {$\valpha^{(1)}$};
    \node[slot]  (r1b2) at (2.50, 1.06) {$0$};
    \node[clk]   (r1s0) at (3.90, 1.06) {$0$};
    \node[aclk]  (r1s1) at (4.90, 1.06) {$1$};

    % Row 2 (t = 2)
    \node[lbl, anchor=east] at (-0.12, 0.00) {$\tilde{\valpha}^{(2)}$};
    \node[slot]  (r2b0) at (0.50, 0.00) {$0$};
    \node[slot]  (r2b1) at (1.50, 0.00) {$0$};
    \node[aslot] (r2b2) at (2.50, 0.00) {$\valpha^{(2)}$};
    \node[clk]   (r2s0) at (3.90, 0.00) {$0$};
    \node[clk]   (r2s1) at (4.90, 0.00) {$0$};

    % Step 1 transitions
    \draw[darr] (r0b0.south) -- (0.50, 1.59) -- (1.50, 1.59) -- (r1b1.north);
    \node[fill=white, inner sep=0.6pt, text=black!85]
      at (1.00, 1.59) {$\LayerOp\,(\theta_1)$};
    \draw[carr] (r0s0.south) -- (3.90, 1.59)
      -- node[bias] {bias} (4.90, 1.59) -- (r1s1.north);

    % Step 2 transitions
    \draw[darr] (r1b1.south) -- (1.50, 0.53) -- (2.50, 0.53) -- (r2b2.north);
    \node[fill=white, inner sep=0.6pt, text=black!85]
      at (2.00, 0.53) {$\LayerOp\,(\theta_2)$};
    \draw[carr] (r1s1.south) -- node[bias] {bias} (r2s1.north);
  \end{tikzpicture}
  % 图示深度模拟过程（Theorem 1，T=2）：激活的数据块（B₀→B₁→B₂）与独热时钟位（s₀→s₁）每轮右移。
  \caption{\textbf{Simulating depth (\cref{thm:collapse}, $T{=}2$).}
  Active data block ($B_0 \to B_1 \to B_2$) and one-hot clock ($s_0 \to s_1$) shift right each loop.}
  \label{fig:depth_simulation}
\end{figure}
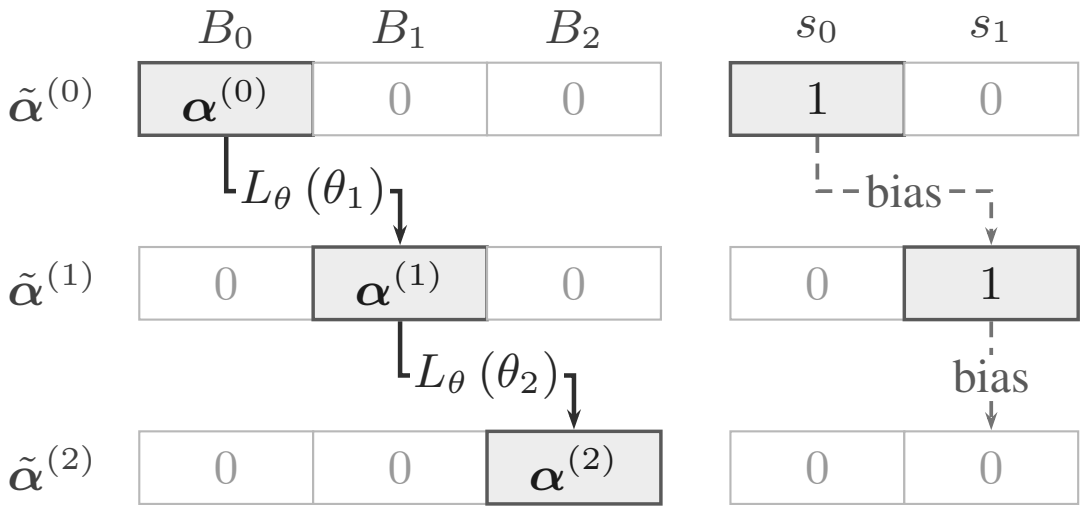

\begin{restatable}{theorem}{thmCollapse}
\label{thm:collapse}
% 对任意 T、H、d≥1，宽度为 (T+1)d+T 的零偏置 LT 可用 T 轮、H 个头在全部实数输入上精确模拟 TF(T,H,d)。
For all $T, H, d \ge 1$, every model in $\TF(T, H, d)$ is simulated identically on $(\R^d)^n$ by a zero-bias model in $\LT(T, H, (T{+}1)d{+}T)$.
\end{restatable}
\begin{proof}
% 证明见附录中权重共享模拟的构造。
See \cref{app:proof_collapse}.
\end{proof}

% 如图 1 所示，我们通过仿射填充 Pad 将每个初始状态拓宽至 d′=(T+1)d+T，划分出 T+1 个宽度为 d 的数据块和 T 位独热时钟（初始仅 s₀=1）。
As shown in \cref{fig:depth_simulation}, we widen each input to $d' = (T{+}1)d{+}T$ via \mathterm{affine input \mnemonic{pad}ding}:
\begingroup\smalldisplayfont\medmuskip=2mu\thickmuskip=3mu
\begin{equation*}
  \tilde{\valpha}_i^{(0)} \defeq \Pad(\valpha_i^{(0)}) \defeq (\valpha_i^{(0)},\, 0, \dots, 0;\, 1, 0, \dots, 0),
\end{equation*}\endgroup
partitioning the hidden state into $T{+}1$ disjoint width-$d$ data blocks ($B_0, \dots, B_T$) and a $T$-bit one-hot clock ($s_0, \dots, s_{T-1}$, initialized to $s_0 = 1$).
% 共享层 L_θ 将各目标层参数 θ₁,…,θ_T 分别放置在互不干扰的数据块上。第 t 轮中只有块 B_{t-1} 和时钟位 s_{t-1} 非零，因此仅有 θ_t 生效，并由 s_{t-1} 在零偏置下提供该层偏置。
The shared layer $\LayerOp$ packs the $T$ target layers $\theta_1, \dots, \theta_T$ onto disjoint blocks without interference. At loop~$t$, only block $B_{t-1}$ and clock bit $s_{t-1}$ are nonzero, so only $\theta_t$ activates, with $s_{t-1}$ supplying its per-layer biases even at zero shared bias.
% 每轮输出将更新后的表示写入下一块 B_t、将时钟推进到 s_t 并清空旧块 B_{t-1}，从而在 B_T 中精确得到原模型的最终输出。
Each loop writes the updated representation into $B_t$, advances the clock to $s_t$, and zeroes out $B_{t-1}$, leaving the exact $T$-layer output in $B_T$.

% 折叠并行注意力头。
\subsection{Folding Parallel Heads}
\label{sec:head_folding}

% 借助第 3.1 节的时钟路由，LT 也能用循环轮数替代并行注意力头，并保留任意纯加性、长度无关的位置编码。
Using the clock routing of \cref{sec:thm1}, $\LT$ also trades loops for parallel attention heads while preserving any purely additive, length-independent PE.

\begin{restatable}{proposition}{propTimeForHeads}
\label{prop:time_for_heads}
% 对任意 L,H≥1，单头标准循环可用 LH 轮模拟 L 层 H 头的非共享 Transformer，并保留所述位置编码。
For all $L, H \ge 1$, $\TF(L, H) \subseteq \LT(L{\cdot}H, 1)$, preserving any purely additive, length-independent positional encoding.
\end{restatable}
\begin{proof}
% 证明见附录中按轮调度注意力头的构造。
See \cref{app:proof_time_for_heads}.
\end{proof}

% 构造思路是在第 3.1 节的块对角时钟基础上，为每个原层分配 H 个连续循环。单共享头每轮计算原层的一个头并写入独立数据块，集齐 H 个头后再执行该层 MLP。
The construction refines the block-diagonal clock of \cref{sec:thm1} by assigning $H$ consecutive loops to each original layer. The single shared head evaluates one head per loop, accumulates the $H$ outputs in disjoint blocks, and applies the layer MLP once all $H$ heads complete.

% 示例：有序性。
\paragraph{Example: \ORDERED{}.}
% 在附录中，我们在长度无关的 (i,i²) 位置编码下用 LT(2,1,17) 实现了 ORDERED：单个共享头在第一轮定位末个 0，在第二轮定位首个 1，再由读出判断次序。
In \cref{app:proof_time_for_heads}, we implement $\ORDERED$ in $\LT(2, 1, 17)$ under length-independent $(i, i^2)$ PEs. The single shared head locates the last $0$ in loop~1 and the first $1$ in loop~2, and the readout checks their order.

% 采用一般逐词元嵌入后，两轮单头模型能同时模拟任意常数个并行头。
Under general per-token embeddings $\mE(x_i, i, n)$, two single-head loops simulate any fixed number of parallel heads simultaneously.

% 图示两轮单头折叠两个并行头，分别画出末位比特的两种取值。
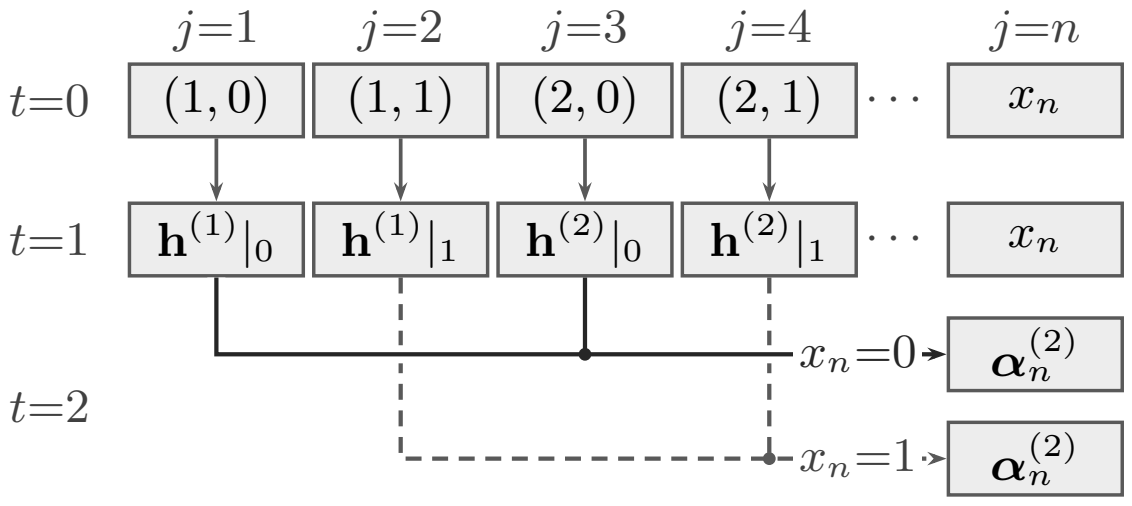
\begin{figure}[t]
  \centering
  \begin{tikzpicture}[state diagram, execute at begin picture={\semanticcolorsfalse},
    worker/.style={state cell, draw=black!65, fill=black!7, line width=0.65pt},
    zero state/.style={state cell, draw=black!65, fill=black!7, line width=0.65pt},
    one state/.style={state cell, draw=black!65, fill=black!7, line width=0.65pt},
    query/.style={state cell, draw=black!65, fill=black!7, line width=0.65pt},
    tip/.style={-{Stealth[length=3.6pt, width=2.5pt]}},
    zero path/.style={draw=black!85, line width=0.8pt},
    one path/.style={draw=black!65, line width=0.8pt, densely dashed},
    condition/.style={fill=white, inner sep=1pt, font=\footnotesize},
    lbl/.style={text=black!75}
  ]
    % Position headers, worker assignments, and the four candidate head outputs
    \foreach \j/\x/\h/\b/\style in {
      1/0.49/1/0/zero state, 2/1.55/1/1/one state,
      3/2.61/2/0/zero state, 4/3.67/2/1/one state} {
      \node[lbl] at (\x, 2.52) {$j{=}\j$};
      \node[worker] (r0w\j) at (\x, 2.12) {$(\h,\b)$};
      \node[\style] (r1w\j) at (\x, 1.32) {$\vh^{(\h)}|_{\b}$};
      \draw[tip, draw=black!65, line width=0.7pt] (r0w\j.south) -- (r1w\j.north);
    }
    \node[lbl] at (5.20, 2.52) {$j{=}n$};
    \foreach \t/\y in {0/2.12, 1/1.32} {
      \node[lbl, anchor=east] at (-0.12, \y) {$t{=}\t$};
      \node[lbl] at (4.41, \y) {$\cdots$};
      \node[query] at (5.20, \y) {$x_n$};
    }

    % Both branches are alternatives at the same last position and loop step.
    \node[lbl, anchor=east] at (-0.12, 0.36) {$t{=}2$};
    \node[zero state] (out0) at (5.20, 0.66) {$\valpha_n^{(2)}$};
    \node[one state]  (out1) at (5.20, 0.06) {$\valpha_n^{(2)}$};

    \draw[one path, tip] (r1w2.south) |- (out1.west);
    \draw[one path] (r1w4.south) -- (r1w4.south |- out1);
    \fill[black!65] (r1w4.south |- out1) circle (1.2pt);

    % The white underlay distinguishes crossings from the two marked joins.
    \draw[zero path, tip, preaction={draw=white, line width=3.4pt}]
      (r1w1.south) |- (out0.west);
    \draw[zero path] (r1w3.south) -- (r1w3.south |- out0);
    \fill[black!85] (r1w3.south |- out0) circle (1.2pt);

    \node[condition, text=black!85] at (4.18, 0.66) {$x_n{=}0$};
    \node[condition, text=black!75] at (4.18, 0.06) {$x_n{=}1$};
  \end{tikzpicture}
  % 图示两轮单头折叠多头（Theorem 2，H=2）：第一轮并行计算各 (h,b) 头-比特对，第二轮汇总与 x_n 匹配的两项输出。
  \caption{\textbf{Folding parallel heads (\cref{thm:head_folding}, $H{=}2$).}
  Loop~1 computes each head--bit pair $(h,b)$ in parallel, and loop~2 combines the two outputs matching~$x_n$.}
  \label{fig:head_folding}
\end{figure}

\begin{restatable}{theorem}{thmHeadFolding}
\label{thm:head_folding}
% 允许一般逐词元嵌入时，对每个 H≥1，单层 H 头模型类都包含于两轮单头 LT 模型类。
Under general per-token embeddings, $\TF(1, H) \subseteq \LT(2, 1)$ for every $H \ge 1$.
\end{restatable}
\begin{proof}
% 证明见附录中的多头折叠构造。
See \cref{app:proof_head_folding}.
\end{proof}

% 如图 2 所示，这一两轮构造直接利用了并行上下文更新，将不同上下文位置充当并行工作位。
As illustrated in \cref{fig:head_folding}, this construction directly exploits parallel context updates by using context positions as parallel workers.
% 当 n≥2H 时，前 2H 个上下文位置各自对应一对（头编号 h，假设末位比特 b∈{0,1}）。第一轮各工作位并行模拟第 h 个头（假设末位比特为 b）的注意力输出，并写入刷新后的状态。
For lengths $n \ge 2H$, the first $2H$ positions specialize to head--bit pairs $(h, b) \in [H] \times \{0, 1\}$. In loop~1, each worker simulates head~$h$ (assuming $x_n = b$) in parallel and stores its output in the updated context state.
% 第二轮中，末位置汇总与真实末位比特 xₙ 匹配的 H 个已刷新工作位并施加目标 MLP；而仅有有限种情况的短输入（n<2H）则由同一常数宽度权重内的查表分支处理。
In loop~2, position~$n$ aggregates the $H$ refreshed workers matching $x_n$ and applies the target MLP, while the finitely many short inputs ($n < 2H$) use a fixed lookup branch within the same constant-width weights.

% 示例：两轮计算奇偶性。
\subsection{Example: \PARITY{} in Two Loops}
\label{sec:thm2}

% 下面以任意单层 TF 都无法求解的 PARITY 为例，表明两轮单头 LT 即使在纯加性、长度无关的 O(log i) 位置编码下也能求解该任务。
Next, two single-head loops solve $\PARITY$ even under purely additive, length-independent $O(\log i)$ PEs, beyond any one-layer $\TF(1, H)$.

\begin{restatable}{theorem}{thmParityLogPe}
\label{thm:parity_log_pe}
% 在纯加性、长度无关且增长为 O(log i) 的位置编码下，PARITY 属于 LT(2,1)。
Under purely additive, length-independent positional encodings of growth $O(\log i)$, $\PARITY \in \LT(2, 1)$.
\end{restatable}
\begin{proof}
% 证明见附录中的对数位置编码构造。
See \cref{app:proof_parity_log_pe}.
\end{proof}

% 直观上，第一轮各位置通过对位置 1 施加 softmax 权重 c_j，在不知序列长度 n 的情况下并行检验不同的奇数和候选值，第二轮均匀汇总结果。
In loop~1, each position uses softmax weight $c_j$ on position~$1$ to test odd-sum candidate $c_j$ in parallel without knowing~$n$, and loop~2 averages these tests uniformly.
% 将多头折叠与两轮奇偶性结果结合，可得折叠定理中的包含关系是真包含。
Combining \cref{thm:head_folding,thm:parity_log_pe} makes the inclusion in \cref{thm:head_folding} strict.

\begin{corollary}
\label{cor:strict_folding}
% 在一般逐词元嵌入下，对每个 H≥1，单层 H 头 TF 都是两轮单头 LT 的真子类。
Under general per-token embeddings, $\TF(1, H) \subsetneq \LT(2, 1)$ for every $H \ge 1$.
\end{corollary}
\begin{proof}
% 包含关系由多头折叠定理给出。
Inclusion holds by \cref{thm:head_folding}.
% 严格性来自两轮构造与已有单层奇偶性下界。
Strictness follows from \cref{thm:parity_log_pe} and the one-layer $\PARITY$ lower bound~\citep{kozachinskiy2026parity}.
\end{proof}

% 允许长度相关的加性位置编码后，中间 MLP 与非均匀注意力均非两轮计算 PARITY 所各自必需。
With length-dependent additive PEs, neither intermediate MLPs nor non-uniform attention is individually required for two-loop $\PARITY$.
% 记 LT^attn(T,H,d) 为省去中间 MLP、仅保留末尾一个 1-ReLU 读出的仅注意力消融变体。
Let $\LT^{\mathrm{attn}}(T, H, d)$ denote the \mathterm{\mnemonic{att}e\mnemonic{n}tion-only} ablation without intermediate MLPs ($\valpha_j^{(t)} = \valpha_j^{(t-1)} + \vh_j^{(t)}$, with one final $1$-$\ReLU$ readout).

\begin{restatable}{proposition}{propParityAblations}
\label{prop:parity_ablations}
% 在纯加性、长度相关的位置编码下，两种模型都能计算 PARITY：仅注意力的两轮单头 LT，以及采用均匀注意力和有界嵌入的两轮单头 LT。
Under purely additive, length-dependent positional encodings, $\PARITY$ is computed in both $\LT^{\mathrm{attn}}(2, 1)$ and $\LT(2, 1)$ with uniform attention ($\mQ = \mK = \vzero$) and bounded embeddings.
\end{restatable}
\begin{proof}
% 证明见附录中两种消融模型的构造。
See \cref{app:proof_parity_ablations}.
\end{proof}

% 命题 2 表明，相对单层 TF 的表达力提升来自循环结构本身。即使共享参数且省去中间 MLP 或仅用均匀注意力，两轮循环依然能计算奇偶性。
\Cref{prop:parity_ablations} shows that the expressive gain over one-layer $\TF$ comes from the loop structure itself. Even with shared weights and no intermediate MLPs or non-uniform attention, two loops still compute $\PARITY$.
% 两种构造共享同一思路：第一轮先算出输入比特的均值，再以两种方式送入第二轮。
In both constructions, loop~1 computes the input-bit average, which feeds loop~2 in two ways.
% 无中间 MLP 时，第二轮将均值与按长度缩放的键配对以定位对应位置并读出奇偶性。
Without intermediate MLPs, loop~2 pairs this average with length-scaled keys to locate the matching position and read its parity.
% 均匀注意力时，各词元对广播后的均值施加按位置索引的 ReLU 阈值，第二轮对结果求平均即可得到奇偶性。
With uniform attention, tokens apply per-position $\ReLU$ thresholds to the broadcast average, and loop~2 averages the results.

% 冻结 KV 循环。
\section{Frozen-KV Looping}
\label{sec:act3}

% 本节先刻画少量自适应查询即可使两轮 FLT 追平 LT 的情形（第 4.1 节），再建立有限精度下在轮次与带宽上分离 FLT 与 LT 的通信瓶颈（第 4.2 节），最后分析先 LT 后 FLT 的混合调度（第 4.3 节）。
In this section, we show when two-loop $\FLT$ matches $\LT$ via adaptive queries (\cref{sec:qlt_positive}), establish the finite-precision communication bottleneck in rounds and bandwidth (\cref{sec:qlt_hierarchy}), and analyze a hybrid $\LT$-then-$\FLT$ schedule (\cref{sec:outlook}).

% 当少量自适应查询足够时。
\subsection{When Adaptive Queries Suffice}
\label{sec:qlt_positive}

% 图示冻结 KV 循环的两轮自适应查询（Proposition 3）。
\begin{figure}[t]
  \centering
  \tikzset{
    agg diagram/.style={state diagram, x=1cm, y=1cm, execute at begin picture={\semanticcolorsfalse}},
    agg cell/.style={state cell, minimum width=0.50cm},
    agg qcell/.style={state cell, minimum width=0.62cm, draw=black!65, fill=black!7, line width=0.65pt},
    val cell/.style={agg cell, draw=black!32, fill=white, text=black!75},
    rd cell/.style={agg cell, draw=black!65, fill=black!7, line width=0.65pt},
    q step/.style={draw=black!55, -{Stealth[length=3pt, width=2pt]}, line width=0.6pt},
    kv stay/.style={draw=black!38, -{Stealth[length=2.8pt, width=2pt]}, line width=0.55pt},
    q read/.style={draw=black!85, densely dashed, -{Stealth[length=3.3pt, width=2.3pt]},
                   line width=0.75pt, preaction={draw=white, line width=1.9pt}},
    q bus/.style={draw=black!85, densely dashed, line width=0.75pt},
    lbl txt/.style={text=black!75, inner sep=0.6pt}
  }
  \begin{subfigure}[t]{0.52\linewidth}
    \centering
    \begin{tikzpicture}[agg diagram]
      % Column headers: Q and positions 1..4
      \node[lbl txt] at (0, 0.43) {$Q$};
      \foreach \pos in {1,2,3,4}
        \node[lbl txt] at ({0.88+0.58*(\pos-1)}, 0.43) {$\pos$};

      % Row labels
      \foreach \t in {0,1,2}
        \node[lbl txt, anchor=east] at (-0.38, {-0.92*\t}) {$t{=}\t$};

      % Query column
      \node[agg qcell] (aq0) at (0, 0) {$\vq^{(0)}$};
      \node[agg qcell] (aq1) at (0, -0.92) {$2$};
      \node[agg qcell] (aq2) at (0, -1.84) {$2{<}3$};

      % Frozen context rows (input 0011)
      \foreach \t/\sel in {0/2, 1/3, 2/-1} {
        \foreach \pos/\bit in {1/0, 2/0, 3/1, 4/1} {
          \ifnum\pos=\sel\relax \def\cstyle{rd cell}\else \def\cstyle{val cell}\fi
          \node[\cstyle] (av\t-\pos) at ({0.88+0.58*(\pos-1)}, {-0.92*\t}) {$\bit$};
        }
      }

      % Frozen KV arrows (unchanged across loops)
      \foreach \pos in {1,2,3,4} {
        \draw[kv stay] (av0-\pos.south) -- (av1-\pos.north);
        \draw[kv stay] (av1-\pos.south) -- (av2-\pos.north);
      }

      % Query updates and adaptive reads
      \draw[q step] (aq0.south) -- (aq1.north);
      \draw[q step] (aq1.south) -- (aq2.north);
      \draw[q read] (av0-2.south west) -- (aq1.north east);
      \draw[q read] (av1-3.south west) -- (aq2.north east);
    \end{tikzpicture}
    \caption{$\ORDERED$ ($0011$)}\label{fig:agg_ordered}
  \end{subfigure}\hfill
  \begin{subfigure}[t]{0.46\linewidth}
    \centering
    \begin{tikzpicture}[agg diagram]
      % Column headers: Q and 0-indexed keys 0..3
      \node[lbl txt] at (0, 0.43) {$Q$};
      \foreach \key in {0,1,2,3}
        \node[lbl txt] at ({0.88+0.58*\key}, 0.43) {$\key$};

      % Query column
      \node[agg qcell] (bq0) at (0, 0) {$\vq^{(0)}$};
      \node[agg qcell] (bq1) at (0, -0.92) {$2$};
      \node[agg qcell] (bq2) at (0, -1.84) {\scriptsize even};

      % Frozen context rows (input 1010)
      % t = 0: uniform read across all 4 frozen tokens
      \foreach \key/\bit in {0/1, 1/0, 2/1, 3/0}
        \node[rd cell] (bv0-\key) at ({0.88+0.58*\key}, 0) {$\bit$};
      % t = 1: adaptive lookup at key 2
      \foreach \key/\bit in {0/1, 1/0, 2/1, 3/0} {
        \ifnum\key=2\relax \def\cstyle{rd cell}\else \def\cstyle{val cell}\fi
        \node[\cstyle] (bv1-\key) at ({0.88+0.58*\key}, -0.92) {$\bit$};
      }
      % t = 2: frozen context unchanged
      \foreach \key/\bit in {0/1, 1/0, 2/1, 3/0}
        \node[val cell] (bv2-\key) at ({0.88+0.58*\key}, -1.84) {$\bit$};

      % Frozen KV arrows (unchanged across loops)
      \foreach \key in {0,1,2,3} {
        \draw[kv stay] (bv0-\key.south) -- (bv1-\key.north);
        \draw[kv stay] (bv1-\key.south) -- (bv2-\key.north);
      }

      % Query updates
      \draw[q step] (bq0.south) -- (bq1.north);
      \draw[q step] (bq1.south) -- (bq2.north);

      % Loop 1: uniform aggregation bus across all 4 frozen tokens -> q1 (offset left of gray KV arrows)
      \draw[q read] ({0.88+0.58*3-0.12}, -0.46) -- (0.56, -0.46) -- (bq1.north east);
      \foreach \key in {0,1,2,3} {
        \draw[q bus] ([xshift=-0.12cm]bv0-\key.south) -- ({0.88+0.58*\key-0.12}, -0.46);
        \fill[black!85] ({0.88+0.58*\key-0.12}, -0.46) circle (1.0pt);
      }

      % Loop 2: adaptive lookup at key 2 -> q2
      \draw[q read] (bv1-2.south west) -- (bq2.north east);
    \end{tikzpicture}
    \caption{$\PARITY$ ($1010$)}\label{fig:agg_parity}
  \end{subfigure}
  % 图示 FLT 中的两轮自适应查询（Proposition 3）：查询 Q 读取冻结上下文两次，在 (a) ORDERED 上依次定位末个 0 与首个 1，在 (b) PARITY 上先统计前缀中 1 的个数再按 0 起始键查表读出对应奇偶性。
  \caption{\textbf{Two-loop adaptive queries in $\FLT$ (\cref{prop:qlt_positive}).}
  Query~$Q$ reads the frozen context twice: locating last~$0$ then first~$1$ on $\ORDERED$~\textbf{(a)}, and counting prefix ones then reading $0$-indexed key $S'$'s parity on $\PARITY$~\textbf{(b)}.}
  \label{fig:global_aggregation}
\end{figure}
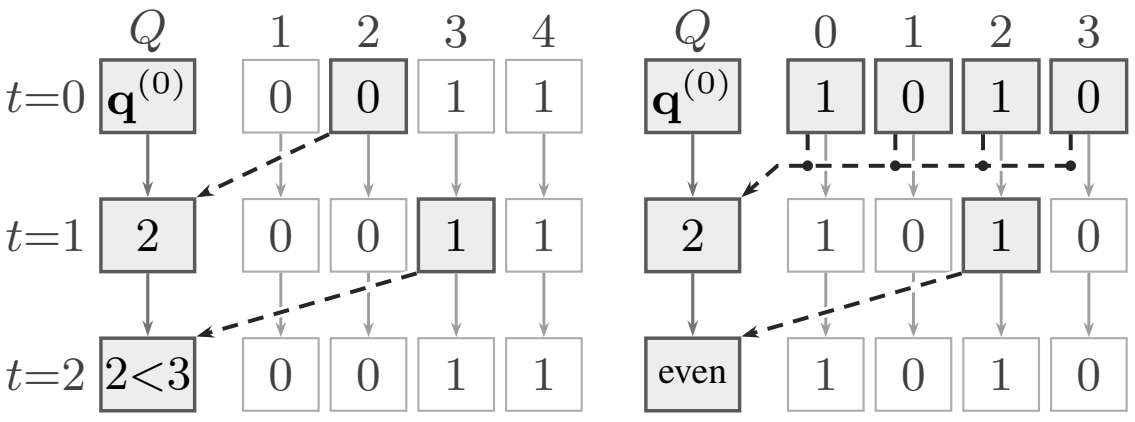

\begin{restatable}{proposition}{propQltPositive}
\label{prop:qlt_positive}
% 两轮单头 FLT 均可以 Ω(1) 判别间隔计算两项任务：纯加性、长度无关的 (i,i²) 位置编码下的 ORDERED，以及纯加性、长度相关位置编码下的 PARITY。
$\ORDERED \in \FLT(2, 1)$ under purely additive, length-independent $(i, i^2)$ positional encodings, and $\PARITY \in \FLT(2, 1)$ under purely additive, length-dependent positional encodings, both with $\Omega(1)$ decision margin.
\end{restatable}
\begin{proof}
% 证明见附录中的冻结 KV 自适应查询构造。
See \cref{app:proof_qlt_positive}.
\end{proof}

% 如图 3 所示，尽管上下文键值保持冻结，两项任务仍可通过两轮自适应查询完成。第一轮查询词元从缓存上下文中取回中间统计量写入自身状态，第二轮再据此发起自适应查询检索最终目标。
As shown in \cref{fig:global_aggregation}, both tasks are solved by two adaptive queries over the same frozen context. In loop~1, the query token retrieves an intermediate statistic from the cached context into its own state. In loop~2, it uses that updated state to query the frozen context for the final target.
% 具体而言，在 ORDERED 上，两轮依次定位最后一个 0 与第一个 1 并比较位置先后。在 PARITY 上，第一轮通过均匀注意力汇总 1 的个数，第二轮再查找对应键位存储的奇偶性并与末位比特结合。
On $\ORDERED$, the two loops locate the last $0$ and the first $1$ in turn and compare their positions. On $\PARITY$, loop~1 aggregates the count of ones via uniform attention, and loop~2 looks up the matching key to read its stored parity and combine it with the last bit.
% 因此，这类只需少量查询的任务掩盖了冻结 KV 缓存的表达力代价。
Such few-query tasks therefore hide the expressivity cost of a frozen KV cache.

% 冻结 KV 的通信瓶颈。
\subsection{The Frozen-KV Communication Bottleneck}
\label{sec:qlt_hierarchy}

% 当任务不能只靠少数几次查询解决时，在 FLT 中冻结初始 KV 缓存会带来一个普适的通信瓶颈。由于上下文键和值不再更新，跨上下文信息只能经过单个查询状态传递。
When a task requires more than a few queries, freezing the initial KV cache in $\FLT$ imposes a general communication bottleneck. Because context keys and values stay fixed, cross-context information passes only through the single query state.

% 有限精度模型。
\paragraph{Finite-precision model.}
\label{sec:finite_precision}
% 通信下界要求限制数值精度，因为单个无限精度标量可以编码任意多位信息。
Communication lower bounds require bounded precision, since one infinite-precision scalar can encode arbitrarily many bits (\cf \citealt{kozachinskiy2025strassen}).
% 本文下文用 LT_p 和 FLT_p 表示 LT 和 FLT 的 p 位实现，每个坐标占 p 位。
We denote $p$-bit realizations of $\LT$ and $\FLT$ by $\LT_p(T, H, d)$ and $\FLT_p(T, H, d)$, with $p$ bits per coordinate.
% 对任意上下文二分 A ⊔ B = [n]，每个头在任一侧 S ∈ {A,B} 上使用量化指数权重 w_i^(h)，以 O(dp) 位分别计算局部和 ∑ w_i^(h) v_i^(h) 与 ∑ w_i^(h)。
Across any partition $A \sqcup B = [n]$, each head uses quantized exponential weights $w_i^{(h)}$ to compute partial sums $\sum_{i \in S} w_i^{(h)} \vv_i^{(h)}$ and $\sum_{i \in S} w_i^{(h)}$ in $O(dp)$ bits on each side $S \in \{A, B\}$.
% 随后每个头与次序无关地相加 A 和 B 两侧的局部和，再执行一次确定性除法。
Each head then adds the partial sums from $A$ and $B$ order-independently and performs one deterministic division.
% 这一分块 softmax 规则对应硬件实现，并使上下界处于同一 O(Hdp) 位算术模型中（补充细节见背景附录）。
This tiled softmax rule mirrors hardware implementations and places our lower and upper bounds in the same $O(Hdp)$-bit model (\cref{app:background}).

% 图示 Lemma 1 的交替持有通信协议（T=2）：对比朴素 2T 条往返消息与交替持有 T 条单向消息。
\begin{figure}[t]
  \centering
  \tikzset{
    comm diagram/.style={state diagram, x=1cm, y=1cm, execute at begin picture={\semanticcolorsfalse}},
    qbox/.style={state cell, minimum width=0.62cm, minimum height=0.44cm,
                 draw=black!65, fill=black!7, line width=0.65pt},
    lifeline/.style={draw=black!22, line width=0.55pt, densely dotted},
    nmsg/.style={draw=black!78, -{Stealth[length=3.3pt, width=2.3pt]}, line width=0.75pt},
    amsg/.style={draw=black!82, -{Stealth[length=3.5pt, width=2.4pt]}, line width=0.8pt},
    mlbl/.style={font=\scriptsize, fill=white, inner sep=1pt, text=black!80},
    hlbl/.style={font=\footnotesize, text=black!80, inner sep=0.6pt}
  }
  \begin{subfigure}[t]{0.48\linewidth}
    \centering
    \begin{tikzpicture}[comm diagram]
      % Party headers and vertical lifelines
      \node[hlbl] at (0, 0.44) {Alice ($A$)};
      \node[hlbl] at (1.96, 0.44) {Bob ($B$)};
      \draw[lifeline] (0, 0.24) -- (0, -2.52);
      \draw[lifeline] (1.96, 0.24) -- (1.96, -2.52);

      % Time step labels
      \foreach \t in {0,1,2}
        \node[hlbl, text=black!75, anchor=east] at (-0.42, {-1.16*\t}) {$t{=}\t$};

      % Query always stays at Alice
      \node[qbox] (nq0) at (0, 0) {$\vq^{(0)}$};
      \node[qbox] (nq1) at (0, -1.16) {$\vq^{(1)}$};
      \node[qbox] (nq2) at (0, -2.32) {$\vq^{(2)}$};

      % Loop 1: 2 messages (A -> B, B -> A)
      \draw[nmsg] (0.35, -0.10) -- (1.92, -0.44);
      \node[mlbl] at (1.14, -0.27) {$\vq^{(0)}$};
      \draw[nmsg] (1.92, -0.68) -- (0.35, -1.04);
      \node[mlbl] at (1.14, -0.86) {$\mathrm{sum}_B$};

      % Loop 2: 2 messages (A -> B, B -> A)
      \draw[nmsg] (0.35, -1.26) -- (1.92, -1.60);
      \node[mlbl] at (1.14, -1.43) {$\vq^{(1)}$};
      \draw[nmsg] (1.92, -1.84) -- (0.35, -2.20);
      \node[mlbl] at (1.14, -2.02) {$\mathrm{sum}_B$};
    \end{tikzpicture}
    \caption{Naive ($2T$ msgs)}\label{fig:comm_naive}
  \end{subfigure}\hfill
  \begin{subfigure}[t]{0.49\linewidth}
    \centering
    \begin{tikzpicture}[comm diagram]
      % Party headers and vertical lifelines
      \node[hlbl] at (0, 0.44) {Alice ($A$)};
      \node[hlbl] at (2.42, 0.44) {Bob ($B$)};
      \draw[lifeline] (0, 0.24) -- (0, -2.52);
      \draw[lifeline] (2.42, 0.24) -- (2.42, -2.52);

      % Query alternates between Alice and Bob
      \node[qbox] (aq0) at (0, 0) {$\vq^{(0)}$};
      \node[qbox] (aq1) at (2.42, -1.16) {$\vq^{(1)}$};
      \node[qbox] (aq2) at (0, -2.32) {$\vq^{(2)}$};

      % Loop 1: 1 message (A -> B), Bob computes q^(1) locally
      \draw[amsg] (0.35, -0.14) -- (2.07, -1.02);
      \node[mlbl] at (1.21, -0.58) {$\vq^{(0)}\!,\mathrm{sum}_A$};

      % Loop 2: 1 message (B -> A), Alice computes q^(2) locally
      \draw[amsg] (2.07, -1.30) -- (0.35, -2.18);
      \node[mlbl] at (1.21, -1.74) {$\vq^{(1)}\!,\mathrm{sum}_B$};
    \end{tikzpicture}
    \caption{Alternating ($T$ msgs)}\label{fig:comm_alt}
  \end{subfigure}
  % 图示 Lemma 1 的交替持有协议（T=2）：（a）把查询留在 Alice 需 2T 条消息；（b）移交查询与局部 softmax 和仅需 T 条消息。
  \caption{\textbf{Alternating ownership (\cref{lem:comm_bottleneck}, $T{=}2$).}
  \textbf{(a)}~Keeping $\vq^{(t)}$ at Alice takes $2T$ messages.
  \textbf{(b)}~Passing $\vq^{(t)}$ with each partial softmax sum ($\mathrm{sum}_A, \mathrm{sum}_B$) takes $T$ messages.}
  \label{fig:alternating_ownership}
\end{figure}
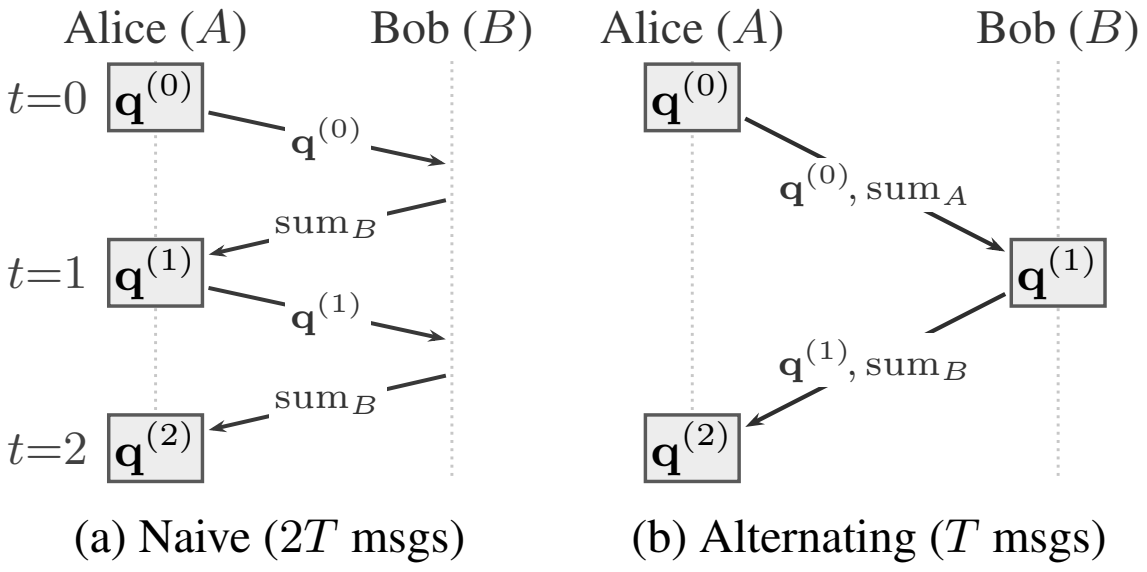

\begin{restatable}{lemma}{lemCommBottleneck}
\label{lem:comm_bottleneck}
% 对任意含查询词元 n∈A 的输入划分 A ⊔ B = [n]，只要每个初始嵌入 α_i^(0) 仅依赖其持有者的输入，任意有限精度 FLT_p(T,H,d) 模型均可由一个 Alice 先发、共 T 轮、每轮传输 O(Hdp) 位（总计 O(THdp) 位）的双方通信协议精确模拟。
For any token partition $A \sqcup B = [n]$ with query token $n \in A$ in which each initial embedding $\valpha_i^{(0)}$ depends only on its owner's input, every model in $\FLT_p(T, H, d)$ is simulated identically by an Alice-first $T$-round two-party communication protocol transmitting $O(Hdp)$ bits per round ($O(THdp)$ bits in total).
\end{restatable}
\begin{proof}
% 证明见附录中的交替持有协议。
See \cref{app:proof_comm_bottleneck}.
\end{proof}

% 查询状态由双方交替持有。
\paragraph{Alternating ownership.}
% 如图 4 所示，朴素模拟将查询始终留在 Alice 一侧，每轮往返消耗两条消息，在轮数上损失两倍；我们改为每轮在 Alice 与 Bob 之间交替移交查询状态的所有权。
As shown in \cref{fig:alternating_ownership}, a naive simulation keeps $\vq^{(t)}$ at Alice and spends $2T$ messages, losing a factor of two in round complexity. Instead, we pass ownership of the query state between Alice and Bob after each loop.
% 第一轮通信中 Alice 持有初始查询 q⁽⁰⁾，将其与本方 O(Hdp) 位的局部 softmax 摘要（sum_A）合为一条消息发给 Bob，由 Bob 合并己方摘要、执行除法并在本地更新得到 q⁽¹⁾。
In round~$1$, Alice owns $\vq^{(0)} = \valpha_n^{(0)}$ and sends $\vq^{(0)}$ together with her $O(Hdp)$-bit partial softmax summary ($\mathrm{sum}_A$) to Bob, who adds his own summary, divides, and computes $\vq^{(1)}$ locally.
% 第二轮通信中 Bob 将 q⁽¹⁾ 与本方摘要（sum_B）发回 Alice，之后交替进行，T 轮循环恰用 T 条由 Alice 先发的消息。
In round~$2$, Bob sends $\vq^{(1)}$ and $\mathrm{sum}_B$ back to Alice, and so on. Thus $T$ loops use exactly $T$ alternating messages (Alice speaking first, $O(THdp)$ bits total).

% 引理 1 同时约束了跨上下文的交互轮数（至多 T 轮）与总通信带宽（至多 O(THdp) 位）。下面用两项经典任务分别见证这两种正交的瓶颈。
\Cref{lem:comm_bottleneck} constrains both sequential cross-partition rounds (at most $T$) and total cross-partition bandwidth (at most $O(THdp)$ bits). We witness these two orthogonal bottlenecks in turn.

% 轮次复杂度瓶颈：分层指针追踪。
\paragraph{Round-complexity bottleneck ($\PC_{k,m}$).}
% 将引理 1 与 Nisan 和 Wigderson 的 k−1 轮 Alice 先发下界结合，无损得到 FLT 的线性轮数下界。
Combining \cref{lem:comm_bottleneck} with the $(k{-}1)$-round Alice-first lower bound of \citet{nisan1993rounds} forces at least $k$ loops with no factor-$2$ loss.

\begin{restatable}{theorem}{thmPcLower}
\label{thm:pc_lower}
% 当 THdp=o(m/k²−k log m) 时，能计算 PC(k,m) 的 FLT 必须至少循环 k 轮。
For $T H d p = o(m/k^2 - k \log m)$, if $\PC_{k,m} \in \FLT_p(T, H, d)$, then $T \ge k$.
\end{restatable}
\begin{proof}
% 证明见附录中的指针追踪下界。
See \cref{app:proof_pc_lower}.
\end{proof}

% 同一组常数宽度参数在 FLT 上达到 k 轮紧致界，在 LT 上则通过并行上下文更新避开单查询通信瓶颈，以指数级更少的循环轮数完成同一任务。
A single constant-width parameter set achieves this $k$-loop bound under $\FLT_p$, yet under $\LT_p$ uses parallel context updates to avoid the single-query bottleneck and solve the same task in exponentially fewer loops.

% Three-hop pointer chasing. Each KV column is keyed by one vertex on the path.
\begin{figure}[t]
  \centering
  \tikzset{
    pointer diagram/.style={state diagram, x=1cm, y=1cm, execute at begin picture={\semanticcolorsfalse}},
    pointer cell/.style={state cell, minimum width=0.53cm},
    query cell/.style={pointer cell, draw=black!65, fill=black!7, line width=0.65pt},
    value cell/.style={pointer cell, draw=black!32, fill=white, text=black!75},
    read cell/.style={pointer cell, draw=black!65, fill=black!7, line width=0.65pt},
    query step/.style={draw=black!55, -{Stealth[length=3pt, width=2pt]}, line width=0.6pt},
    value flow/.style={draw=black!42, -{Stealth[length=2.8pt, width=2pt]}, line width=0.55pt},
    query read/.style={draw=black!85, densely dashed, -{Stealth[length=3.3pt, width=2.3pt]},
                       line width=0.75pt, preaction={draw=white, line width=1.9pt}},
    label text/.style={text=black!75, inner sep=0.6pt}
  }
  \newcommand{\pointerHeaders}{%
    \node[label text] at (0,0.43) {$Q$};
    \foreach \key in {0,1,2,3}
      \node[label text] at ({0.84+0.62*\key},0.43) {$u_{\key}$};}
  % Row arguments: time, query vertex, selected key (-1 at the end), key/value pairs.
  \newcommand{\pointerRow}[4]{%
    \node[query cell] (q#1) at (0,{-0.92*#1}) {$u_{#2}$};
    \foreach \key/\val in {#4} {
      \ifnum\key=#3\relax \def\cellstyle{read cell}\else \def\cellstyle{value cell}\fi
      \node[\cellstyle] (v#1-\key) at ({0.84+0.62*\key},{-0.92*#1}) {$u_{\val}$};
    }}
  % Solid gray arrows carry cached values or perform successor lookups; dashed dark arrows feed the query.
  \newcommand{\pointerStep}[4]{%
    \foreach \source/\target in {#4}
      \draw[value flow] (v#1-\source.south) -- (v#2-\target.north);
    \draw[query step] (q#1.south) -- (q#2.north);
    \draw[query read] (v#1-#3.south west) -- (q#2.north east);}

  \begin{subfigure}[t]{0.54\linewidth}
    \centering
    \begin{tikzpicture}[pointer diagram]
      \pointerHeaders
      \foreach \t/\selected in {0/0,1/1,2/2,3/-1} {
        \node[label text, anchor=east] at (-0.35,{-0.92*\t}) {$t{=}\t$};
        \pointerRow{\t}{\t}{\selected}{0/1,1/2,2/3,3/3}
      }
      \pointerStep{0}{1}{0}{0/0,1/1,2/2,3/3}
      \pointerStep{1}{2}{1}{0/0,1/1,2/2,3/3}
      \pointerStep{2}{3}{2}{0/0,1/1,2/2,3/3}
    \end{tikzpicture}
    \caption{$\FLT_p$}\label{fig:pointer_frozen}
  \end{subfigure}\hfill
  \begin{subfigure}[t]{0.44\linewidth}
    \centering
    \begin{tikzpicture}[pointer diagram]
      \pointerHeaders
      \pointerRow{0}{0}{0}{0/1,1/2,2/3,3/3}
      \pointerRow{1}{1}{1}{0/2,1/3,2/3,3/3}
      \pointerRow{2}{3}{-1}{0/3,1/3,2/3,3/3}
      \pointerStep{0}{1}{0}{1/0,2/1,3/2,3/3}
      \pointerStep{1}{2}{1}{2/0,3/1,3/2,3/3}
      % Align the LT caption with the fourth row of the FLT diagram.
      \path (0,-2.76) node[pointer cell] {};
    \end{tikzpicture}
    \caption{$\LT_p$}\label{fig:pointer_updated}
  \end{subfigure}
  % 图示分层指针追踪对比（Theorem 5，k=3）：FLT 保持一跳冻结边需 3 轮，LT 并行边倍增仅需 2 轮。
  \caption{\textbf{Layered pointer chasing (\cref{thm:pc_upper}, $k{=}3$).}
  Frozen $1$-hop edges in $\FLT_p$ ($3$ loops) vs.\ parallel edge doubling in $\LT_p$ ($2$ loops).}
  \label{fig:pointer_doubling}
\end{figure}
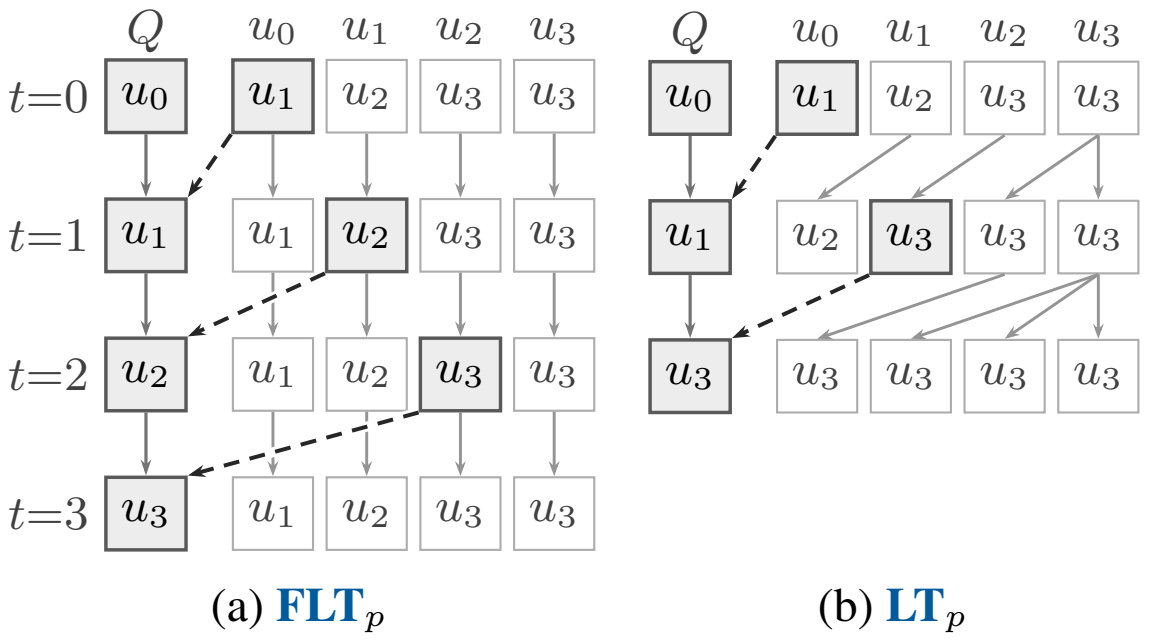

\begin{restatable}{theorem}{thmPcUpper}
\label{thm:pc_upper}
% 对所有 k,m≥1，一组不依赖 k、m 的常数宽度单头参数在 O(log(km)) 位精度下能分别以 k 轮 FLT 和 ⌈log₂(k+1)⌉ 轮 LT 计算 PC(k,m)。
At precision $p = O(\log(km))$, there exists a single constant-width, single-head parameter set independent of $k$ and $m$ that computes $\PC_{k,m}$ in both $\FLT_p(k, 1)$ and $\LT_p(\ceil{\log_2(k{+}1)}, 1)$ for all $k, m \ge 1$.
\end{restatable}
\begin{proof}
% 证明见附录中的统一指针追踪构造。
See \cref{app:proof_pc_upper}.
\end{proof}

% 指针倍增与有限精度控制。
\paragraph{Pointer doubling and finite precision.}
% 我们的常数宽度构造为每个顶点 (r,u) 分配唯一标量编号以实现精确键查找。图 5（k=3）展示活跃路径 u₀→⋯→u₃，其中标有 u_r 的每列以顶点 (r,u_r) 为键，初始值为后继 u_{r+1}=f_{r+1}(u_r)，且汇点 u_3 指向自身。灰色箭头跟踪各轮之间的缓存值；当 Q=u_r 时，查询读取列 u_r（虚线箭头）以获得下一顶点。
Our constant-width construction assigns each vertex $(r,u)$ a unique scalar ID for exact key lookup. \Cref{fig:pointer_doubling} ($k{=}3$) shows the active path $u_0 \to \dots \to u_3$: each column labeled $u_r$ has vertex $(r,u_r)$ as its key, with initial value $u_{r+1}=f_{r+1}(u_r)$ and sink $u_3$ pointing to itself. Gray arrows trace the cached values between loops. When $Q=u_r$, the query reads column $u_r$ (dashed arrow) to obtain its next vertex.
% 在 FLT 中，冻结边始终是一跳链接，查询每轮沿图前进一跳并在终点层停机，共需 k 轮。
Under $\FLT_p$, frozen edges stay $1$-hop links, so the query advances one hop per loop ($0 \to 1 \to \dots \to k$, halting at the sink) and requires $k$ loops.
% 在 LT 中，并行指针倍增让每条边在第 t 轮同步查找后继并合并为 2^t 跳捷径，使查询在 T 轮后抵达第 2^T−1 层，精确需要 ⌈log₂(k+1)⌉ 轮。
Under $\LT_p$, parallel pointer doubling~\citep{sanford2024transformers,saunshi2025reasoning} lets every edge token look up its successor in parallel and merge into a $2^t$-hop shortcut at loop~$t$ (leaving sinks fixed), advancing the query to layer $1 + 2 + \dots + 2^{T-1} = 2^T - 1$ after $T$ loops so $T = \ceil{\log_2(k{+}1)}$ is exact.
% 尽管 LT 将量化后的中间状态反馈回后续循环，整数源键直接原样保留而无舍入误差，目标误差在 O(log k) 轮内至多线性增长，因此 O(log(km)) 位精度足以保证正确读出。
Although $\LT_p$ feeds rounded states forward, integer source keys pass untouched without attention rounding and target error grows linearly over $O(\log k)$ loops, so $p = O(\log(km))$ bits suffice.

% 上下界合起来给出无因果掩码的 FLT 严格循环层级，以及从 k=3 起的 LT 与 FLT 分离，此时分别需要两轮和三轮。
Combining \cref{thm:pc_lower,thm:pc_upper} yields both a strict bidirectional loop hierarchy for $\FLT_p$ (without causal masking) and an exponential separation from $\LT_p$ starting at $k{=}3$ ($2$ vs.\ $3$ loops).

\begin{restatable}{corollary}{corQltHierarchy}
\label{cor:qlt_hierarchy}
% 当 p=O(log n) 时，对每个 T≥1，T 轮 FLT 模型类都严格包含于 T+1 轮模型类。
At precision $p = O(\log n)$, $\FLT_p(T) \subsetneq \FLT_p(T{+}1)$ for every $T \ge 1$.
\end{restatable}
\begin{proof}
% 证明见附录中的循环层级推论。
See \cref{app:proof_qlt_hierarchy}.
\end{proof}

\begin{corollary}
\label{cor:pc_sep}
% 当精度为 O(log(km))、k≥3 且 m 足够大时，指针追踪可由 ⌈log₂(k+1)⌉ 轮单头 LT 完成，但不属于 k−1 轮 FLT 模型类。
At precision $p = O(\log(km))$, for every $k \ge 3$ and sufficiently large $m$, $\PC_{k,m} \in \LT_p(\ceil{\log_2(k{+}1)}, 1) \setminus \FLT_p(k{-}1)$.
\end{corollary}
\begin{proof}
% 因为对所有 k≥3 都有 ⌈log₂(k+1)⌉<k，所以该结论直接来自指针追踪上下界。
Immediate from \cref{thm:pc_lower,thm:pc_upper}, since $\ceil{\log_2(k{+}1)} < k$ for all $k \ge 3$.
\end{proof}

% 总带宽瓶颈：集合不相交。
\paragraph{Bandwidth bottleneck ($\DISJ_m$).}
% 即使不限制交互轮数，引理 1 仍将总跨割通信量限制在 O(THdp) 比特；结合集合不相交的 Ω(m) 通信下界，由此迫使 FLT 需要线性轮数。
Even without round restrictions, \cref{lem:comm_bottleneck} caps total cross-partition communication at $O(THdp)$ bits. With the $\Omega(m)$-bit lower bound for $\DISJ_m$~\citep{kalyanasundaram1992probabilistic,razborov1992distributional}, this forces linearly many loops in $\FLT_p$.

\begin{restatable}{theorem}{thmDisj}
\label{thm:disj}
% 若有限精度 FLT(T,H,d) 能计算 DISJ，则 T=Ω(m/(Hdp))。
If $\DISJ_m \in \FLT_p(T, H, d)$, then $T = \Omega(m/(Hdp))$.
% 在 O(log m) 位精度下，单头 LT 可以用两轮计算 DISJ。
In contrast, $\DISJ_m \in \LT_p(2, 1)$ at precision $p = O(\log m)$.
\end{restatable}
\begin{proof}
% 证明见附录中的集合不相交构造与下界。
See \cref{app:proof_disj}.
\end{proof}

% 对两轮单头 LT 的上界构造，第一轮并行配对 Alice 的 xᵤ 与 Bob 的 yᵤ 并将重叠指示量 xᵤ∧yᵤ=ReLU(xᵤ+yᵤ−1) 写入刷新后的上下文状态，第二轮均匀取均值即可检测是否存在交集。
For $\LT_p(2, 1)$, loop~1 pairs each Alice token $x_u$ with Bob's matching token $y_u$ in parallel to write $x_u \wedge y_u = \ReLU(x_u + y_u - 1)$ into refreshed context states, and loop~2 averages these indicators uniformly to detect any overlap.

% 混合 LT 转 FLT 调度策略。
\subsection{Hybrid \LT-then-\FLT{} Schedule}
\label{sec:outlook}

% 由于引理 1 针对的是未经上下文交互的输入缓存，在若干轮跨词元交互之后再冻结键和值便能前移通信割。下面分析混合调度：先运行 T₁ 轮 LT（O(T₁n²) 注意力计算），将上下文交互后的状态 α⁽ᵀ¹⁾ 冻结一次，再从 q⁽ᵀ¹⁾=αₙ⁽ᵀ¹⁾ 起运行 T₂ 轮 FLT（每步 O(n)、总计 O(T₂n) 注意力计算，且不再重算上下文 KV）。
Because \cref{lem:comm_bottleneck} governs uncontextualized input caches, freezing keys and values \emph{after} a few cross-token mixing loops shifts the communication cut. We analyze a hybrid schedule that runs $T_1 \ge 0$ initial $\LT$ loops ($O(T_1 n^2)$ attention operations), freezes the contextualized states $\valpha^{(T_1)}$ once, and then runs $T_2 \ge 0$ $\FLT$ loops $\vq^{(T_1+s)} = \LayerOp(\vq^{(T_1+s-1)};\, \valpha^{(T_1)})$ from $\vq^{(T_1)} = \valpha_n^{(T_1)}$ at $O(T_2 n)$ attention operations without further KV recomputation.

\begin{restatable}{corollary}{corHybridSchedule}
\label{cor:hybrid_schedule}
% 在 O(log(km)) 位精度下，对所有 k,m≥1 及 0≤T₁≤⌈log₂(k+1)⌉、T₂≥0，指针追踪上界中同一组常数宽度单头参数在先运行 T₁ 轮 LT、冻结上下文键和值后再运行 T₂ 轮 FLT 的混合调度下，只要 (T₂+1)2^(T₁)−1≥k（等价于 T₂≥⌊k/2^(T₁)⌋）即可计算 PC(k,m)，总注意力开销为 O(T₁n²+T₂n)。
At precision $p = O(\log(km))$, for all $k, m \ge 1$, $0 \le T_1 \le \ceil{\log_2(k{+}1)}$, and $T_2 \ge 0$, the unified constant-width, single-head parameter set of \cref{thm:pc_upper} computes $\PC_{k,m}$ under $T_1$ initial $\LT_p$ loops followed by $T_2$ frozen-KV $\FLT_p$ loops whenever $(T_2{+}1)2^{T_1} - 1 \ge k$, equivalently $T_2 \ge \floor{k / 2^{T_1}}$, at $O(T_1 n^2 + T_2 n)$ total attention cost.
\end{restatable}
\begin{proof}
% 证明见附录中的混合调度推论。
See \cref{app:proof_hybrid}.
\end{proof}

% 每增加一轮前置 LT，都在冻结 KV 缓存前并行把缓存上下文中的边跨度翻倍（1→⋯→2^(T₁)），从而将后续每轮 O(n) 的顺序 FLT 轮数减半，在纯 FLT（T₁=0）与纯 LT（T₂=0）间插值。在 PC(k,m) 上有 n=(k+1)m+1>k，单次全上下文 LT 刷新即计算 n²>kn 对查询-键；因此 LT 相对纯 FLT 的优势在于循环轮数与固定轮数表达力而非总注意力计算量，混合调度则相对纯 LT 减少了 O(n²) 轮次。
Each initial $\LT_p$ loop doubles cached edge spans ($1 \to \dots \to 2^{T_1}$) in parallel before freezing, halving the remaining $O(n)$-cost $\FLT_p$ loops and interpolating between pure $\FLT_p$ ($T_1{=}0$) and pure $\LT_p$ ($T_2{=}0$). Since $n = (k{+}1)m + 1 > k$ on $\PC_{k,m}$, even one $\LT_p$ loop evaluates $n^2 > kn$ query--key pairs. Thus $\LT_p$'s gain over pure $\FLT_p$ lies in loop count and fixed-loop expressivity rather than total attention work, while the hybrid schedule cuts $O(n^2)$ loops versus pure $\LT_p$.
% 同样地，在集合不相交问题上，只需一轮前置 LT（T₁=1）完成跨半区并行配对，后续一轮冻结 KV 循环（T₂=1）即可在 O(n) 注意力开销下读出结果。
Likewise, on $\DISJ_m$ (\cref{thm:disj}), a single initial $\LT_p$ loop ($T_1{=}1$) completes cross-half pairing in parallel, after which one frozen-KV $\FLT_p$ loop ($T_2{=}1$) reads out the answer at $O(n)$ attention cost.
% 结合权重共享模拟结论，这为循环模型指明了两项架构启示：冻结 KV 缓存前先用少量 LT 轮次完成上下文交互而非直接冻结输入层缓存，并预留额外的状态块与循环时钟用于权重共享。
Together with \cref{thm:collapse}, this points to two architectural takeaways for looped language models: contextualizing the KV cache with initial $\LT$ loops rather than freezing raw input caches, and reserving spare state blocks with a loop clock for weight sharing.

% 实验。
\section{Experiments}
\label{sec:experiments}

% 本节通过受控实验与解析构造的精确验证检验理论预测。
We validate our theory via controlled experiments (\cref{sec:exp_setup,sec:exp_results}) and exact verification of our analytical constructions (\cref{sec:exp_analytical}).

% 实验设置。
\subsection{Experimental Setup}
\label{sec:exp_setup}

\begin{figure}[t]
  \centering
  \includegraphics[width=\columnwidth]{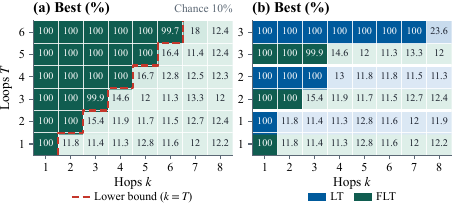}
  % 图中展示 PC_{k,10} 的最优准确率：（a）FLT(T,1,48) 与 k=T 红色虚线边界；（b）T∈{1,2,3} 下 LT(T,1,48) 与 FLT(T,1,48) 的对比。
  \caption{\textbf{Best accuracy on $\PC_{k,10}$.}
  \textbf{(a)}~$\FLT(T, 1, 48)$ with the $k{=}T$ boundary (dashed red).
  \textbf{(b)}~$\LT(T, 1, 48)$ vs.\ $\FLT(T, 1, 48)$ for $T \in \{1, 2, 3\}$.}
  \label{fig:empirical_pc_k}
\end{figure}

% 我们在三项任务上评估训练后的模型（表 1 与图 6），完整超参数、数据划分与训练课程见附录。
We evaluate trained models on three tasks (\cref{tab:global_length_sweep,fig:empirical_pc_k}), deferring full hyperparameters, data splits, and training schedules to \cref{app:exp_details}.

\begin{table}[t]
  \centering
  \footnotesize
  \setlength{\tabcolsep}{0.6pt}
  \renewcommand{\arraystretch}{1.15}
  \newcommand{\accwithsd}[2]{\mbox{\makebox[1.75em][r]{#1}\kern.12em{\scriptsize\color{aclSlate}\ensuremath{\scriptstyle\pm}\kern.08em\makebox[1.55em][l]{#2}}}}
  \begin{tabular*}{\columnwidth}{@{}l@{\hspace{.65em}}c@{\extracolsep{\fill}\hspace{2\tabcolsep}}cccc@{}}
    \toprule
    \multicolumn{2}{@{}l}{\textbf{$\PARITY_n$}} & \multicolumn{4}{c@{}}{\textbf{Loop count $T$}} \\
    \cmidrule(l){3-6}
    Model & $n$ & $1$ & $2$ & $3$ & $4$ \\
    \midrule
    $\LT$ & 12 & \accwithsd{50.9}{4.1} & \accwithsd{89.2}{18.6} & \accwithsd{\underline{92.7}}{15.8} & \accwithsd{\textbf{92.9}}{15.3} \\
     & 16 & \accwithsd{50.2}{2.5} & \accwithsd{78.9}{22.3} & \accwithsd{\textbf{91.1}}{18.3} & \accwithsd{\underline{88.6}}{20.5} \\
     & 20 & \accwithsd{50.7}{1.3} & \accwithsd{59.0}{16.2} & \accwithsd{\underline{71.1}}{22.8} & \accwithsd{\textbf{79.3}}{23.3} \\
    \arrayrulecolor{black!20}\midrule\arrayrulecolor{black}
    $\FLT$ & 12 & \accwithsd{50.0}{2.5} & \accwithsd{65.7}{20.5} & \accwithsd{61.6}{18.5} & \accwithsd{54.7}{12.5} \\
     & 16 & \accwithsd{50.4}{0.9} & \accwithsd{51.3}{4.8} & \accwithsd{51.3}{3.4} & \accwithsd{51.1}{3.1} \\
     & 20 & \accwithsd{50.3}{0.5} & \accwithsd{51.4}{5.9} & \accwithsd{50.9}{4.8} & \accwithsd{50.2}{0.1} \\
    \midrule
    \multicolumn{2}{@{}l}{\textbf{$\ORDERED$}} & \multicolumn{4}{c@{}}{\textbf{Test length $n$}} \\
    \cmidrule(l){3-6}
    \multicolumn{2}{@{}l}{Model} & $16$ & $20$ & $32$ & $64$ \\
    \midrule
    \multicolumn{2}{@{}l}{$\TF(1,1,16)$} & \accwithsd{73.0}{3.4} & \accwithsd{65.3}{5.1} & \accwithsd{53.7}{7.4} & \accwithsd{50.2}{2.2} \\
    \multicolumn{2}{@{}l}{$\TF(1,2,16)$} & \accwithsd{93.9}{11.3} & \accwithsd{82.0}{14.9} & \accwithsd{56.3}{8.1} & \accwithsd{\textbf{51.6}}{6.8} \\
    \multicolumn{2}{@{}l}{$\LT(2,1,16)$} & \accwithsd{\textbf{99.2}}{3.8} & \accwithsd{\underline{87.9}}{11.7} & \accwithsd{56.7}{13.4} & \accwithsd{49.2}{6.8} \\
    \arrayrulecolor{black!20}\midrule\arrayrulecolor{black}
    \multicolumn{2}{@{}l}{$\FLT(1,1,24)$} & \accwithsd{74.3}{3.8} & \accwithsd{63.9}{6.8} & \accwithsd{51.7}{5.6} & \accwithsd{50.3}{3.6} \\
    \multicolumn{2}{@{}l}{$\TF(1,2,24)$} & \accwithsd{93.6}{10.9} & \accwithsd{84.0}{14.1} & \accwithsd{\underline{59.5}}{10.3} & \accwithsd{51.1}{5.7} \\
    \multicolumn{2}{@{}l}{$\FLT(2,1,24)$} & \accwithsd{\underline{95.4}}{9.2} & \accwithsd{\textbf{89.0}}{12.1} & \accwithsd{\textbf{62.9}}{12.9} & \accwithsd{\underline{51.3}}{4.8} \\
    \bottomrule
  \end{tabular*}
  % 表中给出 64 个配对随机种子上的测试准确率（%，均值 ± 标准差）；在每个任务和长度内，粗体标出最高均值，下划线标出次高均值。
  \caption{\textbf{Test accuracy} (\%, mean $\pm$ std.\ dev.\ across $64$ seeds).
  Within each task and length, \textbf{bold} marks the highest mean and \underline{underlining} the second highest.}
  \label{tab:global_length_sweep}
\end{table}

% 奇偶性长度与轮数扫描。
\paragraph{Parity ($\PARITY_n$).}
% 我们在每个长度 n∈{12,16,20} 与循环轮数 T∈{1,2,3,4} 上，使用长度相关的加性位置特征分别训练 LT(T,1,32) 与 FLT(T,1,32)。
We train $\LT(T,1,32)$ and $\FLT(T,1,32)$ separately at each length $n\in\{12,16,20\}$ and loop count $T\in\{1,2,3,4\}$ with length-dependent additive positional features.

% 有序性长度外推。
\paragraph{Ordered ($\ORDERED$).}
% 我们在随机长度 n∈[6,16] 上使用二次、长度无关的加性特征训练，并用同一组训练权重在 n∈{16,20,32,64} 上评测，将两轮 LT 和 FLT 与同宽 TF 基线对照（表 1）。
We train on random lengths $n\in[6,16]$ with length-independent additive features and test the same weights at $n\in\{16,20,32,64\}$, comparing two-loop $\LT$ and $\FLT$ with width-matched $\TF$ baselines (\cref{tab:global_length_sweep}).

% 分层指针追踪实验。
\paragraph{Layered Pointer Chasing ($\PC_{k,10}$).}
% 在每层 10 个顶点、1 至 8 跳的任务上，我们在 32 个配对随机种子上采用同一渐进课程训练并测试 1 至 6 轮 FLT 与 1 至 3 轮 LT（随机水平 10%）。
We train and test $\FLT(T, 1, 48)$ ($T{=}1\dots 6$) and $\LT(T, 1, 48)$ ($T{=}1\dots 3$) on $\PC_{k,10}$ ($k{=}1\dots 8$, chance $10\%$) over $32$ paired seeds under one curriculum.

% 实验结果。
\subsection{Results}
\label{sec:exp_results}

% 奇偶性与有序性结果。
\paragraph{$\PARITY_n$ and $\ORDERED$.}
% 在表 1 的有序性任务上，单头两轮 LT 与 FLT 超过一轮基线并在 n=16 与 20 处追平或高于双头 TF 基线均值（验证命题 1 与命题 3），随后所有模型在更长外推长度（n=32,64）因二次位置特征超出训练范围同步退化。
In \cref{tab:global_length_sweep}, single-head $\LT(2,1)$ and $\FLT(2,1)$ outperform one-loop baselines on $\ORDERED$ and match or exceed two-head $\TF$ means at $n{=}16$ and $20$ (\cref{prop:time_for_heads,prop:qlt_positive}), before all models degrade toward chance at $n{=}32, 64$ as quadratic positional features extrapolate beyond training.
% 在奇偶校验上，一轮模型停留在随机水平，两轮在 n=12 处将两类模型均提升离开随机水平（定理 3 与命题 3），但方差较大且 LT 已领先；在 n=16 与 20 处，增加循环轮数进一步提升 LT，而 FLT 在所有轮数下均停留在随机水平附近，说明即便解析解存在，在较大长度下并行更新仍远比单一查询检索冻结键更易优化。
On $\PARITY_n$, one-loop models stay near chance while two loops improve both families at $n{=}12$ (\cref{thm:parity_log_pe,prop:qlt_positive}), though with high variance and $\LT$ ahead. At $n{=}16$ and $20$, extra loops further improve $\LT$ while $\FLT$ stays near chance across all~$T$, showing that parallel updates optimize far more easily at larger~$n$ than one query over frozen keys, even when an analytical solution exists.

\begin{figure}[t]
  \centering
  \includegraphics[width=\columnwidth]{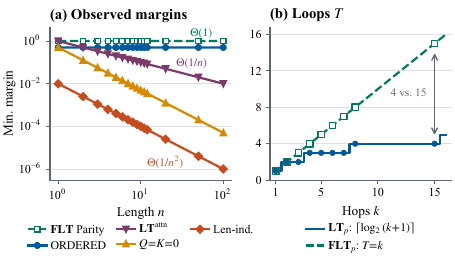}
  % 图中展示解析判别间隔与循环轮数标度：（a）PARITY 与 ORDERED 的实测最小间隔（n≤100）；（b）PC_{k,m} 所需循环轮数。
  \caption{\textbf{Analytical margins and loop scaling.}
  \textbf{(a)}~Observed minimum margins on $\PARITY$ and $\ORDERED$ ($n \le 100$).
  \textbf{(b)}~Required loops on $\PC_{k,m}$.}
  \label{fig:analytical_margins}
\end{figure}

% 分层指针追踪结果。
\paragraph{Layered Pointer Chasing ($\PC_{k,10}$).}
% 图 6 展示 32 个配对随机种子的最优准确率，均值列于附录的完整结果小节。图 6(a) 中 FLT 在 k=T 处呈现无两倍松弛的阈值跃迁：每个循环预算都能求解 k≤T，而一旦 k>T 便降至随机水平附近，吻合引理 1 与定理 4 的轮次阈值。
\Cref{fig:empirical_pc_k} shows best accuracy across $32$ paired seeds, with means in \cref{app:exp_tables}. In \cref{fig:empirical_pc_k}(a), $\FLT$ shows a sharp transition at $k{=}T$ with no factor-$2$ slack: each loop budget solves $k \le T$ before dropping to near chance once $k > T$, matching the round threshold of \cref{lem:comm_bottleneck,thm:pc_lower}.
% 在相同课程下，图 6(b) 揭示了 LT 的指数级分离（定理 5 与推论 3）：两类模型在 T=1 均仅解 1 跳，此后 LT 覆盖完整的 k≤2^T−1 范围（T=3 延伸至 k=7）并在 k=2^T 处骤降，而三轮 FLT 在 k=3 之后即失效。
Under the same curriculum, \cref{fig:empirical_pc_k}(b) shows $\LT$'s exponential separation (\cref{thm:pc_upper,cor:pc_sep}): both families solve only one hop at $T{=}1$, after which $\LT$ solves the full $k \le 2^T{-}1$ range up to $k{=}7$ at $T{=}3$ and drops at $k{=}2^T$, while three-loop $\FLT$ fails beyond $k{=}3$.
% 由于定理 4 的渐近区间 THdp = o(m/k² - k log m) 需要过大的顶点规模 m，定理 4 从理论上排除了将整图打包进查询状态的捷径，而 m=10 上的受控实验则确认了串行检索与指针倍增的分离。
Since \cref{thm:pc_lower}'s regime $THdp = o(m/k^2 - k\log m)$ requires impractically large~$m$, \cref{thm:pc_lower} rules out packing the graph into the query state theoretically, while our $m{=}10$ sweeps confirm sequential lookup versus pointer doubling.

% 解析构造的数值验证。
\subsection{Analytical Verification}
\label{sec:exp_analytical}

% 为了脱离梯度训练直接检验显式构造，我们在无训练条件下运行了全部解析权重。
To test our explicit constructions independently of gradient training, we execute every weight construction directly in code.

% 架构模拟。
\paragraph{Simulations.}
% 深度模拟（定理 1）与多头折叠（定理 2）模型均在机器精度内逐点复现随机目标非共享模型。
Our depth-simulation (\cref{thm:collapse}) and head-folding (\cref{thm:head_folding}) models match random unshared targets to machine precision.

% 二元语言。
\paragraph{Binary languages.}
% 在 n≤100 上，全部奇偶校验与有序性构造（命题 1–3 与定理 3）均达 100% 准确率，并吻合图 7(a) 的间隔曲线：ORDERED 与 FLT PARITY 为 Θ(1)，无中间 MLP 的 LT 为 Θ(1/n)，均匀注意力与 O(log i) 位置编码 PARITY 为 Θ(1/n²)。
Up to $n \le 100$, all $\PARITY$ and $\ORDERED$ constructions (\cref{prop:time_for_heads,thm:parity_log_pe,prop:parity_ablations,prop:qlt_positive}) reach $100\%$ accuracy and match \cref{fig:analytical_margins}(a)'s margin curves: $\Theta(1)$ for $\ORDERED$ and $\FLT$ $\PARITY$, $\Theta(1/n)$ for attention-only $\LT$, and $\Theta(1/n^2)$ for uniform-attention and $O(\log i)$-PE $\PARITY$.

% 有限精度任务。
\paragraph{Finite-precision tasks.}
% 在定点执行下，共享的 PC_{k,m} 权重（定理 5）沿 LT_p（k=15 需 4 轮）与 FLT_p（15 轮）曲线均达 100% 准确率（图 7(b)），混合调度（推论 4）与 DISJ_m 模型（定理 6）亦然。
Under fixed-point execution, our shared $\PC_{k,m}$ weights (\cref{thm:pc_upper}) reach $100\%$ accuracy along both $\LT_p$ ($4$ loops at $k{=}15$) and $\FLT_p$ ($15$ loops) curves (\cref{fig:analytical_margins}(b)), as do hybrid (\cref{cor:hybrid_schedule}) and $\DISJ_m$ (\cref{thm:disj}) models.

% 结论。
\section{Conclusion}
\label{sec:conclusion}

% 本文研究了循环何时拓展 Transformer 的表达能力，以及冻结 KV 缓存何时成为瓶颈。
In this paper, we study when looping expands Transformer expressivity and when a frozen KV cache becomes a bottleneck.
% 我们证明标准循环（LT）仅需温和宽度开销即可模拟非共享深度与多头并行。
We show that standard looping ($\LT$) simulates unshared depth and multi-head parallelism with modest width overhead.
% 相比之下，冻结未经上下文交互的输入缓存（FLT）会在有限精度下引入轮次与带宽瓶颈。
In contrast, freezing an uncontextualized input cache ($\FLT$) imposes finite-precision round and bandwidth bottlenecks.
% 在冻结前先执行初始 LT 循环即可缓解这两类瓶颈，受控实验也印证了上述分离。
Running initial $\LT$ loops before freezing mitigates both limits, and our controlled experiments confirm these separations.

% 局限性。
\section*{Limitations}

% 精确实数算术与数值精度。
\paragraph{Exact arithmetic and precision.}
% 第 3 节与命题 3 采用精确实数运算，并省略层归一化。
\Cref{sec:act1} and \cref{prop:qlt_positive} operate in exact real arithmetic without LayerNorm.
% 判别间隔衰减为 Θ(1/n²) 的构造在硬件上需要 Ω(log n) 位精度；通信瓶颈、指针追踪、集合不相交与混合调度的结果则直接在 O(log(km)) 位有限精度下建立。
Constructions with decaying $\Theta(1/n^2)$ margins (\eg \cref{thm:parity_log_pe,prop:parity_ablations}) require $\Omega(\log n)$-bit numerical precision in hardware, whereas \cref{lem:comm_bottleneck,thm:pc_lower,thm:pc_upper,thm:disj,cor:hybrid_schedule} establish matching lower and upper bounds directly at $O(\log(km))$-bit finite precision.

% 双向注意力。
\paragraph{Bidirectional attention.}
% 构造和通信层级均假设双向注意力，适用于前缀编码或双向潜在计算块。
Our constructions and communication hierarchy assume bidirectional attention, modeling prefix encoding or bidirectional latent blocks rather than strictly causal decoding.
% 在长度无关的加性位置编码且无层归一化的条件下，能否同时实现因果掩码、常数间隔和两轮计算，仍是开放问题。
Achieving causal masking, constant margin, and $T{=}2$ simultaneously under length-independent additive PE without LayerNorm remains open.

% 分块 softmax 聚合。
\paragraph{Tiled softmax aggregation.}
% FLT 的通信下界依赖分区量化 softmax 且可以不依赖次序地合并；无限精度编码和非结合的舍入方法超出这一设定。
Our communication lower bounds for $\FLT_p$ assume quantized softmax sums combine order-independently across context partitions (\cref{sec:finite_precision}), excluding infinite-precision encodings or non-associative rounding schemes.

% 优化与渐近规模。
\paragraph{Optimization and asymptotic scale.}
% 定理刻画的是表示表达力而非优化动力学，且定理 4 的渐近区间 THdp = o(m/k² - k log m) 需要过大的顶点规模 m 以致难以直接训练，因此受控扫描在可计算的 m=10 规模上检验实际学到的跳数跃迁。
Our theorems characterize representational expressivity rather than optimization dynamics, and \cref{thm:pc_lower}'s asymptotic regime $THdp = o(m/k^2 - k\log m)$ requires impractically large domains~$m$ for neural training, so our controlled sweeps test the learned hop transitions at tractable size ($m{=}10$).
% 对奇偶校验和较深的 PC(k,10) 进行梯度训练仍存在训练方差，并受益于层归一化、辅助预热与渐进课程；解析构造则通过直接计算验证。
Gradient training on $\PARITY_n$ and deep $\PC_{k,10}$ still exhibits training variance and benefits from LayerNorm, auxiliary warmup, and progressive curricula, while our analytical constructions are verified directly without gradient descent.

% References
\makeatletter
\let\oldthebibliography\thebibliography
\renewcommand{\thebibliography}[1]{\oldthebibliography{#1}\emergencystretch=6em\raggedright}
\makeatother
\bibliography{custom}

\clearpage
\appendix

% Strictly two-column Appendix Table of Contents via titletoc
\startcontents[appendix]
% 附录目录。
\section*{Appendix Contents}
\begingroup
\small
\printcontents[appendix]{}{1}{\setcounter{tocdepth}{2}}
\endgroup
\vspace{1em}

% 相关工作。
\section{Related Work}
\label{app:related}

% 循环 Transformer。
\subsection{Looped Transformers}
% Universal Transformer 在深度维度共享权重。后续工作利用循环模拟可编程计算机、学习迭代算法并进行多跳推理。
The Universal Transformer shares weights across depth~\citep{dehghani2019universal}. Looped Transformers can simulate programmable computers~\citep{giannou2023looped}, learn iterative algorithms~\citep{yang2024looped}, and perform multi-hop reasoning~\citep{saunshi2025reasoning}.
% Saunshi 等人用 L 轮模拟 L 个不同层，通过为每层分配独立头并借助占位词元和有界激活保持较小的嵌入宽度。我们的构造改为拓宽隐状态，在无需占位词元与共享偏置的条件下于全部实数输入上保留目标模型的头数（定理 1）。这一时钟路由也支持将并行头折叠进循环（命题 1 与定理 2）。
To simulate $L$ distinct layers in $L$ loops, \citet{saunshi2025reasoning} keep the embedding width small by using a separate set of heads per layer together with a dummy token and bounded activations. Our construction widens the hidden state to preserve the target model's head count on all real inputs without a dummy token or shared biases (\cref{thm:collapse}). This clock routing also supports folding parallel heads into loops (\cref{prop:time_for_heads,thm:head_folding}).

% 对单层纯注意力模型，Tesfaye 等人证明有向环上的终点选择即使宽度无界也需两个头，Rajaraman 等人借助奇偶性证明了严格的头数层级。在一般逐词元嵌入下，两轮循环让单个共享头通过在不同上下文位置计算各头输出，模拟任意固定数量的并行头（定理 2）。
For one-layer attention-only models, \citet{tesfaye2026two} show that endpoint selection on directed cycles requires two heads even with unbounded width, and \citet{rajaraman2026head} prove a strict hierarchy in head count using parity. Under general per-token embeddings, two loops let a single shared head simulate any fixed number of parallel heads by computing their outputs at different context positions (\cref{thm:head_folding}).

% 循环语言模型在测试时扩展潜在推理。为控制缓存增长，部分设计复用首轮的键和值，另一些则选择性复用历史轮次的键和值，或在滑动窗口内保留各轮专属缓存。
Looped language models scale latent reasoning at test time~\citep{geiping2025scaling,zhu2025ouro}. To limit cache growth, some designs reuse keys and values from the first loop~\citep{bae2025mixture,wu2025parallel,monea2026surprising}. Others selectively reuse past loops' keys and values~\citep{zhu2026mixtureofloopstransformer} or retain loop-specific caches within a sliding window~\citep{vendrell2026memory,chen2026hybrid}.
% Zhang 指出循环状态的大小限制了只读输入上压缩循环的工作内存。借助空间模拟，这在 P⊈DSPACE(polylog n) 假设下于 P 完全任务上将小状态循环与思维链分开。针对冻结 KV 缓存，本文改为限制有限精度循环跨输入划分传递的轮数与总比特数（引理 1）。这即使在 O(log n) 空间任务上也给出了关于循环轮数的无条件分离（定理 4–6），并导出在冻结前先运行初始 LT 循环的混合调度（推论 4）。
\citet{zhang2026chain} shows that the size of the recurrent state limits the working memory of a compressed loop over a read-only input. Via space simulation, this separates small-state loops from chain of thought on $\textup{\textsf{P}}$-complete tasks under $\textup{\textsf{P}} \not\subseteq \textup{\textsf{DSPACE}}(\mathrm{polylog}\,n)$. For a frozen KV cache, we instead bound the cross-partition rounds and total bits transmitted across finite-precision loops (\cref{lem:comm_bottleneck}). This gives unconditional lower bounds on loop count even for $O(\log n)$-space tasks (\cref{thm:pc_lower,thm:pc_upper,thm:disj}), and leads to our hybrid schedule that runs initial $\LT$ loops before freezing (\cref{cor:hybrid_schedule}).

% 四项形式任务的既有研究进展。
\subsection{Prior Work on the Four Tasks}
\label{app:task_prior_work}

% 奇偶性：梳理灵敏度下界、经验学习局限与不同位置编码下的显式构造。
\paragraph{Parity ($\PARITY_n$).}
% Hahn 奠定了软硬自注意力在奇偶性与 Dyck 语言上的理论局限，指出有界权重软注意力随序列长度 n 增长对单比特翻转失去灵敏度；Bhattamishra 等人在实验中亦观察到因果 Transformer 能学习计数器语言却难以学习 PARITY 等周期性正则语言。
\citet{hahn2020theoretical} establishes theoretical limitations of hard and soft self-attention on $\PARITY$ and Dyck languages, showing that bounded-weight soft attention loses sensitivity to single-bit flips as length~$n$ grows. Empirically, \citet{bhattamishra2020ability} likewise observe that causal Transformers learn counter languages yet struggle on periodic regular languages such as $\PARITY$.
% 在精确实数、无层归一化设定下，Kozachinskiy 等人通过灵敏度分析排除了任意固定头数单层模型计算 PARITY 的可能。
In the exact-real, LayerNorm-free setting, \citet{kozachinskiy2026parity} rule out $\PARITY \in \TF(1, H)$ for any fixed head count~$H$ via sensitivity analysis.
% 对单层模型的定量下界方面，Hsu 针对 r 次有理读出证明了 Hr≥n/4，针对 ReLU 读出则给出依赖间隔或参数范数的下界。
For quantitative one-layer lower bounds, \citet{hsu2026lower} proves $Hr \ge n/4$ for degree-$r$ rational readouts, alongside margin- and norm-dependent bounds for $\ReLU$ readouts.

% 在显式构造方面，既有上界按位置编码是否依赖序列长度 n 分为两类。
Explicit constructions split according to whether positional encodings depend on sequence length~$n$.
% 长度相关位置编码下，Chiang 与 Cholak 构造了无层归一化、间隔 Θ(1/n²) 的两层双头模型，以及带 ε=0 层归一化、常数间隔的三层模型。
Under length-dependent PEs, \citet{chiang2022overcoming} construct a LayerNorm-free $\TF(2, 2, 9)$ model with $\Theta(1/n^2)$ decision margin and a three-layer model with $\epsilon{=}0$ LayerNorm and constant margin.
% 长度无关位置编码下，Kozachinskiy 与 Steifer 给出无层归一化、使用无界增长位置编码的双向三层单头构造，而 Kozachinskiy 等人借助 O(i¹⁰) 多项式位置编码在因果与双向设定下均以四层达到常数间隔。
Under length-independent PEs, \citet{kozachinskiy2025completely} give a LayerNorm-free bidirectional $\TF(3, 1)$ construction with unboundedly growing PEs, whereas \citet{kozachinskiy2026parity} achieve constant margin in four layers using $O(i^{10})$ polynomial PEs under both causal and bidirectional attention.

% 有序性：单层双头并行检索与两轮单头串行检索的经典正则语言对照。
\paragraph{Ordered ($\ORDERED_n$).}
% 判断二进制串是否属于无星正则语言 0*1*，天然归约为两项独立的边界检索：定位末个 0 与首个 1。在长度无关的二次位置编码 (i,i²) 下，单层双头模型可并行取回两处位置供读出验证，使 ORDERED 成为用循环替代并行头的清晰试金石（命题 1 与命题 3；参见单层头数分离相关工作）。
Deciding membership in the star-free regular language $0^*1^*$ naturally reduces to two independent boundary lookups: locating the last~$0$ and the first~$1$. Under length-independent quadratic PEs $(i, i^2)$, a two-head one-layer Transformer can retrieve both positions in parallel for readout verification, making $\ORDERED_n$ a clean testbed for trading parallel heads for loops (\cref{prop:time_for_heads,prop:qlt_positive}; \cf one-layer head-count separations in \citealt{tesfaye2026two,rajaraman2026head}).

% 分层指针追踪：经典双方通信轮数下界，以及 Transformer 中的多跳下界与对数深度上界。
\paragraph{Layered Pointer Chasing ($\PC_{k,m}$).}
% 在双方通信复杂度中，Nisan 与 Wigderson 证明了定义域大小为 m 的 k 跳指针追踪代价不对称地取决于谁先发言。起点 u₀ 公开且首条指针持有者先发时，k−1 轮即可追踪完整路径；若另一方先发，任意至多 k−1 轮的有界误差协议都至少需要 Ω(m/k²−k log m) 比特。
In two-party communication complexity, \citet{nisan1993rounds} show that the cost of $k$-hop pointer chasing on domain size~$m$ depends asymmetrically on which player speaks first. When $u_0$ is public and the first pointer's owner speaks first, $k{-}1$ rounds suffice; if the other player speaks first, any bounded-error protocol with at most $k{-}1$ rounds requires $\Omega(m/k^2 - k\log m)$ bits.
% 在 Transformer 理论中，通信归约同样给出了单层注意力的表示下界；对于长度为 n 的相关 k 跳检索任务，Sanford 等人从 k 方指针追踪归约，证明当 Hdp=o(n/k⁶) 时单层因果 Transformer 至少需要 k 个思维链词元。
In Transformer theory, communication reductions likewise yield representational lower bounds for one-layer attention~\citep{sanford2023representational,peng2024limitations}. For a related $k$-hop retrieval task on length-$n$ inputs, \citet{sanford2024transformers} reduce from $k$-party pointer chasing~\citep{assadi2021graph} to show that a one-layer causal Transformer requires at least $k$ chain-of-thought tokens whenever $Hdp = o(n/k^6)$.
% 相反，借助并行指针倍增，多层 Transformer 与权重共享循环 Transformer 均可在对数级深度或循环轮数内解决多跳检索。
Conversely, via parallel pointer doubling, both multi-layer Transformers~\citep{sanford2024transformers} and weight-shared looped Transformers~\citep{saunshi2025reasoning} solve multi-hop retrieval in logarithmic depth or loop count.
% 在另一种指针追踪设定中，Zhang 固定跳数（4 跳，T=16）并变化并发链数与循环槽数以检验工作内存容量。本文的 PC 分析与实验则跟踪单条路径并变化跳数 k 与循环轮数 T，以检验 k=T 与 k=2^T−1 的阈值，并由同一组常数宽度单头参数同时达到 FLT、LT 与混合调度的紧致界（定理 5 与推论 4）。
In a different pointer-chasing setup, \citet{zhang2026chain} fixes the hop count ($4$~hops at $T{=}16$) and varies concurrent chains against recurrent slots to test working-memory capacity. Our $\PC_{k,m}$ analysis and experiments instead follow a single chain and vary hop count~$k$ against loop count~$T$ to test the $k{=}T$ and $k{=}2^T{-}1$ thresholds. One constant-width, single-head parameter set achieves the tight bounds for $\FLT_p$, $\LT_p$, and the hybrid schedule (\cref{thm:pc_upper,cor:hybrid_schedule}).

% 集合不相交：双方随机通信下界与单层注意力的分割 VC 维下界。
\paragraph{Set Disjointness ($\DISJ_m$).}
% Kalyanasundaram 与 Schnitger 证明，即使不限制通信轮数，任意有界误差的双方随机协议判定 [m] 的两个子集是否相交都至少需要 Ω(m) 比特；Razborov 在显式输入分布下建立了同样的线性下界。
\citet{kalyanasundaram1992probabilistic} prove that even with unrestricted rounds, any bounded-error randomized two-party protocol deciding whether two subsets of $[m]$ intersect requires $\Omega(m)$ bits of communication, and \citet{razborov1992distributional} establishes the same linear bound under an explicit input distribution.
% 针对单层注意力模型，Kozachinskiy 等人引入分割 VC 维（SplitVC），即使在无限精度下也证明了计算 DISJ_m 的下界。
For one-layer attention, \citet{kozachinskiy2025strassen} introduce the split Vapnik--Chervonenkis dimension ($\SplitVC$) to prove a lower bound on $\DISJ_m$ even at infinite precision.

% 记号与约定汇总。
\section{Notation and Conventions}
\label{app:notation}

% 表汇总了本文使用的核心记号、模型类签名与表达力比较关系。
\Cref{tab:notation} summarizes the notation, parameter signatures, and model-class relations in this paper.

\begin{table}[ht]
  \centering
  \footnotesize
  \setlength{\tabcolsep}{4pt}
  \renewcommand{\arraystretch}{1.15}
  \begin{tabularx}{\columnwidth}{@{}l >{\raggedright\arraybackslash}X@{}}
    \toprule
    \textbf{Symbol} & \textbf{Meaning} \\
    \midrule
    $\Vocab,\; n$ & Finite vocabulary and sequence length ($n \ge 1$). \\
    $H,\; d,\; d_{\mathrm{mlp}}$ & Heads, hidden width, and MLP width ($d_{\mathrm{mlp}}{=}d$ default). \\
    $k,\; m$ & Hop count ($\PC_{k,m}$) and domain size ($\PC_{k,m}, \DISJ_m$). \\
    $L,\; T$ & Unshared depth ($\TF$) and shared loops ($\LT, \FLT$). \\
    $\mE(x_i, i, n)$ & Input embedding at position $i \in [n]$ ($\valpha_i^{(0)}$). \\
    $\LayerOp(\vq;\, \mC)$ & Shared Transformer layer (\cref{eq:tf_layer}) over context $\mC$. \\
    $\valpha_j^{(t)},\; \vq^{(t)}$ & Token-$j$ state in $\LT$ and query state in $\FLT$ after loop~$t$. \\
    $\mW,\; \vz$ & Readout $\mW \in \R^{|\Vocab| \times d}$ and final last-token state $\vz$. \\
    $p$ & Fixed-point bit precision for $\LT_p$ and $\FLT_p$. \\
    \midrule
    $\mathcal{C}(T, H, d)$ & Family $\mathcal{C} \in \{\TF, \LT, \FLT\}$ with depth/loops $T$, heads $H$, width $d$. \\
    $\mathcal{C}(T, H)$ & Union over constant widths: $\bigcup_{d \ge 1} \mathcal{C}(T, H, d)$. \\
    $\mathcal{C}(T)$ & Union over constant heads and widths: $\bigcup_{H, d \ge 1} \mathcal{C}(T, H, d)$. \\
    $\LT^{\mathrm{attn}}$ & Attention-only $\LT$ ablation (no intermediate MLPs). \\
    $\mathcal{C}_1 \subseteq \mathcal{C}_2$ & Every language family computed by $\mathcal{C}_1$ is computed by $\mathcal{C}_2$. \\
    $\mathcal{C}_1 \subsetneq \mathcal{C}_2$ & Strict inclusion ($\mathcal{C}_1 \subseteq \mathcal{C}_2$ and $\mathcal{C}_1 \ne \mathcal{C}_2$). \\
    $\mathcal{C}_1 = \mathcal{C}_2$ & Equivalence ($\mathcal{C}_1 \subseteq \mathcal{C}_2$ and $\mathcal{C}_2 \subseteq \mathcal{C}_1$), \eg $\LT(1,H,d) = \FLT(1,H,d) = \TF(1,H,d)$. \\
    \bottomrule
  \end{tabularx}
  % 表中汇总本文的记号与模型类约定。
  \caption{Notation and model-class conventions.}
  \label{tab:notation}
\end{table}

% 补充背景。
\section{Additional Background}
\label{app:background}

% 本附录介绍精确实数与有限精度 Transformer 的形式化模型、布尔敏感度与电路复杂度，以及双方通信复杂度。
We collect background on exact-real and finite-precision Transformer formalisms, Boolean sensitivity and circuit complexity, and two-party communication complexity.

% Transformer 的形式化定义。
\subsection{Transformer Formalism}
\label{app:bg_transformers}

% 无层归一化的精确实数 softmax 注意力。
\paragraph{Exact real-valued, LayerNorm-free softmax attention.}
% 依照所引工作，第 3 节与命题 3 在精确实数运算、无层归一化的条件下分析。
Following \citet{chiang2022overcoming} and \citet{kozachinskiy2026parity}, \cref{sec:act1} and \cref{prop:qlt_positive} operate in exact real arithmetic without LayerNorm (\cref{eq:tf_layer}).
% 省略层归一化消除了除零奇点和尺度不变性，从而能单独考察指数 softmax 加权与 ReLU 感知机的表达力。
Omitting LayerNorm removes division-by-zero singularities and scale invariance, isolating the expressivity of exponential softmax weighting and $\ReLU$ MLPs.
% 冻结 KV 部分的有限精度结果使用 p 位定点算术，使上下界处在同一比特预算下。
In \cref{sec:act3}, we transition explicitly to $p$-bit fixed-point arithmetic ($\LT_p, \FLT_p$) so lower and upper bounds share an identical bit budget.

% 严格最大值解码与判别间隔。
\paragraph{Strict argmax decoding and decision margin.}
% 给定含 0 和 1 的词表、末位置最终状态 z 与读出矩阵，仅当某个标签的得分严格高于所有其他标签时才输出它。
Given $\Vocab \supseteq \{0,1\}$, final last-token state $\vz \in \R^d$ ($\valpha_n^{(L)}$, $\valpha_n^{(T)}$, or $\vq^{(T)}$), and readout matrix $\mW \in \R^{\abs{\Vocab} \times d}$, strict argmax outputs $y \in \Vocab$ iff $(\mW \vz)_y > (\mW \vz)_{y'}$ for every $y' \in \Vocab \setminus \{y\}$.
% 长度 n 的判别间隔是在全部二进制串上，标签 1 与标签 0 得分差的绝对值所取的最小值。
The decision margin at length~$n$ is $\min_{\vx \in \{0,1\}^n} \abs{(\mW \vz)_1 - (\mW \vz)_0}$.
% 常数间隔可以容忍常数位精度的读出误差，而 Θ(1/n²) 的间隔要求 Ω(log n) 位精度。
Constant $\Theta(1)$ margins tolerate $O(1)$-bit readout error, whereas $\Theta(1/n^2)$ margins require $\Omega(\log n)$-bit precision.

% 仿射填充、ReLU 帐篷函数与分割 VC 维。
\paragraph{Affine padding, $\ReLU$ tents, and $\SplitVC$.}
% 当层权重跨轮共享且 MLP 的偏置均为零时，仿射填充追加一个初始值为 1 的坐标，使线性映射可以生成各轮所需的偏置。
When weights are shared across loops and MLP biases vanish ($\vb_1 = \vb_2 = \vzero$), affine padding ($\Pad(\valpha_i^{(0)}) = (\valpha_i^{(0)}, 0, \dots, 0;\, 1, 0, \dots, 0)$) appends a constant coordinate initialized to~$1$ so linear maps can synthesize per-loop biases.
% 线性填充会将零映射为零，由 ReLU 的正齐次性，整层也只能把全零输入映射为零。
By contrast, linear padding ($\mathrm{pad}(\vzero) = \vzero$) forces $\LayerOp(\vzero;\, \vzero) = \vzero$ by positive homogeneity of $\ReLU$.
% 局部阈值检测器使用三个 ReLU 实现帐篷函数 max(0,h−|u|)：区间 (−h,h) 外为零，在 u=0 时达到峰值 h。
In our constructions, localized threshold detectors use three-unit \mathterm{$\ReLU$ \mnemonic{t}ents} $\mathrm{T}(u; h) \defeq \ReLU(u{+}h) - 2\ReLU(u) + \ReLU(u{-}h) = \max(0, h{-}\abs{u})$ for $h \ge 0$, which vanish outside $(-h, h)$ and peak at $u{=}0$.
% 对上下文 A 与查询方 B 的单轮注意力，Kozachinskiy 等人引入分割 VC 维，以控制无限精度下的二分打散能力。
For one-loop attention between context $A$ and query $B$, \citet{kozachinskiy2025strassen} introduce the split Vapnik--Chervonenkis dimension ($\SplitVC$) to bound bipartite shattering capacity at infinite precision.
% 当 T≥2 时，第一轮查询结果同时依赖 A 和 B，单轮分割 VC 维方法不再直接适用。
Once $T \ge 2$ makes $\vq^{(1)}$ depend jointly on $A$ and $B$, one-loop $\SplitVC$ no longer applies.

% 分块 softmax 的量化累加。
\paragraph{Quantized tiled softmax accumulation.}
% 在 p 位模型中，固定任意查询 q、注意力头 h 和词元子集 S。
In our $p$-bit model (\cref{sec:finite_precision}), consider any query $\vq \in \{0,1\}^{dp}$, head $h \in [H]$, and token subset $S \subseteq [n]$.
% 子集的注意力统计量是一对占 O(dp) 位的定点数值：加权值向量之和与权重之和。
The partial attention summary is the $O(dp)$-bit fixed-point pair
\begin{equation*}
  M_S^{(h)}(\vq) \defeq \Big(\sum_{i \in S} w_i^{(h)} \vv_i^{(h)},\; \sum_{i \in S} w_i^{(h)}\Big),
\end{equation*}
% 其中各项权重是量化后的指数权重。
where $w_i^{(h)}$ are quantized exponential weights.
% 对任意二分，先用精确整数加法合并两部分的统计量，其结果与次序无关；再做一次确定性的舍入除法，得到该头的输出。
For any partition $A \sqcup B = [n]$, exact integer addition combines $M_{[n]}^{(h)}(\vq) = M_A^{(h)}(\vq) + M_B^{(h)}(\vq)$ order-independently, followed by a single deterministic rounded division to produce $\vh_n^{(h, t)}$.
% 每轮循环的状态与累加器共占 O(Hdp) 位。
Total state and accumulator size per loop is $O(Hdp)$ bits.

% 布尔函数敏感度。
\subsection{Boolean Sensitivity}
\label{app:bg_fourier}

% 对布尔函数 g，用 x 的上标 ⊕i 表示将输入的第 i 个比特翻转。
For a Boolean function $g : \{0,1\}^n \to \{0,1\}$, let $\vx^{\oplus i}$ denote $\vx$ with bit~$i$ flipped.
% 第 i 个坐标的影响是均匀随机输入在翻转该位后改变输出的概率；平均敏感度是所有坐标影响之和。
The $i$-th \mathterm{coordinate \mnemonic{inf}luence} is $\Inf_i(g) \defeq \Pr_{\vx \sim \{0,1\}^n}[g(\vx) \ne g(\vx^{\oplus i})]$, and the \mathterm{\mnemonic{a}verage \mnemonic{s}ensitivity} is $\as(g) \defeq \sum_{i=1}^n \Inf_i(g)$.
% PARITY 的敏感度达到最大值 n；ORDERED 仅在与某个有序串相距至多一位时可能因翻转而改变，其平均敏感度为 n(n−1)/2^(n−1)，并趋于零。
$\PARITY_n$ attains the maximum $\as(\PARITY_n) = n$ (\cf \citealt{kozachinskiy2026parity}), whereas $\ORDERED_n$ flips only on strings at distance $\le 1$ from $0^*1^*$, giving $\as(\ORDERED_n) = \frac{n(n-1)}{2^{n-1}} = o(1)$.
% 电路类 AC⁰ 由常深度、多项式规模的与、或、非门电路组成，不能计算 PARITY。
In Boolean circuit complexity, $\ACzero$ denotes constant-depth polynomial-size $\mathrm{AND}/\mathrm{OR}/\mathrm{NOT}$ circuits, which cannot compute $\PARITY$.
% 加入多数门后得到 TC⁰，其中包含对数精度、固定深度的 Transformer。
Adding $\mathrm{MAJORITY}$ gates gives $\TCzero$, which contains log-precision fixed-depth Transformers~\citep{merrill2023parallelism}.
% NC¹ 表示深度为 O(log n)、扇入有界的电路；AC⁰ 真包含于 TC⁰，而 TC⁰ 包含于 NC¹。
Finally, $\NCone$ denotes $O(\log n)$-depth bounded fan-in circuits ($\ACzero \subsetneq \TCzero \subseteq \NCone$).

% 双方通信复杂度。
\subsection{Two-Party Communication Complexity}
\label{app:bg_comm}

% 在姚氏双方模型中，Alice 持有 X，Bob 持有 Y，双方交替发送二进制消息来计算布尔函数 f(X,Y)。
In Yao's two-party model, Alice holds $X$ and Bob holds $Y$, alternating binary messages to compute $f(X, Y) \in \{0, 1\}$.
% 本文的指针追踪划分将起点和偶数层函数交给 Alice，把奇数层函数交给 Bob。
In our $\PC_{k,m}$ partition (\cref{sec:tasks,app:proof_pc_lower}), Alice holds the start vertex $u_0 \in \{0,\dots,m{-}1\}$ and even-layer functions $(f_2, f_4, \dots)$, while Bob holds odd-layer functions $(f_1, f_3, \dots)$.
% 在起点为 Alice 私有的划分下，让 Alice 先发言，双方用 k 条交替消息、O(k log m) 位即可求解。
Under this private-$u_0$ split, \emph{Alice speaking first} solves $\PC_{k,m}$ in $k$ alternating messages ($O(k\log m)$ bits).
% 所引结果考虑公开起点：Bob 知道起点，若由 Bob 先发只需 k−1 轮；若由 Alice 先发且轮数不超过 k−1，确定性或有界错误随机协议都受所示通信下界约束。
In \citet{nisan1993rounds}'s public-$u_0$ setting (where Bob knows $u_0$, so Bob-first takes $k{-}1$ rounds), any $r$-round Alice-first deterministic or bounded-error randomized protocol with $r \le k{-}1$ requires $\Omega(m/k^2 - k\log m)$ bits.
% 公开起点只会让任务更容易，因此相同下界也适用于本文的私有起点设定，并与引理 1 模拟 FLT 的 T 条消息协议相衔接（导出定理 4）。
Because revealing $u_0$ publicly only helps the players, the same $\Omega(m/k^2 - k\log m)$ bound holds for any $r \le k{-}1$ Alice-first protocol under our private-$u_0$ split, matching our $T$-message $\FLT_p(T, H, d)$ simulation in \cref{lem:comm_bottleneck} (\cref{thm:pc_lower}).
% 集合不相交当且仅当双方没有共同为 1 的坐标；已有工作证明其双方通信量为 Ω(m)，与轮数无关。
For Set Disjointness $\DISJ_m(\vx, \vy) = \ind{\forall u \in [m],\; x_u y_u = 0}$, \citet{kalyanasundaram1992probabilistic} and \citet{razborov1992distributional} proved an $\Omega(m)$ two-party communication lower bound independent of the number of rounds.
% 由此立即得到 FLT 的集合不相交轮数下界 T=Ω(m/(Hdp))。
This immediately yields $T = \Omega(m/(Hdp))$ for $\FLT_p(T, H, d)$ (\cref{thm:disj}).

% 任务示例。
\section{Task Examples}
\label{app:task_examples}

% 下文为每项任务提供一个具体示例。
We provide a concrete example for each task below.

\newtcolorbox[auto counter]{taskexample}[2][]{
  colback=black!1,
  colframe=black!75,
  colbacktitle=black!75,
  coltitle=white,
  fonttitle=\sffamily\bfseries,
  fontupper=\small,
  boxrule=0.5pt,
  arc=2pt,
  left=6pt,right=6pt,top=5pt,bottom=5pt,
  title={\semanticcolorsfalse Example~\thetcbcounter: #2},
  #1
}

% 示例 1：奇偶性。
\begin{taskexample}[label=ex:parity]{Parity ($\PARITY_6$)}
% 输入：长度 6 的二进制串，在位置 6 读出。
\textbf{Input ($n{=}6$):} $\vx = (1, 0, 1, 1, 0, 0)$, readout at $i{=}6$.
\par\smallskip
% 输出：含三个 1 为奇数输出 1；反例输出 0。
\textbf{Output:} $1$ (odd), or $0$ for $\vx' = (1, 0, 1, 0, 0, 0)$.
\end{taskexample}

% 示例 2：有序性。
\begin{taskexample}[label=ex:ordered]{Ordered ($\ORDERED_6$)}
% 输入：长度 6 的二进制串，在位置 6 读出。
\textbf{Input ($n{=}6$):} $\vx = (0, 0, 0, 1, 1, 1)$, readout at $i{=}6$.
\par\smallskip
% 输出：属于 0*1* 输出 1；反例输出 0。
\textbf{Output:} $1$ ($\vx \in 0^*1^*$), or $0$ for $\vx' = (0, 1, 0, 1, 1, 1)$.
\end{taskexample}

% 示例 3：分层指针追踪。
\begin{taskexample}[label=ex:pc]{Layered Pointer Chasing ($\PC_{3,3}$)}
% 用 3 跳分层连线图直观展示 PC_{3,3} 实例（加粗箭头为从起点 (0,0) 出发的 3 跳路径）。
{\centering\vspace{1pt}%
\begin{tikzpicture}[
  x=1.68cm, y=0.52cm,
  node/.style={circle, draw=black!35, fill=white, text=black!60,
               minimum size=11.5pt, inner sep=0pt, font=\scriptsize\sffamily},
  active/.style={circle, draw=black!85, fill=black!80, text=white,
                 minimum size=11.5pt, inner sep=0pt, font=\scriptsize\sffamily\bfseries},
  edge/.style={-{Stealth[length=3.2pt, width=2.2pt]}, draw=black!28, line width=0.55pt},
  path/.style={-{Stealth[length=4.0pt, width=2.8pt]}, draw=black!88, line width=1.05pt},
  hdr/.style={font=\scriptsize\sffamily, text=black!75},
  sub/.style={font=\scriptsize, text=black!65}
]
  % Layer headers
  \foreach \l in {0,1,2,3} {
    \node[hdr] at (\l, 1.05) {Layer \l};
  }
  % Vertices (rows 0, 1, 2 from top to bottom)
  \node[active] (v00) at (0,  0) {0};
  \node[node]   (v01) at (0, -1) {1};
  \node[node]   (v02) at (0, -2) {2};

  \node[node]   (v10) at (1,  0) {0};
  \node[node]   (v11) at (1, -1) {1};
  \node[active] (v12) at (1, -2) {2};

  \node[node]   (v20) at (2,  0) {0};
  \node[active] (v21) at (2, -1) {1};
  \node[node]   (v22) at (2, -2) {2};

  \node[node]   (v30) at (3,  0) {0};
  \node[node]   (v31) at (3, -1) {1};
  \node[active] (v32) at (3, -2) {2};

  % Start & target annotations
  \draw[path] (-0.36, 0) -- (v00);
  \node[font=\scriptsize, text=black!85, anchor=east, inner sep=1.5pt] at (-0.36, 0) {$u_0$};
  \node[font=\scriptsize, text=black!85, anchor=west, inner sep=3pt] at (v32.east) {$u_3$};

  % Inactive edges
  \draw[edge] (v01) -- (v10);
  \draw[edge] (v02) -- (v11);
  \draw[edge] (v10) -- (v20);
  \draw[edge] (v11) -- (v22);
  \draw[edge] (v20) -- (v31);
  \draw[edge] (v22) -- (v32);

  % Active 3-hop path: (0,0) -> (1,2) -> (2,1) -> (3,2)
  \draw[path] (v00) -- (v12);
  \draw[path] (v12) -- (v21);
  \draw[path] (v21) -- (v32);

  % Layer-wise map & party labels
  \node[sub] at (0.5, -2.85) {$f_1$ (Bob)};
  \node[sub] at (1.5, -2.85) {$f_2$ (Alice)};
  \node[sub] at (2.5, -2.85) {$f_3$ (Bob)};
\end{tikzpicture}\par}\vspace{4pt}
% 词元划分：共 13 个词元，含 9 个边词元、3 个第 3 层汇点（Alice）及位置 13 上的查询 (0,0)（Alice）。
\textbf{Tokens ($n{=}13$):} $9$ edge tokens, $3$ layer-$3$ sinks (Alice), and query $(0,0)$ at position~$13$ (Alice).
\par\smallskip
% 输出：沿加粗路径 0->2->1->2 到达 u3=2，奇偶位为 0。
\textbf{Output:} $u_3{=}2$ (parity~$0$), path $0 \to 2 \to 1 \to 2$.
\end{taskexample}

% 示例 4：集合不相交。
\begin{taskexample}[label=ex:disj]{Set Disjointness ($\DISJ_4$)}
% 输入：定义域大小 4，Alice 持有 x，Bob 持有 y。
\textbf{Input ($m{=}4$):} Alice holds $\vx = (1, 0, 1, 0)$ and Bob holds $\vy = (0, 1, 0, 1)$.
\par\smallskip
% 词元划分：共 9 个词元，包含 4 个 Alice 词元、4 个 Bob 词元和 1 个查询词元。
\textbf{Tokens ($n{=}9$):} $4$ Alice tokens $(u, x_u)$, $4$ Bob tokens $(u, y_u)$, and $1$ query token at position~$9$.
\par\smallskip
% 输出：不相交输出 1；反例在位置 3 重叠输出 0。
\textbf{Output:} $1$ (disjoint), or $0$ for $\vy' = (0, 1, 1, 0)$ (overlap at $u{=}3$).
\end{taskexample}

% 证明。
\section{Proofs}
\label{app:proofs}

% 本附录中，向量坐标均从 0 开始编号；每轮送入 MLP 的注意力后残差向量记为 u_j = h_j + α_j（FLT 中为 u = h + q），其坐标记为 u_k。
Throughout this appendix, vector coordinates are $0$-indexed, and within each loop we denote the post-attention residual vector passed to the MLP by $\vu_j \defeq \vh_j + \valpha_j$ (or $\vu \defeq \vh + \vq$ for $\FLT$) with coordinates $u_k$.
% 除非另有说明，各构造的两个偏置向量均为零，输出投影为单位矩阵，并且不使用层归一化。
Unless stated otherwise, constructions use zero biases $\vb_1 = \vb_2 = \vzero$ and $\mW_O = \mI_d$ without LayerNorm.

% 定理 1 的证明：用权重共享层模拟非共享深度。
\subsection{Proof of \texorpdfstring{\cref{thm:collapse}}{Theorem~1}}
\label{app:proof_collapse}

\thmCollapse*
\begin{proof}
% 固定一个 T 层、H 头、宽度 d 的非共享模型，用层号 ℓ∈{1,…,T} 和头号 h∈[H] 标记其注意力与 MLP 参数。
Let a target model in $\TF(T, H, d)$ have parameters $(\mQ_{\ell,h},\allowbreak \mK_{\ell,h},\allowbreak \mV_{\ell,h},\allowbreak \mW_{O,\ell},\allowbreak \mW_{1,\ell},\allowbreak \vb_{1,\ell},\allowbreak \mW_{2,\ell},\allowbreak \vb_{2,\ell})$ for $\ell \in \{1,\dots,T\}$ and $h \in [H]$.

% 状态布局与仿射输入填充。
\paragraph{State layout and affine padding.}
% 令 d′=(T+1)d+T，把扩展空间分成 T+1 个宽度 d 的数据块 B₀,…,B_T（索引 [td,(t+1)d)），再留出 T 个独热时钟坐标 s₀,…,s_{T−1}（索引 (T+1)d+t）。
Set $d' \defeq (T{+}1)d + T$ and partition $\R^{d'}$ into $T{+}1$ data blocks $B_0, \dots, B_T$ of width $d$ (at indices $[td, (t{+}1)d)$ for $t \in \{0,\dots,T\}$) and $T$ one-hot clock slots $s_0, \dots, s_{T-1}$ (at indices $(T{+}1)d + t$ for $t \in \{0,\dots,T{-}1\}$).
% 仿射填充将原输入放入 B₀，设时钟 s₀=1，其余所有坐标初始化为零。
Affine input padding maps each token $\valpha_i^{(0)} \in \R^d$ to
{\smalldisplayfont
\begin{equation*}
  \Pad(\valpha_i^{(0)}) = \big(\underbrace{\valpha_i^{(0)}}_{B_0},\, \underbrace{\vzero,\dots,\vzero}_{B_1,\dots,B_T},
  \underbrace{1}_{s_0},\, \underbrace{0,\dots,0}_{s_1,\dots,s_{T-1}}\big)^\top \in \R^{d'}.
\end{equation*}}

% 零偏置共享层的分块权重定义。
\paragraph{Shared layer weights.}
% 定义同一个 H 头共享层，两个偏置均为零；对每个 ℓ=1..T 与头 h∈[H]，在块 B_{ℓ−1} 上放入原第 ℓ 层注意力参数（其余块为零）。
We define the single shared $H$-head layer $\LayerOp$ of $\LT(T, H, d')$ with $\vb'_1 = \vb'_2 = \vzero$. For each $\ell \in \{1,\dots,T\}$ and $h \in [H]$, set the nonzero attention blocks to
{\smalldisplayfont\medmuskip=2mu\thickmuskip=3mu
\begin{gather*}
  \mQ'_h[B_{\ell-1}, B_{\ell-1}] = \mQ_{\ell,h}, \quad
  \mV'_h[B_{\ell-1}, B_{\ell-1}] = \mV_{\ell,h}, \\
  \mK'_h[B_{\ell-1}, B_{\ell-1}] = \sqrt{d'/d}\,\mK_{\ell,h}, \\
  \mW'_O[B_{\ell-1}, (h{-}1)d'{+}B_{\ell-1}] = \mW_{O,\ell}[\cdot, (h{-}1)d{:}hd],
\end{gather*}}
% 共享 MLP 在 B_{ℓ−1} 上应用原第 ℓ 层 W₁、W₂，并用时钟坐标 s_{ℓ−1} 生成原偏置 b₁、b₂ 以及下一轮时钟（若 ℓ<T）。
and set the nonzero shared MLP blocks to
{\smalldisplayfont\medmuskip=2mu\thickmuskip=3mu
\begin{align*}
  \mW'_1[B_{\ell-1}, B_{\ell-1}] &= \mW_{1,\ell}, &
  \mW'_1[B_{\ell-1}, s_{\ell-1}] &= \vb_{1,\ell}, \\
  \mW'_2[B_\ell, B_{\ell-1}] &= \mW_{2,\ell}, &
  \mW'_2[B_\ell, s_{\ell-1}] &= \vb_{2,\ell}, \\
  \mW'_1[s_{\ell-1}, s_{\ell-1}] &= 1, &
  \mW'_2[s_\ell, s_{\ell-1}] &= 1,
\end{align*}}
% 其中最后一个时钟递推项仅在 ℓ<T 时设置，其余所有矩阵块均为零。
where $\mW'_2[s_\ell, s_{\ell-1}] = 1$ is set for $\ell < T$ and all unspecified blocks are zero.

% 对轮数 t 的归纳验证。
\paragraph{Induction on $t$.}
% 对 t=0..T 归纳：经过 t 轮循环后，Bₜ 存放原模型第 t 层的状态，若 t<T 则 sₜ=1，其余坐标均为零。
We induct on $t \in \{0,\dots,T\}$ to show that after $t$ loops, token $i$'s state $\tilde{\valpha}_i^{(t)}$ holds $\valpha_i^{(t)}$ in block $B_t$, $1$ at $s_t$ (for $t < T$), and $0$ elsewhere.
% 基例 t=0 由仿射填充直接成立；在第 t 轮（t∈{1,…,T}）开始时输入状态为 α̃^(t−1)，只有 B_{t−1} 和 s_{t−1} 非零；键的缩放因子 √(d′/d) 恰好抵消维度改变带来的归一化差异，使各头得到相同的注意力分数。
The base case $t{=}0$ holds by $\Pad(\valpha_i^{(0)})$. During loop~$t \in \{1,\dots,T\}$ (acting on $\tilde{\valpha}^{(t-1)}$), only block $B_{t-1}$ is nonzero among data blocks, so every head $h \in [H]$ computes
{\smalldisplayfont
\begin{align*}
  \MoveEqLeft[1] \frac{\ip{\mK'_h \tilde{\valpha}_i^{(t-1)}}{\mQ'_h \tilde{\valpha}_j^{(t-1)}}}{\sqrt{d'}} \\
  &= \frac{\sqrt{d'/d}\,\ip{\mK_{t,h}\valpha_i^{(t-1)}}{\mQ_{t,h}\valpha_j^{(t-1)}}}{\sqrt{d'}} \\
  &= \frac{\ip{\mK_{t,h}\valpha_i^{(t-1)}}{\mQ_{t,h}\valpha_j^{(t-1)}}}{\sqrt{d}}.
\end{align*}}
% 因此残差相加后，B_{t−1} 中恰为原第 t 层的注意力输出加输入，s_{t−1} 仍为 1，随后经 W′₁、ReLU 和 W′₂ 精确写入 Bₜ 并推进时钟。
Setting $\vu'_j \defeq \vh'_j + \tilde{\valpha}_j^{(t-1)}$ and $\vu_{t,j} \defeq \vh_{t,j} + \valpha_j^{(t-1)}$, $\vu'_j$ contains $\vu_{t,j}$ in $B_{t-1}$ and $1$ at $s_{t-1}$ (zero elsewhere). Applying $\mW'_1$ and $\ReLU$ yields
{\smalldisplayfont
\begin{align*}
  \big[\ReLU(\mW'_1 \vu'_j)\big]_{B_{t-1}} &= \ReLU(\mW_{1,t}\vu_{t,j} + \vb_{1,t}), \\
  \big[\ReLU(\mW'_1 \vu'_j)\big]_{s_{t-1}} &= \ReLU(1) = 1.
\end{align*}}
% 乘以 W′₂ 将新状态写入 Bₜ，若 t<T 则推进时钟至 sₜ=1，并清空旧块 B_{t−1} 与 s_{t−1}；T 轮循环后 B_T 在任意实数输入上精确重现原模型。
Multiplying by $\mW'_2$ writes $\valpha_j^{(t)}$ into $B_t$, sets $s_t = 1$ (when $t < T$), and zeroes $B_{t-1}$ and $s_{t-1}$. After $T$ loops, block $B_T$ holds $\valpha^{(T)}$ identically on all of $(\R^d)^n$.

% 共享层偏置为零时，仿射填充（s₀=1）是必要的：任何满足 pad(0)=0 的线性填充都会因 ReLU 正齐次性迫使 L_θ(0;0)=0，无法模拟常值映射 u↦1。
Finally, affine padding ($s_0 = 1$) is necessary at zero bias. Any linear padding with $\mathrm{pad}(\vzero) = \vzero$ forces $\LayerOp(\vzero;\, \vzero) = \vzero$ by $\ReLU$ positive homogeneity and cannot simulate even $u \mapsto 1$ in $\TF(1, 1, 1)$.
\end{proof}

% 与按层分配头的循环模拟对比。
\paragraph{Comparison with separate-head simulation.}
% 对含 R 个互异层的目标模型，Saunshi 等人用 RH 个头、一个额外占位词元和有界激活换取较小的嵌入宽度 d+R+2。
For $R$ distinct layers, \citet{saunshi2025reasoning} keep the embedding width at $d{+}R{+}2$ by using $RH$ attention heads, an extra dummy token, and bounded activations to deactivate unused heads.
% 定理 1 改为拓宽隐状态至 (T+1)d+T，在无需占位词元与激活上界的零偏置层中保持头数 H 不变，并在全部实数输入上精确模拟，从而支持命题 1 的单头循环调度。
\Cref{thm:collapse} instead widens the hidden state to $(T{+}1)d{+}T$. This keeps the head count at~$H$ without a dummy token, activation bounds, or shared biases, holds on all of $(\R^d)^n$, and directly supports the single-head loop schedule in \cref{prop:time_for_heads}.

% 命题 1 的证明：用更多循环轮数模拟并行头。
\subsection{Proof of \texorpdfstring{\cref{prop:time_for_heads}}{Proposition~1}}
\label{app:proof_time_for_heads}

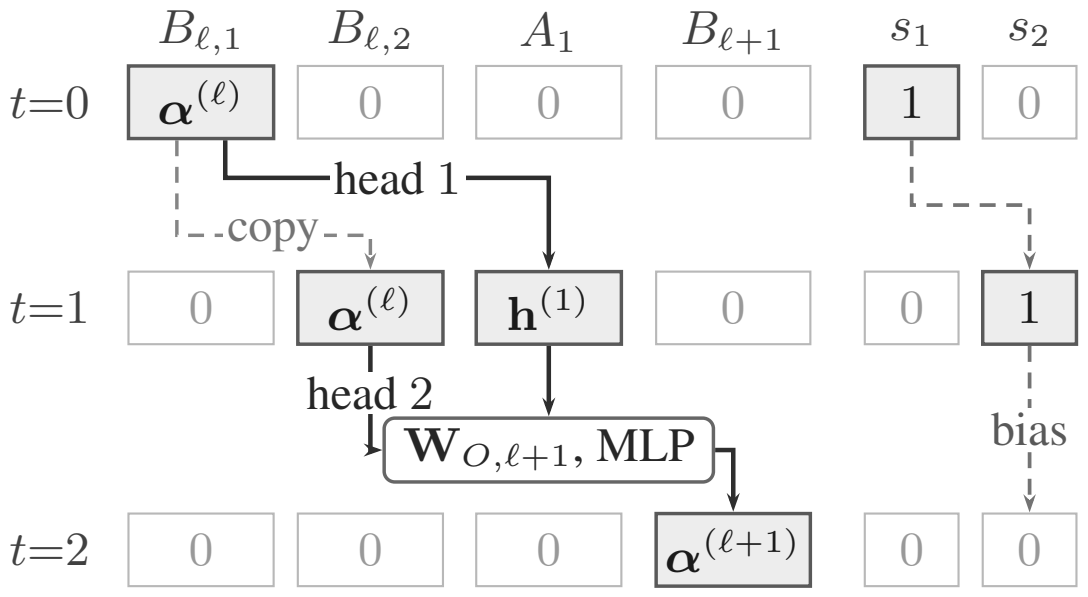
\begin{figure}[t]
  \centering
  \begin{tikzpicture}[state diagram, x=1cm, y=1cm, execute at begin picture={\semanticcolorsfalse},
    slot/.style={state cell, draw=black!28, fill=white, text=black!40},
    aslot/.style={state cell, draw=black!65, fill=black!7, line width=0.65pt,
                  font=\footnotesize\bfseries, text=black!90},
    hslot/.style={state cell, draw=black!65, fill=black!7, line width=0.65pt,
                  font=\footnotesize, text=black!90},
    clk/.style={state cell, draw=black!28, fill=white, text=black!40},
    aclk/.style={state cell, draw=black!65, fill=black!7, line width=0.65pt,
                 font=\footnotesize\bfseries, text=black!90},
    opbox/.style={draw=black!60, fill=white, rounded corners=2pt, inner xsep=3.5pt, inner ysep=1.8pt,
                  font=\footnotesize, text=black!85, line width=0.65pt},
    darr/.style={-{Stealth[length=3.5pt, width=2.4pt]}, draw=black!82, line width=0.85pt},
    farr/.style={-{Stealth[length=3.2pt, width=2.2pt]}, draw=black!48, line width=0.65pt, densely dashed},
    carr/.style={-{Stealth[length=3.4pt, width=2.3pt]}, draw=black!55, line width=0.7pt, densely dashed},
    bias/.style={midway, fill=white, inner sep=0.8pt, text=black!65},
    pill/.style={fill=white, inner sep=0.8pt, font=\footnotesize},
    lbl/.style={text=black!75}
  ]
    % Column headers
    \node[lbl] at (0.52, 3.42) {$B_{\ell,1}$};
    \node[lbl] at (1.64, 3.42) {$B_{\ell,2}$};
    \node[lbl] at (2.82, 3.42) {$A_1$};
    \node[lbl] at (4.04, 3.42) {$B_{\ell+1}$};
    \node[lbl] at (5.22, 3.42) {$s_1$};
    \node[lbl] at (6.00, 3.42) {$s_2$};

    % Row 0 (t = 0)
    \node[lbl, anchor=east] at (-0.08, 2.96) {$t{=}0$};
    \node[aslot, minimum width=0.96cm] (r0b1) at (0.52, 2.96) {$\valpha^{(\ell)}$};
    \node[slot,  minimum width=0.96cm] (r0b2) at (1.64, 2.96) {$0$};
    \node[slot,  minimum width=0.96cm] (r0a1) at (2.82, 2.96) {$0$};
    \node[slot,  minimum width=1.02cm] (r0nx) at (4.04, 2.96) {$0$};
    \node[aclk,  minimum width=0.62cm] (r0s1) at (5.22, 2.96) {$1$};
    \node[clk,   minimum width=0.62cm] (r0s2) at (6.00, 2.96) {$0$};

    % Row 1 (t = 1)
    \node[lbl, anchor=east] at (-0.08, 1.60) {$t{=}1$};
    \node[slot,  minimum width=0.96cm] (r1b1) at (0.52, 1.60) {$0$};
    \node[aslot, minimum width=0.96cm] (r1b2) at (1.64, 1.60) {$\valpha^{(\ell)}$};
    \node[hslot, minimum width=0.96cm] (r1a1) at (2.82, 1.60) {$\vh^{(1)}$};
    \node[slot,  minimum width=1.02cm] (r1nx) at (4.04, 1.60) {$0$};
    \node[clk,   minimum width=0.62cm] (r1s1) at (5.22, 1.60) {$0$};
    \node[aclk,  minimum width=0.62cm] (r1s2) at (6.00, 1.60) {$1$};

    % Row 2 (t = 2)
    \node[lbl, anchor=east] at (-0.08, 0.00) {$t{=}2$};
    \node[slot,  minimum width=0.96cm] (r2b1) at (0.52, 0.00) {$0$};
    \node[slot,  minimum width=0.96cm] (r2b2) at (1.64, 0.00) {$0$};
    \node[slot,  minimum width=0.96cm] (r2a1) at (2.82, 0.00) {$0$};
    \node[aslot, minimum width=1.02cm] (r2nx) at (4.04, 0.00) {$\valpha^{(\ell+1)}$};
    \node[clk,   minimum width=0.62cm] (r2s1) at (5.22, 0.00) {$0$};
    \node[clk,   minimum width=0.62cm] (r2s2) at (6.00, 0.00) {$0$};

    % Step 1 transitions (t=0 -> t=1)
    \draw[farr] ([xshift=-0.16cm]r0b1.south) -- (0.36, 2.08) -- (1.64, 2.08) -- (r1b2.north);
    \node[pill, text=black!55] at (1.00, 2.08) {copy};
    \draw[darr] ([xshift=0.16cm]r0b1.south) -- (0.68, 2.46) -- (2.82, 2.46) -- (r1a1.north);
    \node[pill, text=black!85] at (1.82, 2.46) {head~$1$};
    \draw[carr] (r0s1.south) -- (5.22, 2.28) -- (6.00, 2.28) -- (r1s2.north);

    % Step 2 transitions (t=1 -> t=2)
    \node[opbox] (mlp) at (2.82, 0.66) {$\mW_{O,\ell+1}$, MLP};
    \draw[darr] (r1b2.south) -- (1.64, 0.66) -- (mlp.west);
    \node[pill, text=black!85] at (1.64, 1.04) {head~$2$};
    \draw[darr] (r1a1.south) -- (mlp.north);
    \draw[darr] (mlp.east) -- (4.04, 0.66) -- (r2nx.north);
    \draw[carr] (r1s2.south) -- node[bias] {bias} (r2s2.north);
  \end{tikzpicture}
  % 图示以循环换多头的过程（Proposition 1，单层 H=2）：第 1 轮计算头 1 存入缓冲 A_1 并复制输入至 B_{\ell,2}，第 2 轮计算头 2、经 W_{O,\ell+1} 与层 MLP 合并两头并写入下一层。
  \caption{\textbf{Trading loops for heads (\cref{prop:time_for_heads}, $H{=}2$).}
  Loop~1 evaluates head~$1$ into $A_1$ and copies $\valpha^{(\ell)}$ into $B_{\ell,2}$; loop~2 evaluates head~$2$, merges both via $\mW_{O,\ell+1}$ and the MLP, and writes $\valpha^{(\ell+1)}$.}
  \label{fig:prop1_time_for_heads}
\end{figure}

\propTimeForHeads*
\begin{proof}
% 对 L 层 H 头的原模型，为每一层分配 H 个连续循环，总共循环 LH 轮。
Given a model in $\TF(L, H, d)$, assign $H$ consecutive loops per original layer inside the block-diagonal clock of \cref{app:proof_collapse} for $L{\cdot}H$ total loops.
% 将常数初始时钟 (1,0,…,0) 追加到位置编码，仍保留纯加性和长度无关性。
Appending the constant initial clock $(1, 0, \dots, 0)$ to $\ve_{\mathrm{pos}}(i)$ preserves pure additivity and length-independence.
% 对第 ℓ 层第 h 轮循环（时钟槽 s_{ℓ,h}），共享头计算原层第 h 个头，并用成对 ReLU 的差转发有符号状态以累积各头输出。
For each layer $\ell \in \{0, \dots, L{-}1\}$ and head index $h \in \{1, \dots, H\}$ (activated by clock slot $s_{\ell,h}$, shown as $s_1, s_2$ for fixed $\ell$ in \cref{fig:prop1_time_for_heads}), the shared head evaluates head~$h$ of layer~$\ell{+}1$ on block $B_{\ell,h}$, forwarding $\valpha_j^{(\ell)}$ and prior head outputs via signed pairs $\ReLU(u) - \ReLU(-u)$ into dedicated buffers.
% 每层第 H 轮合并全部 H 个头输出，执行原 MLP，并将下一层状态写入对应输入块。
On the $H$-th loop of layer~$\ell$, the MLP combines $\vh_j^{(1)}, \dots, \vh_j^{(H)}$ through $\mW_{O,\ell+1}$, applies $(\mW_{1,\ell+1}, \vb_{1,\ell+1}, \mW_{2,\ell+1}, \vb_{2,\ell+1})$, and writes $\valpha_j^{(\ell+1)}$ into block $B_{\ell+1}$ (with $B_{\ell+1,1}$ active next).

% 用两轮、单头、宽度 17 的标准循环显式计算 ORDERED。
\paragraph{Explicit $\LT(2, 1, 17)$ realization for $\ORDERED_n$.}
% 沿用长度无关的加性 (i,i²) 编码，取 C=2，将 17 维状态分为四个四维组和一个标量读出。
Under the length-independent additive $(i, i^2)$ positional encoding, we construct a zero-bias model in $\LT(2, 1, 17)$ with $C{=}2$. Partition slots $0\dots 16$ as
\begin{equation*}
  \valpha_i^{(t)} = \big(\va_i^{(t)};\, \vb_i^{(t)};\, \vc_i^{(t)};\, \vr_i^{(t)};\, y_i^{(t)}\big) \in (\R^4)^4 \times \R,
\end{equation*}
% 初始时 A、B 两组均为 (1,i,i²,xᵢ)，其余槽均为零。
initialized with $\va_i^{(0)} = \vb_i^{(0)} = (1, i, i^2, x_i)^\top$ and all other slots zero.
% 先定义键、查询和值所需的三个小型投影块，并由此组装共享注意力投影矩阵。
Define the projection blocks
\begin{gather*}
  \mK_0 = C\sqrt{17}\!\begin{pmatrix} 0 & 1 & 0 & 0 \\ 0 & 0 & 0 & -1 \end{pmatrix}\!, \\
  \mQ_0 = \begin{pmatrix} 0 & 1 & 0 & 0 \\ 0 & 0 & 1 & 0 \end{pmatrix}\!,\quad
  \mP_V = \begin{pmatrix} 0 & 1 & 0 & 0 \\ 0 & 0 & 0 & 1 \end{pmatrix}\!,
\end{gather*}
and set the shared attention maps $\mQ, \mK, \mV \in \R^{17\times 17}$ by
\begin{align*}
  \mK\valpha_i &= \bigl((\mK_0 \va_i)^\top, -(\mK_0 \vc_i)^\top, 0^{13}\bigr)^\top, \\
  \mQ\valpha_j &= \bigl((\mQ_0 \va_j)^\top, (\mQ_0 \vc_j)^\top, 0^{13}\bigr)^\top, \\
  \mV\valpha_i &= \bigl(0^{12}, (\mP_V \va_i)^\top, (\mP_V \vc_i)^\top, 0\bigr)^\top.
\end{align*}
% 共享零偏置 MLP 的单元 0–3 将 B 组复制到 C 组，4–7 保留注意力槽 12–15，单元 8 复制槽 8（即 c_{i,0}，第一轮后置为 1 充当第二轮时钟），单元 9、10 计算两个 ReLU 项并将下式写入读出槽 16。
In the shared zero-bias MLP ($\mW_1, \mW_2 \in \R^{17\times 17}$), units $0\dots 3$ copy $\vb_i \to \vc_i$, units $4\dots 7$ preserve slots $12\dots 15$, unit~$8$ copies slot~$8$ (the first coordinate $c_{i,0}$ of $\vc_i$, which becomes $1$ after loop~$1$ and acts as the loop-$2$ clock), and units $9, 10$ compute $\ReLU(u_{14} - u_{12})$ and $\ReLU(u_{14} - u_{12} - u_8)$, with $\mW_2$ writing readout slot~$16$ as
\begin{align*}
  \MoveEqLeft[1] \alpha_{n,16}^{(2)} = \tfrac{1}{2} u_8 - u_{15} + u_{13} \\
  &+ \ReLU(u_{14}{-}u_{12}) - \ReLU(u_{14}{-}u_{12}{-}u_8).
\end{align*}

% 第一轮 C 组为零，第二轮 A 组清零而 C 组接收 B 组，由此两轮注意力分数分别检索末个 0 和首个 1。
Because $\vc_i^{(0)} = \vzero$ in loop~1 and $(\va_i^{(1)}, \vc_i^{(1)}) = (\vzero, \vb_i^{(0)})$ in loop~2, the two-loop logits are
\begin{align*}
  L_{i,j}^{(1)} &= \frac{\ip{\mK_0 \va_i^{(0)}}{\mQ_0 \va_j^{(0)}}}{\sqrt{17}} = C(i j - x_i j^2), \\
  L_{i,j}^{(2)} &= -\frac{\ip{\mK_0 \vc_i^{(1)}}{\mQ_0 \vc_j^{(1)}}}{\sqrt{17}} = C(x_i j^2 - i j).
\end{align*}
% 因此第一轮将末个 0 的位置与比特写入槽 12、13，第二轮将首个 1 的位置与比特写入槽 14、15；末位置读出在容许误差 δ 内计算如下有序性判别式。
Loop~1 peaks at the largest $0$-index $i_0^*$ and writes $(i_0^*, x_{i_0^*})$ into slots $12, 13$. Loop~2 peaks at the smallest $1$-index $i_1^*$ and writes $(i_1^*, x_{i_1^*})$ into slots $14, 15$. At $j{=}n$ after loop~2, we have $u_8{=}1$, $(u_{12}, u_{13}) = (i_0^*, x_{i_0^*})$, and $(u_{14}, u_{15}) = (i_1^*, x_{i_1^*})$ up to softmax error $\delta$, evaluating
\begin{align}
  \MoveEqLeft[1] \score(\vx) \defeq \tfrac{1}{2} - x_{i_1^*} + x_{i_0^*} \nonumber\\
  &+ \ReLU(i_1^*{-}i_0^*) - \ReLU(i_1^*{-}i_0^*{-}1). \label{eq:ordered_disc}
\end{align}
% 误差 δ 在所有长度上统一小于 0.018。
The softmax error satisfies
\begin{equation*}
  \delta \;\le\;
  \begin{cases}
    0, & n = 1, \\
    (1 + e^4)^{-1} \approx 0.0180, & n = 2, \\
    (n{-}1)^2 e^{-2n} < 0.01, & n \ge 3,
  \end{cases}
\end{equation*}
so $\delta < 0.018 \le 0.1$ uniformly for all $n \ge 1$.
% 将有序性判别式分四种情形检查，每种情形下均与零保持严格间隔。
Checking the four input cases of \cref{eq:ordered_disc}:
\begin{itemize}[leftmargin=1.2em,itemsep=1pt,topsep=2pt]
  \item \emph{All-$0$}: $x_{i_0^*}{=}x_{i_1^*}{=}0$, $i_1^* \approx 1 \le n \approx i_0^* \implies \score(\vx) \approx +0.5$.
  \item \emph{All-$1$}: $x_{i_0^*}{=}x_{i_1^*}{=}1$, $i_1^* \approx 1 \le n \approx i_0^* \implies \score(\vx) \approx +0.5$.
  \item \emph{Ordered $0^k 1^{n-k}$}: $x_{i_0^*}{=}0$, $x_{i_1^*}{=}1$, $i_1^*{-}i_0^* = 1 \implies \score(\vx) \approx +0.5$.
  \item \emph{Unordered ($i_1^* < i_0^*$)}: $x_{i_0^*}{=}0$, $x_{i_1^*}{=}1$, $i_1^*{-}i_0^* \le -1 \implies \score(\vx) \approx -0.5$.
\end{itemize}
% 因而各长度的判别分数绝对值至少为 0.5−2δ>0.46，精确最小间隔出现在 n=4 且不低于 0.4996。
Hence $\abs{\score(\vx)} \ge 0.5 - 2\delta > 0.46 > 0.2$ for all $n \ge 1$, with exact minimum margin $\ge 0.4996$ at $n{=}4$.
\end{proof}

% 图示命题 1 的按子步时钟序列化多头过程（单层，H=2）。

% 可视化说明。
\paragraph{Visualization.}
% 图示了单层双头（H=2）情形下按循环时钟序列化注意力头的状态演化。
\Cref{fig:prop1_time_for_heads} illustrates the loop-clock schedule for one target layer~$\ell{+}1$ (mapping $\valpha^{(\ell)} \to \valpha^{(\ell+1)}$) with $H{=}2$ heads.
% 第 1 轮中，单个共享头在输入块 B_{\ell,1} 上计算第 1 个头并写入缓冲 A_1，同时 MLP 通过有符号 ReLU 对将 \alpha^{(\ell)} 前传至 B_{\ell,2} 并推进时钟 s_1 \to s_2。
In loop~1, the shared head evaluates head~$1$ on $B_{\ell,1}$ and stores $\vh^{(1)}$ in buffer $A_1$, while the MLP forwards $\valpha^{(\ell)}$ into $B_{\ell,2}$ via signed $\ReLU$ pairs and advances the clock $s_1 \to s_2$.
% 第 2 轮中，共享头在 B_{\ell,2} 上计算第 2 个头，随后 MLP 将保存的 A_1 与第 2 个头经 W_{O,\ell+1} 合并，并利用时钟位 s_2 提供的偏置执行目标 MLP，将 \alpha^{(\ell+1)} 写入下一层输入块 B_{\ell+1}。
In loop~2, the shared head evaluates head~$2$ on $B_{\ell,2}$, and the MLP merges $A_1$ with head~$2$ through $\mW_{O,\ell+1}$, applies the target layer MLP with biases supplied by $s_2$, and writes $\valpha^{(\ell+1)}$ into $B_{\ell+1}$.

% 定理 2 的证明：在两个循环步骤中折叠多个注意力头。
\subsection{Proof of \texorpdfstring{\cref{thm:head_folding}}{Theorem~2}}
\label{app:proof_head_folding}

\thmHeadFolding*
\begin{proof}
% 固定一个采用一般嵌入表的单层 H 头目标模型，位置从 0 编号，末位置为 n−1。
Let the target model in $\TF(1, H, d)$ have parameters $(\mQ_t,\allowbreak \mK_t,\allowbreak \mV_t,\allowbreak \mW_{O,t},\allowbreak \mW_{1,t},\allowbreak \vb_{1,t},\allowbreak \mW_{2,t},\allowbreak \vb_{2,t})$ and general embedding table $\mE_t(b, i, n)$ ($0$-indexed $i \in \{0,\dots,n{-}1\}$, final position $n{-}1$).

% 寄存器划分。
\paragraph{Register layout.}
% 将宽度为 D_fold=O(Hd+2^(2H)) 的两轮单头 LT 共享状态划分为互不重叠的长输入模式（n≥2H）与短输入模式（n<2H）两组寄存器。
We partition the shared state of $\LT(2, 1, D_{\mathrm{fold}})$ with $D_{\mathrm{fold}} = O(Hd + 2^{2H})$ into disjoint long-input and short-input registers:
\begin{itemize}[leftmargin=1.2em,itemsep=1pt,topsep=2pt]
  \item \emph{Long mode ($n \ge 2H$)}: stacked target projections $\mathrm{AK}, \mathrm{AQ}, \mathrm{AV}, \mathrm{Hrecv} \in \R^{Hd}$, per-head gates $G \in \R^H$, loop-2 keys and queries $(\mathrm{S2K}_i, \mathrm{S2Q}_i, \mathrm{S2K}, \mathrm{S2Q})$, saved embeddings $(\mathrm{orig}, \mathrm{esav}) \in \R^{2d}$, scaled contributions $(\mathrm{Cval}, \mathrm{Crecv}) \in \R^{2d}$, output $\mathrm{out} \in \R^d$, and clocks $(\mathrm{clk}_1, \mathrm{clk}_2)$.
  \item \emph{Short mode ($n < 2H$)}: integer code registers $(\mathrm{code\_in}, \mathrm{code\_recv})$, short clock $\mathrm{short}_1$, and lookup buffer $\mathrm{short\_val} \in \R^d$.
\end{itemize}

% 长输入模式：利用前 2H 个工作位置并行计算各头在两种末位假设下的输出，再在第二轮按真实末位汇总。
\paragraph{Long-input regime ($n \ge 2H$).}
% 在输入嵌入中设定门限 Gₙ=2Mₙ+1，权重矩阵不含长度相关大常数。
Inside the input embedding $\mE$ (keeping weights free of big-$M$ constants), set
{\smalldisplayfont
\begin{equation*}
  M_n \defeq \max_{h, b, i} \norm{\mV_{t,h} \mE_t(b,i,n)}_\infty, \qquad
  G_n \defeq 2M_n + 1.
\end{equation*}}
% 所有位置保存缩放后的目标键、目标值、原嵌入与第一轮时钟；前 2H 个工作位置 i=2h+b 放入头 h 对应末位假设 b 的查询与门限；非工作位置全部关闭门限；末位置按真实末位比特构造第二轮查询。
For every token $i \in \{0,\dots,n{-}1\}$ and $h \in \{0,\dots,H{-}1\}$, initialize
\begin{align*}
  \mathrm{AK}_h &= \sqrt{D_{\mathrm{fold}}/d}\,\mK_{t,h} \mE_t(x_i, i, n), \\
  \mathrm{AV}_h &= \mV_{t,h} \mE_t(x_i, i, n), \\
  \mathrm{orig} &= \mE_t(x_i, i, n), \qquad \mathrm{clk}_1 = 1.
\end{align*}
For the $2H$ worker positions $i = 2h + b$ ($b \in \{0,1\}$), store $\mQ_{t,h}\mE_t(b, n{-}1, n)$ in $\mathrm{AQ}_h$ (all other head slots zero) and set
\begin{align*}
  G_{h'} &=
  \begin{cases}
    0,   & h' = h, \\
    G_n, & h' \ne h,
  \end{cases}
  &
  \mathrm{S2K}_i &= (2b{-}1,\, 1).
\end{align*}
For non-workers $i \ge 2H$, set $G \equiv G_n$ and $\mathrm{S2K}_i = (0, -1)$. At token $n{-}1$, set
\begin{equation*}
  \mathrm{S2Q}_{n-1} = \gamma_n \sqrt{D_{\mathrm{fold}}}\,(2x_{n-1}{-}1,\, 1),
\end{equation*}
choosing $\gamma_n$ large relative to the target model's minimum strict decision margin on $\{0,1\}^n$.

% 第一轮，各工作位置计算对应目标头的输出，并经有符号 ReLU 门控只放行本头结果再预乘 H。
In loop~1, worker $i = 2h + b$ reproduces target head-$h$ logits and receives $\vh_{t,n-1}^{(h)}\big|_{x_{n-1}=b}$ in $\mathrm{Hrecv}_h$. Signed $\ReLU$ gating
\begin{equation*}
  \ReLU(u - G_{h'}) - \ReLU(-u - G_{h'})
\end{equation*}
passes \emph{only} head~$h$'s output (since $\abs{u} \le M_n < G_n$ zeroes every $h' \ne h$), writing $H \cdot \mW_{O,t}^{(h)} \vh_{t,n-1}^{(h)}\big|_{x_{n-1}=b}$ into $\mathrm{Cval}$ while forwarding $\mathrm{S2K}_i \to \mathrm{S2K}$, $\mathrm{S2Q}_i \to \mathrm{S2Q}$, $\mathrm{orig} \to \mathrm{esav}$, and $\mathrm{clk}_1 \to \mathrm{clk}_2$.

% 第二轮，末位置与各键的缩放内积区分匹配工作位置、错配工作位置与非工作位置，softmax 均匀平均匹配位置并抵消预乘因子 H。
In loop~2, token $n{-}1$'s attention logits against $\mathrm{S2K}$ satisfy
{\smalldisplayfont\thickmuskip=3mu\renewcommand{\arraystretch}{1.2}
\begin{equation*}
  \frac{\ip{\mathrm{S2K}_i}{\mathrm{S2Q}_{n-1}}}{\sqrt{D_{\mathrm{fold}}}} =
  \left\{\begin{array}{@{}l@{\;}l@{}}
    +2\gamma_n, & \text{matched worker } (b = x_{n-1}), \\
    0,          & \text{mismatched } (b \ne x_{n-1}), \\
    -\gamma_n,  & \text{non-worker } (i \ge 2H).
  \end{array}\right.
\end{equation*}}
Softmax therefore averages the $H$ matching $\mathrm{Cval}$ vectors with weight $1/H$, canceling the prefactor $H$ to recover
{\smalldisplayfont\medmuskip=2mu\thickmuskip=3mu
\begin{align*}
  \mathrm{Crecv} &= \sum_{h=0}^{H-1} \mW_{O,t}^{(h)} \vh_{t,n-1}^{(h)} + O(n e^{-\gamma_n}) \\
  &= \vh_{t,n-1} + O(n e^{-\gamma_n}).
\end{align*}}
% 随后利用第二轮时钟生成目标 MLP 偏置，把计算出的目标状态写入输出槽。
The target MLP then computes $\vbeta_{t,n-1}$ into $\mathrm{out}$ using $\mathrm{clk}_2$ for $(\vb_{1,t}, \vb_{2,t})$.

% 短输入模式：通过无碰撞整数编码与三 ReLU 帐篷查表直接计算目标输出。
\paragraph{Short-input regime ($n < 2H$).}
% 清空长输入槽，置短时钟为 1，并写入带长度和位权的整数编码，经第一轮均匀平均得到无碰撞编码 c(x)。
Zero all long-mode slots, set $\mathrm{short}_1 = 1$, and initialize
\begin{equation*}
  \mathrm{code\_in}(i) = n \cdot 2^{2H} + n \cdot 2^i x_i.
\end{equation*}
Loop-1 attention has zero logits and averages $\mathrm{code\_in}$ into the collision-free integer code
\begin{equation*}
  c(\vx) = n \cdot 2^{2H} + \sum_{i=0}^{n-1} 2^i x_i.
\end{equation*}
% 每个短串对应一个三 ReLU 单位帐篷，命中编码时写入目标输出，第二轮再经有符号 ReLU 对转发至最终输出槽；长输入模式及第二轮因 short₁=0 使所有短模式帐篷归零。
Each of the $2^{2H}{-}2$ short strings with code $c_0$ uses a $3$-$\ReLU$ unit tent
{\smalldisplayfont\medmuskip=1.5mu
\begin{equation*}
  \ReLU(c - (c_0{-}1)) - 2\ReLU(c - c_0) + \ReLU(c - (c_0{+}1))
\end{equation*}}
scaled by $\vbeta_{t,n-1}(\vx)$ to write into $\mathrm{short\_val}$, which loop~2 forwards to $\mathrm{out}$ via signed $\ReLU$ pairs. All short-mode tents vanish in long mode and in loop~2 because $\mathrm{short}_1 = 0$.
\end{proof}

% 定理 3 的证明：用对数增长的位置编码计算奇偶性。
\subsection{Proof of \texorpdfstring{\cref{thm:parity_log_pe}}{Theorem~3}}
\label{app:proof_parity_log_pe}

\thmParityLogPe*
\begin{proof}
% 令 S=∑xᵢ 为 1 的总数。从 1 开始编号，让 cⱼ 依次重复各正奇数，并定义首、次位置指示量。
Let $S \defeq \sum_{i=1}^n x_i$. For $1$-indexed position $j \in \{1,\dots,n\}$, define
\begin{align*}
  c_j &\defeq 2\ceil{j/2} - 1 = 2\floor{(j{-}1)/2} + 1, \\
  e_{1,j} &\defeq \ind{j{=}1}, \qquad
  e_{2,j} \defeq \ind{j{=}2},
\end{align*}
so $c_j \in \{1,1,3,3,\dots\}$ and $\ln c_j = O(\log j)$.
% 下面给出宽度 18 与宽度 19（完全去掉 1/j²）两个显式零偏置构造。
We give two explicit zero-bias constructions ($\mW_O = \mI_d$, $\vb_1 = \vb_2 = \vzero$, writing $0^k$ for $k$ trailing zeros): $\LT(2, 1, 18)$ with
\begin{equation*}
  \valpha_j^{(0)} = \big(1, x_j, e_{1,j}, e_{2,j}, \sqrt{18}\ln c_j, 1/j^2, 0^{12}\big)^\top,
\end{equation*}
and $\LT(2, 1, 19)$ (eliminating $1/j^2$ completely) with
\begin{equation*}
  \valpha_j^{(0)} = \big(1, x_j, e_{1,j}, e_{2,j}, \sqrt{19}\ln c_j, 0^{14}\big)^\top.
\end{equation*}

% 注意力配置与第一轮有理统计量。
\paragraph{Attention routing.}
% 键投影读取槽 2、查询投影读取槽 4，使第一轮分数为 e₁ᵢ ln cⱼ，归一化因子为 Zⱼ=n−1+cⱼ；第二轮清零槽 2、4 实现均匀平均。
Set $K_{0,2}{=}1$ and $Q_{0,4}{=}1$. The loop-1 logit is $L_{i,j}^{(1)} = e_{1,i}\ln c_j$, giving $\exp(L_{i,j}^{(1)}) = c_j$ for $i{=}1$ and $1$ otherwise, with partition function $Z_j = n{-}1{+}c_j$. In loop~2, slots $2$ and $4$ are zeroed so $L_{i,j}^{(2)} \equiv 0$ (uniform averaging).
% 值投影将槽 1,2,3 送至 6,7,8，在第一轮产生注意力输出（亦即对应残差坐标）(v₆,v₇,v₈)，并将槽 9..12 送至 14..17（d=19 另将槽 5 送至 18）。
The value matrix $\mV$ routes $1{\to}6$, $2{\to}7$, $3{\to}8$, producing loop-1 attention outputs (which equal residual coordinates $u_6, u_7, u_8$ since initial slots $6\dots 8$ are zero)
{\smalldisplayfont
\begin{equation}
  (v_6, v_7, v_8) = \frac{1}{Z_j}\Big((c_j{-}1)x_1 + S, c_j,\; \ind{n \ge 2}\Big),
  \label{eq:thm2b_step1}
\end{equation}}
and routes $9{\to}14$, $10{\to}15$, $11{\to}16$, $12{\to}17$ (plus $5{\to}18$ in $d{=}19$ to average $e_{1,j}/n \to 1/n^2$ in loop~2).

% 共享 MLP 帐篷检测器与读出分支。
\paragraph{Shared MLP and readout.}
% 定义帐篷辅助函数 T(u;h)，并由隐藏单元 0–10 实现第一轮检测器。
For $h \ge 0$, define the $3$-$\ReLU$ tent
\begin{align*}
  \mathrm{T}(u; h)
  &\defeq \ReLU(u{+}h) - 2\ReLU(u) \\
  &\quad + \ReLU(u{-}h) = \max(0,\, h - \abs{u}).
\end{align*}
Hidden units $0\dots 10$ implement the loop-1 detectors:
\begin{itemize}[leftmargin=1.2em,itemsep=1pt,topsep=2pt]
  \item \emph{Units $0\dots 2$ ($j{=}1$)}: $\mathrm{T}(v_6{-}v_7;\, v_7)$ gated by $-2(1{-}e_{1,j}) \to$ slots $9, 10$.
  \item \emph{Units $3\dots 5$ ($j{\ge}2, b{=}0$)}: $\mathrm{T}(v_6{-}v_7;\, v_8)$ gated by $-2e_{1,j} \to$ slot~$9$.
  \item \emph{Units $6\dots 8$ ($j{\ge}2, b{=}1$)}: $\mathrm{T}(v_6{-}2v_7{+}v_8;\, v_8)$ gated by $-2e_{1,j} \to$ slot~$10$.
  \item \emph{Units $9, 10$}: $\ReLU(x_j{+}e_{1,j}{-}1) = x_1 e_{1,j} \to$ slot~$11$ and $\ReLU(e_{1,j}) \to$ slot~$12$.
\end{itemize}
% 阈值项 −0.01/n² 在 d=18 中直接复制 1/j²，在 d=19 中通过两轮均匀平均生成；第二轮单元 12–13 选出对应首比特的分支写入读出槽 13。
For the $-0.01/n^2$ threshold term, in $d{=}18$ unit~11 copies $u_5 = 1/j^2$ to slot~$5$ and adds $-0.01 u_5$ into slot~$13$. In $d{=}19$, unit~11 computes $\ReLU(v_7 + e_{1,j} - 1) = e_{1,j}/n \to \text{slot }5$ (since $v_7(1){=}1/n$ and $v_7(j) < 1$ for $j \ge 2$), loop~2 averages slot~$5$ into slot~$18 = 1/n^2$, and unit~14 writes $-0.01 u_{18}$ into slot~$13$. Loop-2 readout units $12, 13$ add the branch selector into slot~$13$:
\begin{equation*}
  \ReLU(0.1 u_{14} - u_{16}) + \ReLU(0.1 u_{15} - u_{17} + u_{16}).
\end{equation*}

% 对所有长度 n≥1 验证判别间隔。
\paragraph{Margin verification.}
% 若 S 为偶数，有效分支全部帐篷取零；若 S=1，首位置触发贡献 1/n²；若 S≥3 为奇数，两分支均化为 (S−cⱼ)/Zⱼ 并在 cⱼ=S 处触发。
When $S$ is even, every active-branch tent vanishes identically, giving $\alpha_{n,13}^{(2)} = -0.01/n^2 < 0$. When $S{=}1$, token $j{=}1$ fires with height $1/n$, contributing $1/n^2$ to the active branch average $A_{x_1}$. When $S \ge 3$ is odd (so $n \ge 3$), for every $j \ge 2$ we have $v_8(j) = 1/Z_j$ and
{\smalldisplayfont\medmuskip=2mu\thickmuskip=3mu
\begin{align*}
  x_1{=}0:\ & v_6(j) - v_7(j) = \frac{S - c_j}{Z_j}, \\
  x_1{=}1:\ & v_6(j) - 2v_7(j) + v_8(j)
    = \tfrac{c_j{-}1{+}S{-}2c_j{+}1}{Z_j} = \frac{S - c_j}{Z_j}.
\end{align*}}
% 因而对任意首比特，至少存在一个 j≥2 使 cⱼ=S 且 Zⱼ<2n，确保有效分支最终读出严格不低于 1/(25n²)，而错误分支被 ReLU 完全抑制。
For both $x_1 \in \{0,1\}$, at least one $j \in \{2,\dots,n\}$ satisfies $c_j = S$ with $Z_j = n{-}1{+}S < 2n$, contributing $> 1/(2n^2)$ to $A_{x_1}$. Subtracting the threshold gives
\begin{equation*}
  \alpha_{n,13}^{(2)} \;\ge\; 0.1 \cdot \frac{1}{2n^2} - \frac{1}{100n^2} \;=\; \frac{1}{25n^2} \;>\; 0.
\end{equation*}
Meanwhile, every tent output is at most $1/Z_j \le 1/n$, so the inactive branch satisfies $A_{1-x_1} \le 1/n$ and $0.1 A_{1-x_1} - 1/n < 0$, which $\ReLU$ zeroes identically.
\end{proof}

% 命题 2 的证明：两种奇偶性消融构造。
\subsection{Proof of \texorpdfstring{\cref{prop:parity_ablations}}{Proposition~2}}
\label{app:proof_parity_ablations}

\propParityAblations*
\begin{proof}
% 令 S=∑xᵢ，下面分别给出两个宽度 d=9 的显式模型。
Let $S \defeq \sum_{i=1}^n x_i$. We construct both explicit $d{=}9$ models.

% 仅使用注意力的两轮单头模型。
\paragraph{Attention-only loop: $\LT^{\mathrm{attn}}(2, 1, 9)$.}
% 取 d=9（√d=3），令 μₙ 为交替符号之和除以 n²，并按下式初始化状态与无 MLP 共享投影。
With $d{=}9$ ($\sqrt{d}{=}3$) and $\mu_n \defeq \frac{1}{n^2}\sum_{i=1}^n (-1)^i$, initialize
{\smalldisplayfont
\begin{equation*}
  \valpha_i^{(0)} = \big(1,\, x_i,\, 72ni,\, -36i^2,\, (-1)^i/n,\,
  \tfrac{1}{2n},\, 0,\, 0,\, -\mu_n\big)^\top,
\end{equation*}}
and define the shared attention projections without intermediate MLP ($\valpha^{(t)} = \valpha^{(t-1)} + \vh^{(t)}$) by
\begin{align*}
  \mK\valpha_i &= \bigl(\alpha_{i,2},\, \alpha_{i,3},\, 0^7\bigr)^\top, \\
  \mQ\valpha_j &= \bigl(\alpha_{j,6},\, \alpha_{j,7},\, 0^7\bigr)^\top, \\
  \mV\valpha_i &= \bigl(0^6,\, \alpha_{i,1},\, \alpha_{i,0},\, \alpha_{i,4}\bigr)^\top.
\end{align*}
% 第一轮槽 6、7 均为零，注意力均匀，写入 S/n、1 与 0；第二轮的分数以位置 i=S 为峰值。
In loop~1, slots $6$ and $7$ are zero so attention is uniform, yielding
{\smalldisplayfont
\begin{equation*}
  \alpha_{n,6}^{(1)} = \bar{x} = S/n, \quad \alpha_{n,7}^{(1)} = 1, \quad
  \alpha_{n,8}^{(1)} = -\mu_n + \mu_n = 0.
\end{equation*}}
In loop~2, the attention logits evaluate to
\begin{equation*}
  L_{i,n}^{(2)} = 24 n i \left(\frac{S}{n}\right) - 12 i^2 = 12 S^2 - 12(i - S)^2.
\end{equation*}
% 当 S≥1 时注意力集中在 i=S 读出 (−1)^S/n；当 S=0 时集中在 i=1 读出 −1/n，经固定权重的 1-ReLU 读出校正后间隔至少为 0.9999/n。
For $S \ge 1$, attention concentrates on $i{=}S$ (weight $\ge 1 - n e^{-12}$), writing $\approx (-1)^S/n$ into slot~$8$ while slot~$6$ stays $\ge 1/n$. For $S{=}0$, attention peaks at $i{=}1$ (writing $-1/n$ into slot~$8$) while slot~$6$ stays $0$. The constant-weight $1$-$\ReLU$ readout
\begin{equation*}
  -\Big(\alpha_{n,8}^{(2)} + 4\ReLU\big(\alpha_{n,5}^{(2)} - \alpha_{n,6}^{(2)}\big)\Big)
\end{equation*}
adds $+2/n$ only at $S{=}0$, yielding score $\approx +1/n$ for odd $S$ and $\approx -1/n$ for even $S$ (margin $\ge 0.9999/n$).

% 使用有界位置编码和均匀注意力的两轮单头模型。
\paragraph{Uniform attention with bounded PE: $\LT(2, 1, 9)$.}
% 初始化有界嵌入，满足无穷范数不超过 1；设 Q=K=0 实现均匀平均，V 汇总槽 0、7 与 −8 至槽 6，零偏置 W₁ 定义四个 ReLU 单元。
Initialize (satisfying $\norm{\mE}_\infty \le 1$)
\begin{multline*}
  \valpha_j^{(0)} = \big(x_j,\, j/n,\, \ind{j{<}n,\, j\text{ odd}},\\
  \ind{j{<}n,\, j\text{ even}},\, \ind{j{=}n},\, \tfrac{1}{2n^2},\, 0,\, 0,\, 0\big)^\top.
\end{multline*}
Set $\mQ = \mK = \vzero$ (uniform averaging) and $V_{6,0}{=}1$, $V_{6,7}{=}1$, $V_{6,8}{=}-1$. With $\vb_1{=}\vb_2{=}\vzero$, let $\mW_1$ define four $\ReLU$ units:
\begin{align*}
  r_0 &= \ReLU(u_6{-}u_1{-}2u_2{-}2u_4) && (\text{even } j{<}n), \\
  r_1 &= \ReLU(u_6{-}u_1{-}2u_3{-}2u_4) && (\text{odd } j{<}n), \\
  r_2 &= \ReLU(u_6{-}2u_2{-}2u_3)       && (j{=}n), \\
  r_3 &= \ReLU(u_5),
\end{align*}
% 第二层将 r₃、2r₀+r₂ 与 2r₁ 分别写入槽 5、7、8。
and let $\mW_2$ route $r_3 \to 5$, $2r_0 + r_2 \to 7$, and $2r_1 \to 8$.
% 第一轮写入均值 S/n，由整数三角波恒等式在第二轮平均后经 MLP 写入槽 7 与槽 8 并给出精确的奇偶读出。
In loop~1, uniform averaging writes $\bar{x} = S/n$ into slot~$6$. By the triangle-wave identity for every integer $S \in \{0,\dots,n\}$,
\begin{align*}
  \frac{S \bmod 2}{n}
  &= \ReLU(\bar{x}) + 2\!\!\sum_{\substack{1 \le j < n \\ j\text{ even}}}\!\!\ReLU\!\Big(\bar{x} - \frac{j}{n}\Big) \\
  &\quad - 2\!\!\sum_{\substack{1 \le j < n \\ j\text{ odd}}}\!\!\ReLU\!\Big(\bar{x} - \frac{j}{n}\Big).
\end{align*}
Loop~2 uniformly averages slot~$7$ minus slot~$8$ into slot~$6$, giving $u_6 = (S \bmod 2)/n^2 \ge 0$ while slots $0\dots 4$ were zeroed in loop~$1$. Thus $r_0 = r_1 = r_2 = u_6$ (writing $3u_6$ into slot~$7$ and $2u_6$ into slot~$8$, so $\alpha_{n,7}^{(2)} - \alpha_{n,8}^{(2)} = u_6$) and $r_3 = 1/(2n^2)$ into slot~$5$, giving the linear readout
\begin{equation*}
  \alpha_{n,7}^{(2)} - \alpha_{n,8}^{(2)} - \alpha_{n,5}^{(2)}
  = \frac{(S \bmod 2) - 1/2}{n^2}
  = \pm\frac{1}{2n^2}
\end{equation*}
identically for all $n \ge 1$.
\end{proof}

% 命题 3 的证明：冻结 KV 下的有序性与奇偶性构造。
\subsection{Proof of \texorpdfstring{\cref{prop:qlt_positive}}{Proposition~3}}
\label{app:proof_qlt_positive}

\propQltPositive*
\begin{proof}
% 下面给出两个两轮单头、零偏置的 FLT 构造。
We construct both zero-bias $\FLT(2, 1)$ models explicitly.

% 用宽度 12 的 FLT 计算 ORDERED。
\paragraph{$\FLT(2, 1, 12)$ for $\ORDERED_n$.}
% 取 C=2，前四个初始坐标为 (1,i,i²,xᵢ)，定义作用于前四槽和前六槽的非零投影块。
Initialize $\valpha_i^{(0)} = (1, i, i^2, x_i, 0^8)^\top \in \R^{12}$ with $C{=}2$. Define the nonzero projection blocks on slots $0\dots 3$ (for $\mK, \mV$) and slots $0\dots 5$ (for $\mQ$):
{\smalldisplayfont\setlength{\arraycolsep}{3pt}
\begin{gather*}
  \mK_{\mathrm{blk}} = C\sqrt{12}\!\begin{pmatrix}
    0 & 1 & 0 & 0 \\
    0 & 0 & 0 & -1 \\
    0 & -1 & 0 & 0 \\
    0 & 0 & 0 & 1
  \end{pmatrix}\!,\quad
  \mV_{\mathrm{blk}} = \begin{pmatrix}
    0 & 1 & 0 & 0 \\
    0 & 0 & 0 & 1
  \end{pmatrix}\!, \\
  \mQ_{\mathrm{blk}} = \begin{pmatrix}
    0 & 1 & 0 & 0 & 0 & 0 \\
    0 & 0 & 1 & 0 & 0 & 0 \\
    0 & 0 & 0 & 0 & 1 & 0 \\
    0 & 0 & 0 & 0 & 0 & 1
  \end{pmatrix}\!,
\end{gather*}}
% 由此得到补零的冻结键、查询和值向量。
giving frozen keys, query map, and frozen values
\begin{align*}
  \vk_i &= \big(\mK_{\mathrm{blk}}\valpha_{i,0:4}^{(0)};\, 0^8\big), \\
  \mQ\vq &= \big(\mQ_{\mathrm{blk}}\vq_{0:6};\, 0^8\big), \\
  \vv_i &= \big(0^6;\, \mV_{\mathrm{blk}}\valpha_{i,0:4}^{(0)};\, 0^4\big) = \big(0^6, i, x_i, 0^4\big)^\top.
\end{align*}
% 共享 MLP 在第一轮后将槽 (1,2)→(4,5)、0→8、(6,7)→(9,10) 并清空前四槽；由此两轮查询的注意力分数分别检索末个 0 与首个 1。
The shared MLP routes slots $(1,2)\to(4,5)$, $0\to 8$, and $(6,7)\to(9,10)$ while zeroing slots $0\dots 3$. Starting from $\vq^{(0)} = \valpha_n^{(0)}$, the two-loop queries and logits against frozen key $\vk_i$ are
\begin{alignat*}{2}
  \mQ\vq^{(0)} &= (n,n^2,0,0,0^8)^\top, &\enskip
  L_{i,n}^{(1)} &= C(in{-}x_i n^2), \\
  \mQ\vq^{(1)} &= (0,0,n,n^2,0^8)^\top, &\enskip
  L_{i,n}^{(2)} &= C(x_i n^2{-}in).
\end{alignat*}
% 第一轮检索 (i₀*,x_{i₀*}) 并在 MLP 中移入槽 9,10；第二轮检索 (i₁*,x_{i₁*}) 写入槽 6,7，并经单元 5–8 计算有序性判别式写入槽 11。
Loop~1 retrieves $(i_0^*, x_{i_0^*})$ into slots $6, 7$ (forwarded to $9, 10$), and loop~2 retrieves $(i_1^*, x_{i_1^*})$ into slots $6, 7$, after which units $5\dots 8$ evaluate \cref{eq:ordered_disc} into slot~$11$ with constant margin $\ge 0.4996$.

% 用宽度 14 的 FLT 计算 PARITY。
\paragraph{$\FLT(2, 1, 14)$ for $\PARITY_n$.}
% 令 S=∑xᵢ、S′=S−xₙ，将位置重编号为 kᵢ=i−1，初始化状态并定义共享冻结键、查询和值投影。
Let $S \defeq \sum_{i=1}^n x_i$ and $S' \defeq S - x_n$. For $0$-indexed position $k_i = i{-}1 \in \{0,\dots,n{-}1\}$, initialize
\begin{multline*}
  \valpha_i^{(0)} = \big(x_i,\, \ind{i{=}n},\, 24 n k_i \sqrt{14},\\
  -12 k_i^2 \sqrt{14},\, (-1)^{k_i},\, 1,\, 0^8\big)^\top \in \R^{14},
\end{multline*}
and define the shared projections by
\begin{align*}
  \vk_i &= \sqrt{14}\,\bigl(24 n k_i,\, -12 k_i^2,\, 0^{12}\bigr)^\top, \\
  \mQ\vq &= \bigl(q_8,\, q_9,\, 0^{12}\bigr)^\top, \\
  \vv_i &= \bigl(0^6,\, x_i,\, \ind{i{=}n},\, 0^2,\, (-1)^{k_i},\, 0^3\bigr)^\top.
\end{align*}
% 第一轮查询的槽 8、9 为零，均匀注意力读出 S/n 和 1/n，MLP 用 ReLU(u₇+xₙ−1)=xₙ/n 扣除末位贡献得到前缀和均值 S′/n 并写入槽 8。
In loop~1, $q_8^{(0)} = q_9^{(0)} = 0$, so frozen attention is uniform and returns $u_6 = S/n$ and $u_7 = 1/n$. Using $\ReLU(u_7 + x_n - 1) = x_n/n$ (unit~$1$, since $u_0 = x_n \in \{0,1\}$ and $u_5 = 1$) and clearing slot~$5$, the MLP sets
\begin{align*}
  q_8^{(1)} &= u_6 - \frac{x_n}{n} = \frac{S - x_n}{n} = \frac{S'}{n}, \\
  q_9^{(1)} &= 1, \qquad
  q_{11}^{(1)} = x_n.
\end{align*}
% 第二轮对冻结键 i 的分数在 kᵢ=S′ 处达到唯一峰值，读出 (−1)^S′ 后经四个 ReLU 单元与末位比特做异或，在所有 n≥1 上取得 ≥0.99997 的常数间隔。
In loop~2, the logit against frozen key $i$ is
{\smalldisplayfont
\begin{equation*}
  L_{i,n}^{(2)} = 24 n k_i (S'/n) - 12 k_i^2 = 12 (S')^2 - 12(k_i - S')^2,
\end{equation*}}
which peaks uniquely at $k_i = S' \in \{0,\dots,n{-}1\}$ and retrieves $u_{10} \approx (-1)^{S'}$. Four $\ReLU$ units (units $4\dots 7$) compute the exact XOR $(-1)^{S'}(2x_n - 1)$ into slot~$13$, yielding constant margin $\ge 0.99997$ for all $n \ge 1$.
\end{proof}

% 引理 1 的证明：冻结 KV 的普适通信瓶颈（交替持有协议）。
\subsection{Proof of \texorpdfstring{\cref{lem:comm_bottleneck}}{Lemma~1}}
\label{app:proof_comm_bottleneck}

\lemCommBottleneck*
\begin{proof}
% 初始嵌入只依赖各自持有的数据，因此双方无须通信即可分别得到自己所有词元的冻结键和值。
Because each token's initial embedding $\valpha_i^{(0)}$ depends only on its owner's input, Alice ($A$) locally computes $\{(\vk_i^{(h)}, \vv_i^{(h)})\}_{i \in A}$ and Bob ($B$) locally computes $\{(\vk_i^{(h)}, \vv_i^{(h)})\}_{i \in B}$ without communication.

% 对 t=0,…,T 归纳，保持如下交替持有不变式：发送 t 条消息后，t 为偶由 Alice 持有查询，t 为奇由 Bob 持有。
We simulate any model in $\FLT_p(T, H, d)$ (\cref{sec:finite_precision}) by induction on $t = 0, 1, \dots, T$, maintaining the invariant that after $t$ messages, Alice holds $\vq^{(t)}$ if $t$ is even and Bob holds $\vq^{(t)}$ if $t$ is odd.
% 初始时未发送消息，Alice 持有末位置的初始查询。
At $t{=}0$, Alice owns token~$n$ and holds $\vq^{(0)} = \valpha_n^{(0)}$ with zero messages sent.
% 第 t 到 t+1 轮通信：当前持有者 P 计算本地量化统计量并与查询合并成一条 O(Hdp) 位消息发给对方，对方合并后精确算出下一查询状态。
For round $t \to t{+}1$, let $P \in \{A, B\}$ be the holder of $\vq^{(t)}$ and $\bar{P}$ the other party. Party $P$ locally computes $M_P^{(h)}(\vq^{(t)})$ for all $h \in [H]$ and sends the single $O(Hdp)$-bit message
\begin{equation*}
  \mathsf{msg}_{t+1} = \Big(\vq^{(t)},\; \big(M_P^{(h)}(\vq^{(t)})\big)_{h=1}^H\Big)
\end{equation*}
to $\bar{P}$. Party $\bar{P}$ locally computes $M_{\bar{P}}^{(h)}(\vq^{(t)})$, merges both halves order-independently via
\begin{equation*}
  M_{[n]}^{(h)}(\vq^{(t)}) = M_P^{(h)}(\vq^{(t)}) + M_{\bar{P}}^{(h)}(\vq^{(t)}),
\end{equation*}
and applies the deterministic division and MLP \cref{eq:mlp} to obtain the exact next query state $\vq^{(t+1)}$.

% T 轮后恰好交换 T 条由 Alice 先发的交替消息，总计 O(THdp) 位，最终持有者输出读出矩阵的最大得分标签。
After $T$ loops, exactly $T$ alternating messages have been exchanged (Alice speaking first), each of $O(Hdp)$ bits ($O(THdp)$ bits in total), and the final holder outputs $\argmax(\mW \vq^{(T)})$.
\end{proof}

% 与空间复杂度界的对比。
\paragraph{Comparison with space bounds.}
% Zhang 将只读输入上的压缩循环归约到确定性空间模拟 DSPACE(O(sdp+log n+log T))，从而在 P⊈DSPACE(polylog n) 假设下于 P 完全问题上将其与思维链分开。
\citet{zhang2026chain} simulates compressed loops over a read-only input in deterministic space $\textup{\textsf{DSPACE}}(O(sdp + \log n + \log T))$. Under $\textup{\textsf{P}} \not\subseteq \textup{\textsf{DSPACE}}(\mathrm{polylog}\,n)$, this separates small-state loops from polynomial-length chain of thought on $\textup{\textsf{P}}$-complete problems.
% 在这一空间界中，循环轮数 T 仅占用 O(log T) 位计数器，因此对本身只需 O(log n) 空间的任务（如单链 PC 与 DISJ）不给出轮数限制。
Because the loop count~$T$ enters that space bound only through an $O(\log T)$-bit counter, it does not restrict~$T$ on tasks already solvable in $O(\log n)$ space, such as single-chain $\PC_{k,m}$ and $\DISJ_m$.
% 引理 1 转而限制冻结 KV 缓存的跨划分交互轮数与总带宽，从而无需复杂度假设即可得到关于 T 的下界（定理 4、定理 6）和严格循环层级（推论 2）。
\Cref{lem:comm_bottleneck} instead bounds cross-partition rounds and total bandwidth for a frozen KV cache. This gives unconditional lower bounds on~$T$ (\cref{thm:pc_lower,thm:disj}) and a strict loop hierarchy (\cref{cor:qlt_hierarchy}).

% 定理 4 的证明：指针追踪的冻结 KV 轮数下界。
\subsection{Proof of \texorpdfstring{\cref{thm:pc_lower}}{Theorem~4}}
\label{app:proof_pc_lower}

\thmPcLower*
\begin{proof}
% 将 PC(k,m) 的 (k+1)m+1 个词元按奇偶层交替分给 Alice 与 Bob。
Partition the $n = (k{+}1)m + 1$ tokens of $\PC_{k,m}$ between Alice and Bob:
\begin{itemize}[leftmargin=1.2em,itemsep=1pt,topsep=2pt]
  \item \emph{Alice ($A$)}: all even-layer edge tokens ($\ell \in \{2, 4, \dots\} \cap [k]$), all $m$ input-independent sink tokens (layer~$k$), and query token~$n$ holding $(0, u_0)$.
  \item \emph{Bob ($B$)}: all odd-layer edge tokens ($\ell \in \{1, 3, \dots\} \cap [k]$).
\end{itemize}
% 每个词元的初始嵌入仅依赖其持有者的输入，因此可直接应用引理 1，再结合 Nisan-Wigderson 通信下界即得 T≥k。
Because each token's initial embedding depends only on its owner's input, \cref{lem:comm_bottleneck} yields an Alice-first $T$-round two-party protocol solving $\PC_{k,m}$ in $O(THdp)$ bits. By \citet{nisan1993rounds}, any $r$-round Alice-first protocol with $r \le k{-}1$ requires $\Omega(m/k^2 - k \log m)$ bits. Hence
\begin{equation*}
  T H d p = o\!\big(m/k^2 - k \log m\big) \implies T \ge k. \qedhere
\end{equation*}
\end{proof}

% 定理 5 的证明：冻结 KV 与标准循环共用的指针追踪上界。
\subsection{Proof of \texorpdfstring{\cref{thm:pc_upper}}{Theorem~5}}
\label{app:proof_pc_upper}

\thmPcUpper*
\begin{proof}
% 下面构造同一组宽度 9、单头的共享参数，同时适用于 FLT 与 LT。
We construct a unified constant-width, single-head parameter set valid for both $\FLT_p$ and $\LT_p$.

% 状态编码与按角色初始化。
\paragraph{State encoding and initialization.}
% 给每个顶点 (r,u) 指派从 0 至 N_id−1 的唯一整数编号 rm+u，并选取满足误差预算的缩放因子 γ=Θ(√log(km))。
Assign each vertex $(r, u) \in \{0,\dots,k\}\times\{0,\dots,m{-}1\}$ the unique integer \mathterm{\mnemonic{v}ertex \mnemonic{ID}} $\vid(r,u) = r m + u \in \{0,\dots,N_{\mathrm{id}}{-}1\}$, where $N_{\mathrm{id}} \defeq (k{+}1)m$. Let $T_{\LT} \defeq \ceil{\log_2(k{+}1)}$ and choose integer scale $\gamma = \Theta(\sqrt{\log(km)})$ satisfying
\begin{equation}
  6(T_{\LT} + 1)\, n\, \gamma^2 N_{\mathrm{id}}^2\, e^{-\gamma^2 / 2} \;\le\; 0.01.
  \label{eq:gamma_budget}
\end{equation}
% 每个词元保存如下九维状态，包括源编号、当前目标及其平方项、目标奇偶位和三个临时槽。
Every token $i \in [n]$ maintains a $9$-dimensional state
\begin{equation*}
  \valpha_i^{(t)} = \big(1, \gamma s_i, \gamma^2 s_i^2, \gamma y_i^{(t)}, \gamma^2 (y_i^{(t)})^2, b_i^{(t)}, 0^3\big)^\top,
\end{equation*}
% 按边词元、终点词元和查询词元三种角色分别初始化。
initialized by token role as follows:
\begin{itemize}[leftmargin=1.2em,itemsep=1pt,topsep=2pt]
  \item \emph{Edge tokens ($\ell \in [k],\, u \in \{0,\dots,m{-}1\}$)}: $s_i = \vid(\ell{-}1, u)$, $y_i^{(0)} = \vid(\ell, f_\ell(u))$, $b_i^{(0)} = f_\ell(u) \bmod 2$.
  \item \emph{Sink tokens ($u \in \{0,\dots,m{-}1\}$)}: $s_i = y_i^{(0)} = \vid(k, u)$, $b_i^{(0)} = u \bmod 2$.
  \item \emph{Query token ($i{=}n$)}: sentinel $s_n = N_{\mathrm{id}}$, $y_n^{(0)} = \vid(0, u_0) = u_0$, $b_n^{(0)} = u_0 \bmod 2$.
\end{itemize}

% 共享权重与理想跳步动力学。
\paragraph{Shared weights and ideal dynamics.}
% 使用与 k,m 无关的单头、宽度 9 零偏置共享权重，其中二次匹配块 M 生成负平方距离注意力分数。
Set constant shared weights ($H{=}1, d{=}9$, independent of $k, m$) with $\mW_O = \mW_2 = \mI_9$ and $\vb_1 = \vb_2 = \vzero$. Using the $3\times 3$ quadratic-matching block
\begin{equation*}
  \mM = \begin{pmatrix} 0 & 0 & -1 \\ 0 & 2 & 0 \\ -1 & 0 & 0 \end{pmatrix}\!,
\end{equation*}
define the attention projections by
\begin{align*}
  \mK\valpha_i &= \big(3\mM\valpha_{i,0:3};\, 0^6\big), \\
  \mQ\valpha_j &= \big(\alpha_{j,0},\, \alpha_{j,3},\, \alpha_{j,4},\, 0^6\big)^\top, \\
  \mV\valpha_i &= \big(0^6;\, \valpha_{i,3:6}\big).
\end{align*}
% 由此在第 t 轮得到精确负平方距离分数，值投影将所匹配词元的目标三槽写入临时槽 6–8。
This produces the exact quadratic-distance logit in loop~$t$
{\smalldisplayfont
\begin{equation*}
  L_{i,j}^{(t)} = \frac{\ip{\mK\valpha_i^{(t-1)}}{\mQ\valpha_j^{(t-1)}}}{\sqrt{9}} = -\gamma^2\big(s_i - y_j^{(t-1)}\big)^2,
\end{equation*}}
while $\mV$ writes the matched token's $(y, y^2, b)$ into slots $6\dots 8$.
% W₁ 保留源三槽并将临时槽 6–8 移至目标槽 3–5、清空 6–8；所有保留坐标非负，故 ReLU 为恒等映射。
Let $\mW_1$ route slots $(0,1,2, 6,7,8) \to (0,1,2, 3,4,5)$ and zero slots $6,7,8$ (since all retained entries are nonnegative, $\ReLU$ acts as the identity). Define the readout matrix $\mW \in \R^{3\times 9}$ over $\Vocab = \{0,1,\perp\}$ by
\begin{align*}
  (\mW\valpha_n)_1 &= \alpha_{n,5} - \tfrac{1}{2}\alpha_{n,0}, \\
  (\mW\valpha_n)_0 &= \tfrac{1}{2}\alpha_{n,0} - \alpha_{n,5}, \\
  (\mW\valpha_n)_\perp &= -10\alpha_{n,0}.
\end{align*}

% 理想匹配下，每个合法顶点指针都唯一匹配其源词元；FLT 每轮前进 1 层共需 k 轮，LT 通过边倍增在 ⌈log₂(k+1)⌉ 轮到达终点。
Whenever $y_j^{(t-1)} = \vid(r, u)$ is a valid vertex ID, there is a unique matching token $i^*$ with $s_{i^*} = y_j^{(t-1)}$, while every $i \ne i^*$ satisfies $\abs{s_i - s_{i^*}} \ge 1$. Under ideal exact matching, $\FLT_p(k, 1, 9)$ keeps $1$-hop context pointers so the query advances $0 \to 1 \to \dots \to k$ and halts idempotently at the sink for $T > k$. In $\LT_p(\ceil{\log_2(k{+}1)}, 1, 9)$, every edge token doubles its jump span from $2^{t-1}$ to $2^t$ at loop~$t$ (clamped at layer~$k$), so the query reaches layer
\begin{equation*}
  \min\!\Big(k,\; \sum_{s=1}^t 2^{s-1}\Big) = \min\!\big(k,\; 2^t - 1\big),
\end{equation*}
giving $T = \ceil{\log_2(k{+}1)}$ and idempotent halting for larger~$T$.

% 定点量化与误差传播界。
\paragraph{Fixed-point quantization and error analysis.}
% 不依赖浮点下溢，将坐标量化到 2^(−Fₛ)ℤ，权重取 2^Fₑ 倍指数的最近整数；累加器所有标量仅需 O(log(km)) 位。
Without relying on underflow, quantize coordinates to $2^{-F_s}\Z$ and weights to $w_i = \mathrm{round}(2^{F_e} \exp(L_{i,j})) \in [0, 2^{F_e+1}] \cap \Z$, with bit budgets
\begin{align*}
  I_s &= \ceil{\log_2(\gamma^2 N_{\mathrm{id}}^2 + 2)} + 2, \\
  F_s &= \ceil{\log_2\!\big(256(T_{\LT}{+}1)\gamma^2 N_{\mathrm{id}}^2 + 16\big)}, \\
  F_e &= \ceil{\log_2\!\big(256(T_{\LT}{+}1)\, n\, \gamma^2 N_{\mathrm{id}}^2 + 16\big)}.
\end{align*}
Each subset $S \subseteq [n]$ yields the exact integer pair
\begin{equation*}
  M_S(\vq) = \Big(\sum_{i \in S} w_i \vv_i,\; \sum_{i \in S} w_i\Big) \in \Z^9 \times \Z_{\ge 0},
\end{equation*}
whose every scalar fits in
{\smalldisplayfont
\begin{equation*}
  p_{\mathrm{acc}} = \ceil{\log_2(n{+}1)} + I_s + F_s + F_e + 4 = O(\log(km))
\end{equation*}}
bits under exact integer addition and nearest-even rounded division.

% 定义第 t 轮后目标三槽的加权最大扰动 εₜ 与单轮预算 δ₀。
Define the weighted perturbation after $t$ loops and the per-loop budget by
{\smalldisplayfont\thickmuskip=3mu
\begin{align*}
  \varepsilon_t &\defeq \max_{j \in [n]} \max\bigl\{
    \gamma N_{\mathrm{id}}\lvert\Delta(\gamma y_j^{(t)})\rvert,
    \lvert\Delta(\gamma^2 (y_j^{(t)})^2)\rvert, \lvert\Delta b_j^{(t)}\rvert\bigr\}, \\
  \delta_0 &\defeq \frac{0.004}{T_{\LT} + 1}.
\end{align*}}
% 记第 3、4 槽误差分别为 e_{3,j}, e_{4,j}；由于源坐标始终保持精确整数（零误差），任意查询误差 εₜ₋₁ 引起的注意力分数偏移不超过 3εₜ₋₁。
Write $e_{3,j} \defeq \Delta(\gamma y_j^{(t-1)})$ and $e_{4,j} \defeq \Delta(\gamma^2 (y_j^{(t-1)})^2)$. Because source slots $(1, \gamma s_i, \gamma^2 s_i^2)$ stay exact integers (zero error), any query error $\varepsilon_{t-1}$ perturbs each logit $L_{i,j}^{(t)}$ by at most
\begin{equation*}
  \abs{2\gamma s_i e_{3,j} - e_{4,j}}
  \le 2\gamma N_{\mathrm{id}}\abs{e_{3,j}} + \abs{e_{4,j}}
  \le 3\varepsilon_{t-1}.
\end{equation*}
% 当 εₜ₋₁≤0.004 时，匹配分数与错配分数保持清晰间隔（缩放预算不等式迫使 γ≥6），使单轮凸组合与舍入在匹配值误差上至多新增严格小于 δ₀ 的误差。
Whenever $\varepsilon_{t-1} \le 0.004$, the matched and mismatched logits satisfy (noting \cref{eq:gamma_budget} forces $\gamma \ge 6$)
\begin{align*}
  \abs{L_{i^*,j}^{(t)}} &\le 0.012 \quad \big(w_{i^*} \ge 0.987 \cdot 2^{F_e}\big), \\
  L_{i,j}^{(t)} &\le -\gamma^2 + 0.012 \le -\tfrac{1}{2}\gamma^2 \qquad (i \ne i^*).
\end{align*}
Combining \cref{eq:gamma_budget}, weight rounding ($\le 0.5$ per token at $F_e$), and division rounding ($\le \frac{1}{2}2^{-F_s}$), one loop adds strictly less than
\begin{equation*}
  \frac{0.00170 + 0.00199 + 0.00025}{T_{\LT} + 1} \;<\; \delta_0
\end{equation*}
to the matched token's value error $\varepsilon_{\mathrm{kv}}$.
% 在 FLT 中缓存值始终精确，故每轮误差收缩至 ≤δ₀；在 LT 中按归纳得 εₜ≤tδ₀≤0.004，最终判别间隔始终不低于 0.992>0.99。
In $\FLT_p$, cached values stay exact ($\varepsilon_{\mathrm{kv}}{=}0$), so every loop contracts error to $\varepsilon_t \le \delta_0$. In $\LT_p$, queries and values inherit $\varepsilon_{t-1}$, giving $\varepsilon_t \le t\delta_0 \le 0.004$ for all $t \le T_{\LT}$. In both models, the final decision margin satisfies
{\smalldisplayfont
\begin{equation*}
  \abs{(\mW\valpha_n)_1 - (\mW\valpha_n)_0} \ge 1 - 2\varepsilon_T \ge 0.992 > 0.99. \qedhere
\end{equation*}}
\end{proof}

% 推论 2 的证明：冻结 KV 循环的严格层级。
\subsection{Proof of \texorpdfstring{\cref{cor:qlt_hierarchy}}{Corollary~2}}
\label{app:proof_qlt_hierarchy}

\corQltHierarchy*
\begin{proof}
% 下面先证明包含关系，再证明它是真包含。
We prove inclusion and strictness in turn.

% 包含关系：T+1 轮 FLT 可通过延迟块 D 模拟 T 轮 FLT。
\paragraph{Inclusion ($\FLT_p(T) \subseteq \FLT_p(T{+}1)$).}
% 将任意 T 轮宽度 d 的 FLT 模拟为 T+1 轮宽度 4d 的 FLT，分为活动状态 A、注意力接收 R、一轮延迟 D 与补零 P 四个 d 维块。
Given any model in $\FLT_p(T, H, d)$, we build an equivalent model in $\FLT_p(T{+}1, H, 4d)$ with four $d$-dimensional blocks $(A, R, D, P)$: active state, attention receive, one-loop delay, and zero padding. Initialize $\valpha'_i{}^{(0)} = (\valpha_i^{(0)}, \vzero, \vzero, \vzero)$, and define the attention projections on blocks $(A, R)$ by
\begin{align*}
  \mK'_h\big|_A &= 2\mK_h, \\
  \mQ'_h\big|_A &= \mQ_h, \\
  \mV'_h &: A \xrightarrow{\;\mV_h\;} R, \\
  \mW'_O &: \big[\vh^{(1,t)} \Vert \cdots \Vert \vh^{(H,t)}\big] \longmapsto R,
\end{align*}
where the integer factor $2$ compensates $\sqrt{4d} = 2\sqrt{d}$ exactly.
% 共享 MLP 对 A 与 R 施加相同的 W₁ 以更新活动块 A，另用 2d 个有符号 ReLU 单元把旧活动状态复制到延迟块 D，并清空 R 与 P。
In the shared MLP, the original hidden units apply $\mW_1$ identically to blocks $A$ and $R$ to update block~$A$, while $2d$ extra units copy the previous active state from block~$A$ into block~$D$ and zero $(R, P)$:
{\smalldisplayfont
\begin{align*}
  \vq'^{(t)}_A &= \mW_2\,\ReLU\!\big(\mW_1(\vq'^{(t-1)}_A{+}\vh_n^{(t)}){+}\vb_1\big){+}\vb_2, \\
  \vq'^{(t)}_D &= \ReLU(\vq'^{(t-1)}_A) - \ReLU(-\vq'^{(t-1)}_A) = \vq'^{(t-1)}_A.
\end{align*}}
% 归纳即得第 t 轮后 A 保存 q^(t)、D 保存 q^(t−1)，因此第 T+1 轮后从 D 读出即精确复现目标模型。
By induction, $\vq'^{(t)}_A = \vq^{(t)}$ and $\vq'^{(t)}_D = \vq^{(t-1)}$ for every $t \ge 1$. Reading out block~$D$ after loop $T{+}1$ gives $\vq'^{(T+1)}_D = \vq^{(T)}$ identically.

% 证明包含关系是严格的。
\paragraph{Strictness.}
% 固定 T≥1，取 k=T+1 与足够大的 m，结合定理 5 与定理 4 即得严格分离。
Fix $T \ge 1$, set $k = T{+}1$, and take $m = \omega(T H d p k^2 \log(km))$, so $n = (k{+}1)m + 1$ and $p = O(\log(km)) = O(\log n)$. By \cref{thm:pc_upper,thm:pc_lower},
\begin{align*}
  \PC_{T+1,m} &\in \FLT_p(T{+}1, 1, 9) \subseteq \FLT_p(T{+}1), \\
  \PC_{T+1,m} &\notin \FLT_p(T). \qedhere
\end{align*}
\end{proof}

% 定理 6 的证明：集合不相交任务的分离。
\subsection{Proof of \texorpdfstring{\cref{thm:disj}}{Theorem~6}}
\label{app:proof_disj}

\thmDisj*
\begin{proof}
% 下面给出冻结 KV 的下界以及标准循环的相应上界。
We establish the lower bound for $\FLT_p$ and the matching upper bound for $\LT_p$.

% 有限精度 FLT 的轮数下界。
\paragraph{Lower bound for $\FLT_p(T, H, d)$.}
% Alice 持有自己的 m 个词元与查询词元，Bob 持有自己的 m 个词元；结合引理 1 与集合不相交 Ω(m) 通信下界即得 T=Ω(m/(Hdp))。
Alice holds her $m$ tokens and the query token, while Bob holds his $m$ tokens. By \cref{lem:comm_bottleneck}, any model in $\FLT_p(T, H, d)$ uses $O(THdp)$ bits of two-party communication. Combining this with the $\Omega(m)$ communication lower bound for $\DISJ_m$~\citep{kalyanasundaram1992probabilistic,razborov1992distributional} yields $T = \Omega(m/(Hdp))$.

% 两轮单头、宽度 11 的有限精度 LT 的显式上界。
\paragraph{Explicit $\LT_p(2, 1, 11)$ upper bound.}
% 两个 m 位向量编码成 2m+1 个词元，选取对数级缩放因子 γ 与定点位宽 Fₛ, Fₑ。
Encode $\vx, \vy \in \{0,1\}^m$ into $n = 2m{+}1$ tokens: $m$ Alice tokens ($\mathrm{role}{=}0$, indexed by $u \in [m]$), $m$ Bob tokens ($\mathrm{role}{=}1$, indexed by $u \in [m]$), and query token~$n$ ($\mathrm{role}{=}2$, sentinel $u{=}m{+}1$). Choose
\begin{align*}
  \gamma &= \ceil{\sqrt{4\ln(16 n^2)}} + 1 = O(\sqrt{\log m}), \\
  F_s &= \ceil{\log_2(256 n^2)} + 8, \\
  F_e &= F_s + 4.
\end{align*}
% 每个词元的 11 维状态与共享零偏置投影定义如下。
Each token's $11$-dimensional state is
\begin{align*}
  \big(&1,\; s_0,\; \gamma u,\; \gamma^2(u^2 + (\mathrm{role}{-}1)^2),\\
       &s_0 \gamma u,\; s_0 \gamma^2 u^2,\; x_i,\; y_i,\; z_i,\; \mathrm{aux},\; \mathrm{thr}\big)^\top,
\end{align*}
with $s_0{=}1$ on Alice and Bob tokens, and $s_0{=}0$, $\mathrm{thr}{=}1/(2n)$ on the query token. Define the shared zero-bias projections by
\begin{align*}
  \mK\valpha_i &= \sqrt{11}\,\bigl(-\alpha_{i,3},\, 2\alpha_{i,2},\, -\alpha_{i,0},\, 0^8\bigr)^\top, \\
  \mQ\valpha_j &= \bigl(\alpha_{j,1},\, \alpha_{j,4},\, \alpha_{j,5},\, 0^8\bigr)^\top, \\
  \mV\valpha_i &= \bigl(0^8,\, \alpha_{i,8},\, \alpha_{i,7},\, 0\bigr)^\top.
\end{align*}
% 由此得到带角色与编号双重二次惩罚的注意力分数；为避免与域编号 u 冲突，记注意力后残差坐标为 r_k=(h_i+α_i)_k，MLP 计算逻辑与并清空 s₀ 与槽 4–7。
This yields the attention logit
\begin{equation*}
  L_{i,j} = -\gamma^2 s_{0,j}\Big((u_i - u_j)^2 + (\mathrm{role}_i - 1)^2\Big).
\end{equation*}
Writing $r_k \defeq (\vh_i + \valpha_i)_k$ for the post-attention residual coordinates (distinct from domain index $u$), the shared MLP forwards slots $0,2,3,10$, computes $z_i = \ReLU(r_6 + r_9 - r_0) \to \text{slot }8$, forwards $r_8 \to \text{slot }9$, and zeroes $s_0$ and slots $4\dots 7$.
% 第一轮 Alice 词元 u 并行匹配 Bob 词元 u 并写入 xᵤ∧yᵤ；第二轮所有 s₀ 为零，均匀平均后经 MLP 移入槽 9 并与槽 10 阈值 1/(2n) 比较。
In loop~1, Alice token~$u$ attends uniquely to Bob token~$u$ ($\mathrm{role}{=}1$), retrieves $y_u$ into slot~$9$, and writes
\begin{equation*}
  z_u = \ReLU(x_u + y_u - 1) = x_u \wedge y_u \;\longrightarrow\; \text{slot }8.
\end{equation*}
In loop~2, $s_0 \equiv 0$ so $L_{i,j} \equiv 0$, and uniform averaging writes
\begin{equation*}
  \bar{z} = \frac{1}{n}\sum_{u=1}^m (x_u \wedge y_u)
\end{equation*}
into slot~$8$ (forwarded to slot~$9$), which equals $0 < \frac{1}{2n}$ iff $\vx, \vy$ are disjoint and $\ge \frac{1}{n} > \frac{1}{2n}$ iff they intersect; the linear readout $\mathrm{thr} - \bar{z}$ (slot~$10$ minus slot~$9$) achieves decision margin $\abs{\mathrm{thr} - \bar{z}} \ge 0.999999/(2n)$.
\end{proof}

% 推论 4 的证明：混合 LT 转 FLT 调度策略。
\subsection{Proof of \texorpdfstring{\cref{cor:hybrid_schedule}}{Corollary~4}}
\label{app:proof_hybrid}

\corHybridSchedule*
\begin{proof}
% 沿用定理 5 证明中完全相同的宽度 9 零偏置单头参数、初始嵌入与 O(log(km)) 位定点参数。
Use the exact same zero-bias $d{=}9$, $H{=}1$ shared parameters, initial embeddings, and $O(\log(km))$-bit fixed-point parameters $(\gamma,\allowbreak I_s,\allowbreak F_s,\allowbreak F_e,\allowbreak \delta_0 = 0.004/(T_{\LT}{+}1))$ with $T_{\LT} \defeq \ceil{\log_2(k{+}1)}$ from \cref{app:proof_pc_upper}.

% 阶段一：前 T₁ 轮标准循环（LT）。
\paragraph{Phase~1 ($T_1$ initial $\LT_p$ loops).}
% 按定理 5 归纳，经 T₁ 轮 LT 后，各边词元持有 2^(T₁) 跳捷径，查询抵达第 min(k,2^(T₁)−1) 层，且目标三槽扰动不超过 T₁δ₀。
Since $0 \le T_1 \le T_{\LT}$, the induction in \cref{app:proof_pc_upper} implies that after $T_1$ synchronous $\LT_p$ loops ($O(T_1 n^2)$ attention cost), every edge token at source layer $r \in \{0,\dots,k{-}1\}$ points to its $\min(k,\, r + 2^{T_1})$-layer successor (a $2^{T_1}$-hop shortcut), every sink token at layer~$k$ points to itself, and the query token holds layer $\min(k,\, 2^{T_1} - 1)$. Across all $n$ tokens, source slots $(1, \gamma s_i, \gamma^2 s_i^2)$ stay exact integers (zero error), while target-slot perturbation satisfies $\varepsilon_{T_1} \le T_1 \delta_0$.

% 将表 3 提前排在下一页（附录 F 起始页）顶部，避免双栏表单独占末页。
\begin{table*}[t]
\centering
\footnotesize
\setlength{\tabcolsep}{1.5pt}
\renewcommand{\arraystretch}{1.05}
\newcommand{\mb}[2]{#1\kern.15em{\scriptsize(#2)}}
\begin{tabular*}{\textwidth}{@{\extracolsep{\fill}}@{}llcccccccc@{}}
\toprule
\textbf{Family} & \textbf{Model} & \textbf{$k{=}1$} & \textbf{$k{=}2$} & \textbf{$k{=}3$} & \textbf{$k{=}4$} & \textbf{$k{=}5$} & \textbf{$k{=}6$} & \textbf{$k{=}7$} & \textbf{$k{=}8$} \\
\midrule
\multirow{6}{*}{$\FLT$}
  & $\FLT(1,1,48)$ & \mb{\textbf{96.8}}{100.0} & \mb{10.1}{11.8} & \mb{10.0}{11.4} & \mb{9.8}{11.3} & \mb{10.0}{12.8} & \mb{9.8}{11.6} & \mb{10.0}{12.0} & \mb{10.0}{12.2} \\
  & $\FLT(2,1,48)$ & \mb{\textbf{96.3}}{100.0} & \mb{\textbf{79.6}}{100.0} & \mb{10.5}{15.4} & \mb{9.9}{11.9} & \mb{10.0}{11.7} & \mb{10.1}{11.5} & \mb{10.3}{12.7} & \mb{10.2}{12.4} \\
  & $\FLT(3,1,48)$ & \mb{\textbf{95.9}}{100.0} & \mb{\textbf{93.5}}{100.0} & \mb{\textbf{85.6}}{99.9} & \mb{10.7}{14.6} & \mb{10.1}{12.0} & \mb{10.0}{11.3} & \mb{10.1}{13.3} & \mb{10.1}{12.0} \\
  & $\FLT(4,1,48)$ & \mb{\textbf{93.7}}{100.0} & \mb{\textbf{93.1}}{100.0} & \mb{\textbf{93.2}}{100.0} & \mb{\textbf{88.2}}{100.0} & \mb{10.6}{16.7} & \mb{10.1}{12.8} & \mb{10.2}{12.5} & \mb{10.2}{12.3} \\
  & $\FLT(5,1,48)$ & \mb{\textbf{92.0}}{100.0} & \mb{\textbf{89.4}}{100.0} & \mb{\textbf{90.2}}{100.0} & \mb{\textbf{90.1}}{100.0} & \mb{\textbf{84.2}}{100.0} & \mb{10.1}{16.4} & \mb{9.9}{11.4} & \mb{10.2}{12.4} \\
  & $\FLT(6,1,48)$ & \mb{\textbf{85.6}}{100.0} & \mb{\textbf{81.0}}{100.0} & \mb{\textbf{81.4}}{100.0} & \mb{\textbf{81.5}}{100.0} & \mb{\textbf{81.6}}{100.0} & \mb{\textbf{78.0}}{99.7} & \mb{10.4}{18.0} & \mb{10.2}{12.4} \\
\midrule
\multirow{3}{*}{$\LT$}
  & $\LT(1,1,48)$ & \mb{\textbf{97.8}}{100.0} & \mb{10.0}{11.8} & \mb{10.0}{11.4} & \mb{9.7}{11.3} & \mb{10.0}{12.8} & \mb{9.9}{11.6} & \mb{10.1}{12.0} & \mb{9.9}{11.9} \\
  & $\LT(2,1,48)$ & \mb{\textbf{90.9}}{100.0} & \mb{\textbf{60.7}}{100.0} & \mb{\textbf{58.6}}{100.0} & \mb{9.8}{13.0} & \mb{10.0}{11.8} & \mb{9.8}{11.8} & \mb{10.0}{11.5} & \mb{10.0}{11.3} \\
  & $\LT(3,1,48)$ & \mb{\textbf{92.6}}{100.0} & \mb{\textbf{87.1}}{100.0} & \mb{\textbf{85.6}}{100.0} & \mb{\textbf{68.9}}{100.0} & \mb{\textbf{66.2}}{100.0} & \mb{\textbf{65.9}}{100.0} & \mb{\textbf{65.4}}{100.0} & \mb{14.1}{23.6} \\
\bottomrule
\end{tabular*}
% 表中给出 32 个配对随机种子上分层指针追踪的平均测试准确率，括号中为最佳值；每层 10 个顶点，随机水平为 10%。
\caption{\textbf{Mean (Best) test accuracy (\%) across $32$ paired seeds on $\PC_{k,10}$ ($m{=}10$, chance $10.0\%$, \cref{fig:empirical_pc_k}).}
% 粗体标出理论预测的可解范围（FLT 为 k≤T，LT 为 k≤2^T−1）。
Bold marks solvable regimes of \cref{thm:pc_lower,thm:pc_upper} ($k \le T$ for $\FLT$, $k \le 2^T{-}1$ for $\LT$).}
\label{tab:raw_pc_k}
\end{table*}

% 阶段二：冻结上下文 KV 并执行 T₂ 轮 FLT。
\paragraph{Phase~2 (freezing KV and running $T_2$ $\FLT_p$ loops).}
% 冻结第 T₁ 轮状态的键和值，仅以每轮 O(n) 注意力计算量迭代查询状态 T₂ 轮，不再重算上下文 KV，每轮沿缓存的 2^(T₁) 跳捷径推进。
Freeze context keys $\vk_i = \mK \valpha_i^{(T_1)}$ and values $\vv_i = \mV \valpha_i^{(T_1)}$ once from $\valpha^{(T_1)}$, and iterate only $\vq^{(T_1+s)}$ for $s = 1, \dots, T_2$ at $O(n)$ attention operations per loop without further KV recomputation. Under ideal matching, each frozen-KV loop advances the query along its cached $2^{T_1}$-hop shortcut (halting idempotently at layer~$k$), reaching layer
{\smalldisplayfont
\begin{equation*}
  \min\!\big(k, (2^{T_1} - 1) + T_2 \cdot 2^{T_1}\big)
  = \min\!\big(k, (T_2{+}1)2^{T_1} - 1\big).
\end{equation*}}
% 该值达到终点层 k 当且仅当 T₂≥⌊k/2^(T₁)⌋。
For integers $k \ge 1$ and $T_1, T_2 \ge 0$, this reaches layer~$k$ (recovering $u_k$) iff
{\smalldisplayfont
\begin{equation*}
  (T_2{+}1)2^{T_1} - 1 \ge k
  \Leftrightarrow T_2 + 1 > \frac{k}{2^{T_1}}
  \Leftrightarrow T_2 \ge \floor{k / 2^{T_1}}.
\end{equation*}}

% 与 T₂ 无关的有限精度误差自稳定界。
\paragraph{Self-stabilizing error bound independent of $T_2$.}
% 对 s=0..T₂ 归纳证明查询误差始终满足 ε_{T₁+s}≤(T₁+1)δ₀≤0.004，不随 T₂ 累积。
We induct on $s = 0, 1, \dots, T_2$ to show
\begin{equation*}
  \varepsilon_{T_1 + s} \;\le\; (T_1{+}1)\delta_0 \;\le\; (T_{\LT}{+}1)\delta_0 \;=\; 0.004.
\end{equation*}
The base case $s{=}0$ holds immediately since $\varepsilon_{T_1} \le T_1 \delta_0 \le (T_1{+}1)\delta_0$. For loop $s \ge 1$, because $\varepsilon_{T_1+s-1} \le 0.004$ and frozen keys $\vk_i$ are exact, every logit shifts by at most $3\varepsilon_{T_1+s-1} \le 0.012$ while every mismatched logit stays $\le -\frac{1}{2}\gamma^2$. By the one-loop bound in \cref{app:proof_pc_upper}, softmax leakage and fixed-point rounding add strictly $< \delta_0$ on top of the frozen matched token's fixed value error $\varepsilon_{\mathrm{kv}} \le T_1 \delta_0$, giving
\begin{equation*}
  \varepsilon_{T_1 + s} \;\le\; \varepsilon_{\mathrm{kv}} + \delta_0 \;\le\; T_1 \delta_0 + \delta_0 \;=\; (T_1{+}1)\delta_0.
\end{equation*}
% 因而误差永不随 T₂ 增长，最终判别间隔始终不低于 0.992>0.99，总注意力开销为 O(T₁n²+T₂n)。
Thus error never compounds with $T_2$, the final decision margin remains $\ge 1 - 2\varepsilon_{T_1+T_2} \ge 0.992 > 0.99$, and attention cost is $O(T_1 n^2 + T_2 n)$.
\end{proof}

\section{Experimental Details}
\label{app:experiments}
% 所有神经模型均进行多次独立训练，使用 AdamW、余弦学习率衰减和梯度范数裁剪。
All models train across multiple runs with AdamW, cosine decay, and gradient clipping.

% 超参数。
\subsection{Hyperparameters}
\label{app:exp_details}

% 长度 12、16、20 的奇偶性实验设置。
\paragraph{Parity ($\PARITY_n$, \cref{tab:global_length_sweep}).}
% 对每个长度 n∈{12,16,20} 与 1 至 4 轮单头 LT 和 FLT，将 i/n、(i/n)²、(−1)ⁱ 以及末位置指示量作为加性位置特征，线性投影到 32 维。
We train $\LT(T,\allowbreak 1,\allowbreak 32)$ and $\FLT(T,\allowbreak 1,\allowbreak 32)$ separately at each $n \in \{12, 16, 20\}$ and $T \in \{1, 2, 3, 4\}$ with additive positional features $(i/n,\allowbreak (i/n)^2,\allowbreak (-1)^i,\allowbreak \ind{i{=}n})$ linearly projected into $\R^{32}$.
% 各模型使用可学习的注意力温度 exp(clamp(τ, −2, 4.5)) 和宽度为 d_mlp=6 的隐藏 MLP。
Each model uses learnable attention temperature $\exp(\mathrm{clamp}(\tau, -2, 4.5))$ and hidden MLP width $d_{\mathrm{mlp}}{=}6$.
% 训练/测试样本数为 3,072/1,024；训练按汉明重量平衡采样，批大小 128，共 4,500 个训练步，AdamW 学习率 8×10⁻³、权重衰减 10⁻⁴、梯度裁剪阈值 2.0。
Models train on a $3{,}072$ train / $1{,}024$ test split (Hamming-weight-balanced sampling during training) with batch size $128$ for $4{,}500$ training steps (AdamW, $\mathrm{lr}{=}8{\times}10^{-3}$, weight decay $10^{-4}$, grad clip $2.0$).

% 有序性实验设置。
\paragraph{Ordered ($\ORDERED$, \cref{tab:global_length_sweep}).}
% 将与长度无关的位置特征 (i/4,(i/4)²) 线性投影到 d 维后加到词元嵌入上。
We linearly project the length-independent features $(i/4, (i/4)^2)$ into $\R^d$ and add them to the token embeddings.
% 比较单层单头 TF、单层单头 FLT、单层双头 TF 和两种两轮单头模型，均取 MLP 宽度等于状态宽度。
We compare $\TF(1, 1, 16)$, $\FLT(1, 1, 24)$, $\TF(1, 2, 16)$, $\TF(1, 2, 24)$, $\LT(2, 1, 16)$, and $\FLT(2, 1, 24)$ ($d_{\mathrm{mlp}}{=}d$).
% 训练 3,000 个训练步，批大小 128，长度从 6 到 16 均匀采样；50% 有序正例、25% 单逆序负例与 25% 带强制逆序的随机负例，AdamW 学习率为 5×10⁻³，梯度裁剪阈值为 1.0。
Training runs for $3{,}000$ training steps with batch size $128$, random $n \sim \mathrm{Unif}\{6,\dots,16\}$, $50\%$ ordered positives and $50\%$ negatives ($25\%$ single-inversion, $25\%$ random forced-inversion), AdamW $\mathrm{lr}{=}5{\times}10^{-3}$, and grad clip $1.0$.
% 分别在长度 16（分布内）和长度 20、32、64（分布外）于各长度固定的 2,048 条平衡测试序列上评测。
We evaluate each checkpoint on one fixed set of $2{,}048$ balanced sequences at $n{=}16$ (in-distribution) and $n \in \{20,32,64\}$ (out-of-distribution).

% 分层指针追踪实验设置。
\paragraph{Layered Pointer Chasing ($\PC_{k,10}$, \cref{fig:empirical_pc_k}).}
% 最大跳数为 8，每层 10 个顶点，随机水平 10%；用单头、宽度 48、MLP 宽度 96 和层归一化，在 32 个配对种子（0–31，FP32）上对比 1 至 6 轮 FLT 与 1 至 3 轮 LT。
We set $k_{\max}{=}8$, $m{=}10$ vertices per layer (chance $10.0\%$), $H{=}1$, $d{=}48$, MLP width $d_{\mathrm{mlp}}{=}96$, and LayerNorm, comparing $\FLT(T, 1, 48)$ ($T{=}1\dots 6$) and $\LT(T, 1, 48)$ ($T{=}1\dots 3$) over $32$ paired seeds ($0$--$31$) in FP32.
% 两类模型均逐步增加循环轮数至 T，随后固定轮数，逐步引入更长的路径并继续采样较短路径。
For both models, we increase the loop count to $T$, then hold it fixed while introducing longer paths and continuing to sample shorter ones.
% 在每个种子下，所有模型与轮数在每个跳数 k=1,…,8 上共用同一组 1,024 张全新随机图进行评测。
Within each seed, all models and loop counts share $1{,}024$ fresh random graphs per $k \in \{1,\dots,8\}$.

% 长度与循环轮数扫描（表 1）。
\paragraph{Length and loop-count sweeps (\cref{tab:global_length_sweep}).}
% 我们在 FP32 下使用 64 个配对训练种子（0–63）。对每个 PARITY 长度，抽取 4,096 条互异串并固定划分；长度 12、16、20 的训练集分别覆盖汉明重量 0–12、1–15、2–18，按重量均衡采样。
We use $64$ paired seeds ($0$--$63$) in FP32. For each $\PARITY$ length, we draw $4{,}096$ distinct strings on one fixed split across models, loops, and seeds, covering Hamming weights $0$--$12$, $1$--$15$, and $2$--$18$ at $n{=}12,16,20$ with weight-balanced sampling.

% 完整结果。
\subsection{Full Results}
\label{app:exp_tables}

% 表 3 报告 32 个配对随机种子上每个模型和跳数 k=1,…,8 在分层指针追踪上的平均与最佳测试准确率。较深跳数上的较低均值反映种子间的优化方差而非表达力壁垒（例如三轮 LT 在 k=7 上有 17/32 个种子达到不低于 95%，其中 9 个达 100%）。
\Cref{tab:raw_pc_k} reports mean and best test accuracy across $32$ paired seeds for each model and $k \in \{1,\dots,8\}$ on $\PC_{k,10}$. Lower means on deeper hops reflect seed optimization variance rather than an expressivity barrier (\eg $17/32$ $\LT(3,1,48)$ seeds reach ${\ge}\,95\%$ at $k{=}7$, $9$ at $100\%$).

\end{document}